\documentclass[11pt]{article}
\pdfoutput=1
\input{glyphtounicode}
\usepackage[utf8]{inputenc}
\usepackage[T1]{fontenc}
\usepackage{lmodern}
\usepackage[margin=1in]{geometry}
\usepackage{microtype}
\usepackage{amsmath,amssymb,amsthm,mathtools}
\usepackage{graphicx}
\usepackage{booktabs}
\usepackage{tabularx}
\usepackage{array}
\usepackage{enumitem}
\usepackage{xcolor}
\usepackage{listings}
\usepackage{url}
\usepackage[round]{natbib}
\usepackage[
  colorlinks=true,
  linkcolor=blue!60!black,
  citecolor=green!45!black,
  urlcolor=blue!60!black,
  pdftitle={Converting Neural Architectures to Clustering Algorithms},
  pdfauthor={Alan Oursland}
]{hyperref}

\definecolor{codebg}{RGB}{248,249,251}
\definecolor{codeframe}{RGB}{215,220,228}
\definecolor{codekw}{RGB}{0,51,153}
\definecolor{codecomment}{RGB}{90,110,100}
\definecolor{codestr}{RGB}{153,51,51}
\definecolor{algbg}{RGB}{246,248,252}
\definecolor{algframe}{RGB}{190,202,222}

\lstdefinestyle{pythia}{
  language=Python,
  basicstyle=\ttfamily\footnotesize,
  keywordstyle=\bfseries\color{codekw},
  commentstyle=\itshape\color{codecomment},
  stringstyle=\color{codestr},
  backgroundcolor=\color{codebg},
  frame=single,
  rulecolor=\color{codeframe},
  framesep=5pt,
  xleftmargin=4pt,
  xrightmargin=4pt,
  aboveskip=8pt,
  belowskip=8pt,
  columns=fullflexible,
  keepspaces=true,
  breaklines=true,
  showstringspaces=false
}

\newsavebox{\algboxsave}
\newenvironment{algbox}[1]{%
  \par\medskip\noindent
  \begin{lrbox}{\algboxsave}%
  \begin{minipage}{\dimexpr\linewidth-2\fboxsep-2\fboxrule\relax}%
  \textbf{#1}\par\smallskip
}{%
  \end{minipage}%
  \end{lrbox}%
  \fcolorbox{algframe}{algbg}{\usebox{\algboxsave}}%
  \par\medskip
}

\theoremstyle{plain}
\newtheorem{theorem}{Theorem}
\newtheorem{definition}{Definition}

\newtheoremstyle{named}%
  {\topsep}{\topsep}{\itshape}{}{\bfseries}{.}{.5em}{\thmname{#1}\thmnote{ #3}}
\theoremstyle{named}
\newtheorem*{namedthm}{}

\theoremstyle{definition}

\newcolumntype{Y}{>{\raggedright\arraybackslash}X}
\newcolumntype{C}{>{\centering\arraybackslash}X}
\let\origunderscore\_
\renewcommand{\_}{\texorpdfstring{\ifmmode\origunderscore\else\origunderscore\allowbreak\fi}{\origunderscore}}
\title{\textbf{Converting Neural Architectures to Clustering Algorithms}}
\author{Alan Oursland}
\date{December 2026}

\begin{document}

\maketitle

\begin{abstract}
Neural networks trained by gradient descent and classical clustering algorithms such as K-Means are usually treated as separate worlds: one updates weights by iterative backpropagation, while the other alternates explicit statistical updates. Yet during training, many single-layer neural networks that score inputs by distance or similarity under a soft competition loss are silently performing Expectation-Maximization (EM) via gradient descent. Calling such architectures Neural EM, we present a symbolic conversion procedure that solves their stationarity equations directly to extract the explicit clustering algorithm each network optimizes, and we characterize when a direct update exists. This conversion serves three purposes. First, it explains what familiar layers learn during training: converting unit-norm dot-product attention recovers spherical clustering for keys and kernel regression for values, which we dub K-Attention. Second, it replaces hundreds or thousands of learning-rate-sensitive gradient steps with tuning-free updates that reach the same solutions in far fewer iterations. Third, varying layer geometry, $L_2$ versus $L_1$ loss norms, and weight normalization or InfoMax regularization organizes Soft K-Means and Soft K-Medians alongside new explicit clustering algorithms for lines, subspaces, and hyperplanes: Soft K-Lines, Soft Offset K-Lines, Soft K-Subspaces, Soft K-Planes, and K-Factors. Every conversion rule, solvability boundary, and derived algorithm is verified in Lean~4 and confirmed to machine precision against gradient descent.
\end{abstract}

\section{Introduction}\label{sec:intro}

Neural representation learning and classical clustering appear to follow opposite design philosophies. In deep learning, a practitioner assembles simple parameterized layers---linear projections, dot products, nonlinear activations, and pooling operations---and relies on gradient descent to discover useful structure during training. In classical clustering and mixture modeling, an algorithm designer starts from an explicit geometric model, introduces latent cluster assignments, and derives step-by-step Expectation-Maximization (EM) update rules by hand, as in K-Means or Gaussian Mixture Models. The neural approach offers compositional flexibility, while the classical approach offers transparent mathematics and fast, tuning-free convergence.

A mathematical bridge connects these two worlds at training time. When a neural layer scores an input by negated distance or similarity to $K$ learned units and pools those scores through a Log-Sum-Exp (LSE) loss---the smooth, differentiable counterpart to taking a maximum---its gradient takes a special form known as Fisher's identity. Differentiating the LSE loss automatically weights each unit's update by its softmax responsibility for each data point, matching the gradient of an EM objective \citep[][cf.\ \citealt{greff2017}]{jacobs1991,bishop1994,grathwohl2020,oursland2025,oursland2026}. Ordinary backpropagation on such a \emph{Neural EM} layer is therefore performing \emph{implicit Generalized EM}, moving toward a clustering solution one small gradient step at a time.

If gradient descent on a neural layer is taking small steps toward an EM solution, a natural question follows: can we treat the neural architecture itself as a specification and solve for that clustering algorithm directly? This paper develops a six-step symbolic conversion procedure that compiles single-layer Neural EM architectures into \emph{explicit EM} clustering algorithms, and characterizes when a direct M-step exists versus when activations such as \texttt{ReLU} force optimization to remain in gradient descent. Doing so yields three practical and theoretical payoffs:
\begin{itemize}
  \item \textbf{Architectural transparency:} Conversion reveals the exact statistical estimator trained inside familiar neural layers, showing for instance that unit-norm dot-product attention trains keys via spherical clustering and values via kernel regression.
  \item \textbf{Fast, tuning-free optimization:} Dividing out local cluster mass and solving each M-step directly reaches the same stationary solutions as gradient descent in roughly one to two orders of magnitude fewer iterations, without learning-rate tuning.
  \item \textbf{Systematic algorithm discovery:} Varying elementary neural building blocks---layer geometry, loss norms, and weight normalization or regularization---populates a unified grid of clustering algorithms, recovering classical methods while deriving new algorithms for lines, subspaces, and hyperplanes.
\end{itemize}

Every conversion rule, solvability barrier, and derived algorithm in this paper is mechanically verified in the Lean~4 theorem prover \citep{moura2021} and tested in float64 arithmetic. Because our goal is to establish the mathematical correspondence and the resulting clustering family cleanly, this paper is purely theoretical and methodological: its contributions are the implicit-to-explicit conversion procedure, the newly derived clustering algorithms, and the structural theorems surfaced during formal verification. We do not conduct empirical benchmark evaluations of the new clustering algorithms on real-world datasets. Instead, the numerical experiments in Section~\ref{sec:verification} strictly verify machine-precision fixed-point equivalence and theorem predictions against gradient descent, leaving empirical performance studies to future work.

\subsection{Completing the EM Clustering Taxonomy}\label{sec:intro_taxonomy}

We apply the conversion procedure across single-layer Neural EM networks by varying three familiar architectural choices:
\begin{itemize}
  \item \textbf{Layer evaluation function:} centroid distance, normalized dot-product similarity on the unit sphere, 1D orthogonal projections with and without offset for lines, rank-$r$ orthogonal projections for $r$-dimensional subspaces, and a standard linear layer $w_k^\top x + b_k$ defining a hyperplane.
  \item \textbf{Activation / loss norm:} squared $L_2$ versus absolute $L_1$ magnitude applied to each unit's output.
  \item \textbf{Loss pooling and regularization:} hard \texttt{max} pooling in the winner-take-all limit versus soft \texttt{LSE} pooling. Because unconstrained linear layers under an LSE loss collapse toward zero weights as shown by \citet{oursland2025}, soft pooling is stabilized either by weight normalization via unit-norm or orthogonal constraints, by generative \texttt{log det} penalties, or by InfoMax regularization as introduced by \citet{oursland2026}.
\end{itemize}

Crossing these three axes defines a unified taxonomy of clustering algorithms (Table~\ref{tab:taxonomy} in Section~\ref{sec:taxonomy}). Applying the same six-step conversion procedure across each cell yields two outcomes:
\begin{enumerate}
  \item \textbf{Recovery of established estimators.} On centroids, conversion recovers Soft K-Means \citep[][cf.\ Fuzzy C-Means, \citealt{bezdek1981}]{bishop2006} and Soft K-Medians, along with Hard K-Means and K-Medians in the zero-temperature limit. Applied to Transformer dot-product attention with unit-norm keys \citep{vaswani2017}, conversion recovers Soft Spherical K-Means for the keys and Nadaraya--Watson regression for the values. We dub this combination \textbf{K-Attention}.
  \item \textbf{Derivation of new explicit EM algorithms.} Across the projection and linear layers---corresponding to lines, subspaces, and hyperplanes---conversion populates the remaining cells of the grid with explicit EM updates for $L_2$ \textbf{Soft K-Lines}, \textbf{Soft Offset K-Lines}, and \textbf{Soft K-Subspaces}, as well as $L_2$ and $L_1$ \textbf{Soft K-Planes} and \textbf{K-Factors}.
\end{enumerate}

\subsection{Insights from Formal Verification}\label{sec:intro_insights}

Deriving explicit M-steps across manifold-constrained, nonsmooth $L_1$, and fourth-moment InfoMax regularization terms requires care with signs, Lagrange multipliers, gauge invariances, and distributional moments. In ambient dimension $d \ge 3$, simply reversing the sign of a squared linear projection flips the KKT multiplier, switching the M-step from a 1D origin line selected by the \textbf{top} eigenvector to a codimension-1 hyperplane selected by the \textbf{bottom} eigenvector. To check these derivations mechanically, we formalized the conversion framework and all eight rows of the taxonomy in Lean~4. The resulting \texttt{NeuralEMFamily} proof suite spans 9 zero-dependency modules and roughly 3,800 lines of code, establishing 50 theorems with zero \texttt{sorry} axioms. Requiring every proof step to type-check also clarified five structural properties detailed in Sections~\ref{sec:framework}--\ref{sec:verification}:
\begin{itemize}
  \item \textbf{Global $N_k$-Preconditioning:} Neural location gradients equal $2\beta N_k(\mu)(\mu_k - \mu_k^{\text{EM}}(\mu))$ everywhere on parameter space, so one cluster-mass-scaled gradient step equals one exact EM iteration.
  \item \textbf{Subspace Centroid Gauge Freedom:} Affine subspace stationarity defines an $r$-dimensional centroid gauge orbit $\mu_k^r + V_k\alpha$, motivating explicit orthogonal gauge fixing in Step~4.
  \item \textbf{Shift Cancellation Beyond \texttt{LSE}:} Canceling the $-\beta\|x_n\|_2^2$ norm baseline in \texttt{Soft K-Lines} requires only simplex normalization and $\mathbf{1}_K$-translation invariance, extending directly from \texttt{softmax} to \texttt{sparsemax}, $\alpha$-\texttt{entmax}, and \texttt{argmax}.
  \item \textbf{Subgradient Sign Symmetry vs.\ Active-Set Shattering:} Symmetric \texttt{Abs} subgradients in $[-1, 1]$ certify global $L_1$ medians in $O(N\log N)$ time, whereas one-sided \texttt{ReLU} subgradients in $[0, 1]$ shatter all $2^N$ active-set chambers unless antipodally paired.
  \item \textbf{Kurtosis-Invariant Scaling and Pre-Activation K-Factors:} Radial Euler homogeneity preserves the K-Factors scale relation $w_k^\top \Sigma_k^r w_k = 2\lambda / N_k$ across arbitrary non-Gaussian distributions, while applying InfoMax regularization to linear pre-activations eliminates both tail kurtosis and multi-cluster batch mixture kurtosis.
\end{itemize}

\subsection{Contributions}\label{sec:contributions}

\begin{enumerate}
  \item \textbf{Conversion Framework:} A six-step neural-to-symbolic conversion procedure with three-way fixed-point soundness, global $N_k$-preconditioning, and sharp algebraic, convex-subgradient, combinatorial, and kurtosis solvability conditions.
  \item \textbf{Clustering Taxonomy and New Algorithms:} Explicit EM derivations completing the geometric grid for $L_2$ lines and subspaces---\textbf{Soft K-Lines}, \textbf{Soft Offset K-Lines}, and \textbf{Soft K-Subspaces}---and for $L_2$ and $L_1$ hyperplanes via \textbf{Soft K-Planes} and InfoMax-regularized \textbf{K-Factors} in both Post-Activation and Pre-Activation forms, alongside recoveries of Soft K-Means, Soft K-Medians, and \textbf{K-Attention}.
  \item \textbf{Formal Verification and Structural Theorems:} The zero-dependency, zero-\texttt{sorry} \texttt{NeuralEMFamily} proof suite in Lean~4.36 and controlled float64 verification experiments, establishing the subspace centroid gauge orbit, shift cancellation beyond \texttt{LSE}, and kurtosis-invariant K-Factors precision scaling.
\end{enumerate}

Section~\ref{sec:prior_work} situates the work in prior literature; Section~\ref{sec:background} reviews EM, LSE calculus, and regularization for volume control; Section~\ref{sec:framework} develops the conversion framework; Sections~\ref{sec:taxonomy} and~\ref{sec:conversions} present the taxonomy and step-by-step derivations; Section~\ref{sec:verification} reports the Lean~4 formalization and numerical verification, with Appendix~\ref{app:lean_catalog} cataloging every machine-checked theorem; and Sections~\ref{sec:discussion} and~\ref{sec:conclusion} discuss broader implications and conclude.

\section{Prior Work}\label{sec:prior_work}

This paper connects classical clustering and Expectation-Maximization theory with neural representation learning, associative memory, InfoMax regularization, and interactive theorem proving. Reviewing how these traditions developed---and where gaps remained between them---clarifies what the conversion framework unifies.

\subsection{Classical Clustering vs.\ Neural Representation Learning}\label{sec:prior_clustering}

Unsupervised structure discovery has historically followed two largely separate approaches, each with distinct strengths and limitations.

The \textbf{classical clustering and mixture-modeling tradition} starts from an explicit geometric distortion or generative likelihood, posits latent assignments, and derives alternating E-step and M-step equations by hand. Across zero-dimensional and directional prototypes, this program produced Hard K-Means \citep{macqueen1967}, K-Medians \citep{bradley1997}, Fuzzy C-Means \citep{bezdek1981}, Gaussian Mixture Models \citep{dempster1977}, Hard Spherical K-Means \citep{dhillon2001}, and von Mises--Fisher mixtures \citep{banerjee2005}. In subspace and hyperplane clustering \citep[surveyed by][]{vidal2011}, work split along two outer regimes: mathematical-programming formulations---K-Subspaces and $L_2$ K-Planes \citep{bradley2000}, diametrical K-Lines \citep{dhillon2003}, and $L_1$ hyperplane fitting \citep{brooks2013}---used deterministic Winner-Take-All alternating minimization or linear programming, whereas probabilistic formulations---Mixtures of Factor Analyzers \citep{ghahramani1996} and Mixtures of Probabilistic PCA \citep{tipping1999}---modeled full $d \times d$ Gaussian noise covariances. While these methods offer transparent fixed-point equations and fast batch convergence, each was derived separately, leaving manifold-constrained soft subspace competition and variance-regularized hyperplane clustering largely unpopulated.

The \textbf{neural representation-learning tradition}, by contrast, constructs models compositionally from parameterized layers---linear projections, Euclidean or Manhattan distances, dot-product similarities, and normalizations---trained end-to-end via stochastic gradient descent. This approach powers dot-product attention \citep{vaswani2017} and sparse autoencoders \citep{hinton2006,bricken2023,cunningham2023}, trading explicit M-step updates for compositional flexibility and GPU scalability.

\subsection{Implicit EM, Energy-Based Mixtures, and Neural Volume Control}\label{sec:prior_implicit_em}

On the optimization side, \citet{dempster1977} formalized Expectation-Maximization for incomplete-data likelihoods, with convergence analyzed by \citet{wu1983}. \citet{xu1996} showed that Gaussian-mixture EM acts as variable-metric gradient ascent preconditioned by cluster responsibilities---a relationship our Proposition~1b recovers directly from LSE backpropagation---while \citet{neal1998} cast EM as coordinate ascent on variational free energy and \citet{amari1998} connected EM to Riemannian natural gradients.

Within neural networks, competitive softmax and LSE objectives have appeared in several mixture settings: classical \textbf{Mixtures of Experts} \citep{jacobs1991,jordan1994} and \textbf{Mixture Density Networks} \citep{bishop1994} introduced auxiliary gating networks; \textbf{Prototypical Networks} \citep{snell2017} modeled exponential-family mixture posteriors via squared Bregman distances; and \textbf{Joint Energy-Based Models} (\texttt{JEM}; \citealt{grathwohl2020}) interpreted $\mathrm{LSE}(f_\theta(x))$ over classifier logits as an unnormalized latent-mixture log marginal density trained via Langevin sampling. Closer in name, \textbf{Neural Expectation Maximization} (\texttt{N-EM}; \citealt{greff2017}) and \textbf{Slot Attention} \citep{locatello2020} explicitly unroll iterative E- and M-steps inside a recurrent network---an instance of \textbf{Algorithm Unrolling} (\emph{classical $\to$ neural}; \citealt{gregor2010,monga2021}).

Our work builds instead on a direct sequence of results running in the opposite direction (\emph{neural $\to$ classical}). First, Energy-Based Models \citep{lecun2006} and distance-based neural representations \citep[][cf.\ \citealt{kohonen1982}]{oursland2024} treat pre-activations as negated Mahalanobis or geometric distances $a_k(x; \theta) = -d_k(x; \theta)$. Second, wrapping those distances in a negative LSE objective instantiates Fisher's identity, equating the marginal loss gradient to the responsibility-weighted complete-data EM gradient so that ordinary backpropagation performs \emph{implicit Generalized EM} without recurrent unrolling \citep{oursland2025}. Third, because unconstrained linear encoders lack the partition-function volume control played by $-\frac{1}{2}\log|\Sigma_k|$ in Gaussian mixtures and otherwise collapse toward zero weights ($w_k \to 0$; \citealt{oursland2025}), manifold norm constraints or batch InfoMax regularization supply the required volume control without a reconstruction decoder \citep{oursland2026}. Here we invert this interpretive lens into a constructive compiler that extracts explicit EM algorithms from single-layer specifications, extending baseline shift cancellation to sparse Fenchel--Young operators such as \textbf{Sparsemax} \citep{martins2016} and \textbf{$\alpha$-Entmax} \citep{peters2019} and isolating linear pass-through channels in grouped \texttt{LogSoftmax} layers.

\subsection{Associative Attention, Hopfield Networks, and Sparse Autoencoders}\label{sec:prior_attention}

At inference time, \citet{ramsauer2021} and \citet{millidge2022} showed that a frozen Transformer dot-product attention forward pass \citep{vaswani2017} executes one concave-convex retrieval step on the LSE free energy of a continuous Modern Hopfield Network \citep{hopfield1982,krotov2016}, while \citet{tsai2019} analyzed attention outputs as Nadaraya--Watson kernel smoothers. Moving to training-time parameter optimization, compiling unit-sphere dot-product attention in Section~\ref{sec:kattention} (\textbf{K-Attention}) recovers both the normalized query-resultant key update and Nadaraya--Watson value regression directly from LSE stationarity, providing explicit M-steps for free-key associative stores such as Memory Networks \citep{weston2014,sukhbaatar2015}.

In mechanistic interpretability, Sparse Autoencoders \citep{olshausen1996,bricken2023,cunningham2023} typically pair a \texttt{ReLU} encoder with a linear reconstruction decoder. Building on Decoder-Free SAEs (\texttt{Linear -> ReLU -> LSE} with InfoMax regularization; \citealt{oursland2026}), our analysis shows why \texttt{ReLU} prevents explicit M-step extraction ($[0, 1]$ active-set shattering across $2^N$ hyperplane chambers; \citealt{zaslavsky1975}), how symmetric \texttt{NegSquare}/\texttt{NegAbs} activations compile into \textbf{K-Factors}, and how \textbf{Pre-Activation InfoMax regularization} removes multi-cluster batch mixture kurtosis.

\subsection{InfoMax Regularization, Kurtosis, and Formal Verification in Lean 4}\label{sec:prior_infomax}

Variance and entropy maximization originated with \citet{linsker1988}'s InfoMax principle and \citet{bell1995}'s blind source separation, while fourth-order cumulants underpin Independent Component Analysis \citep{isserlis1918,hyvarinen2000,oursland2004}. In self-supervised learning, Barlow Twins \citep{zbontar2021} and VICReg \citep{bardes2022} also penalize batch variance and covariance to prevent representation collapse, though VICReg introduces a piecewise hinge penalty on standard deviation heuristically for Siamese invariance rather than from mixture likelihood normalization. InfoMax regularization \citep{oursland2026} instead derives a smooth log-variance barrier $-\lambda \sum_k \log \mathrm{Var}$ as the neural counterpart to the Gaussian log-determinant $-\frac{1}{2}\log|\Sigma_k|$ \citep{oursland2025}, enabling adaptive $2\lambda / N_k$ precision scaling in K-Factors; applying Euler's homogeneous function theorem to the resulting fourth-moment regularizer (Theorem~\ref{thm:kurtosis}) separates kurtosis-invariant radial scaling from kurtosis-dependent angular orientation.

Finally, our formalization uses the \textbf{Lean~4} theorem prover \citep{moura2021}. While interactive theorem provers are widely used in pure mathematics and software verification, their use during active machine learning theory development remains relatively uncommon. Our zero-dependency \texttt{NeuralEMFamily} package illustrates a lightweight approach for checking multi-algorithm derivations and surfacing implicit projector-nullspace and homogeneity assumptions during algorithm design.

\section{Background \& Foundations}\label{sec:background}

The conversion framework builds on three foundations: classical Expectation-Maximization and its zero-temperature hard-clustering limit (Section~\ref{sec:bg_em}), distance-based neural representations paired with Log-Sum-Exp calculus (Section~\ref{sec:bg_lse}), and implicit Generalized EM dynamics together with regularization as neural volume control (Section~\ref{sec:bg_vc}). Reviewing these elements in a common notation shows how the components of an explicit EM algorithm are encoded within a single-layer neural objective.

\subsection{Expectation-Maximization, Responsibilities, and Temperature Limits}\label{sec:bg_em}

Consider an observed dataset $\mathcal{X} = \{x_n\}_{n=1}^N \subset \mathbb{R}^d$ modeled by a $K$-component latent mixture distribution
\[
P(x; \theta) = \sum_{k=1}^K \pi_k P(x \mid z = k; \theta_k),
\]
where $z \in \{1, \dots, K\}$ denotes an unobserved component assignment, $\pi_k > 0$ ($\sum_{k=1}^K \pi_k = 1$) are mixing proportions, and $\theta = (\theta_1, \dots, \theta_K)$ collects component-specific geometric parameters. Directly maximizing the incomplete-data log-likelihood $\ell(\theta) = \sum_{n=1}^N \log \sum_{k=1}^K \pi_k P(x_n \mid z_n = k; \theta_k)$ couples all $K$ parameter blocks through the sum inside the logarithm.

The \textbf{Expectation-Maximization (EM)} algorithm \citep{dempster1977,neal1998} decouples this optimization by introducing posterior distributions over the latent indicators and alternating two steps from an initial iterate $\theta^{(0)}$:
\begin{enumerate}
  \item \textbf{E-step (Responsibility Evaluation).} Holding current parameters $\theta^{(t)}$ fixed, compute the posterior probability---or \emph{responsibility}---that component $k$ generated observation $x_n$:
  \[
  r_{nk}^{(t)} = P\big(z_n = k \mid x_n; \theta^{(t)}\big) = \frac{\pi_k P(x_n \mid z_n = k; \theta_k^{(t)})}{\sum_{j=1}^K \pi_j P(x_n \mid z_n = j; \theta_j^{(t)})}.
  \]
  For each observation $n$, the responsibility vector $r_n^{(t)} = (r_{n1}^{(t)}, \dots, r_{nK}^{(t)})$ lies in the probability simplex $\Delta^{K-1}$ ($r_{nk}^{(t)} > 0$, $\sum_{k=1}^K r_{nk}^{(t)} = 1$), assigning fractional membership across components.

  \item \textbf{M-step (Expected Complete-Data Maximization).} Holding responsibilities $r_{nk}^{(t)}$ fixed, update $\theta^{(t+1)}$ to maximize the expected complete-data log-likelihood $Q(\theta \mid \theta^{(t)}) = \sum_{n=1}^N \sum_{k=1}^K r_{nk}^{(t)} \log \big(\pi_k P(x_n \mid z_n = k; \theta_k)\big)$. Because the sum over $k$ sits outside the logarithm, component parameters decouple whenever $\theta_1, \dots, \theta_K$ are independent. At any interior differentiable optimum, each component $\theta_k^{(t+1)}$ satisfies the \textbf{M-step stationarity equation}:
  \[
  \sum_{n=1}^N r_{nk}^{(t)} \nabla_{\theta_k} \log P(x_n \mid z_n = k; \theta_k) = 0, \qquad k = 1, \dots, K.
  \]
\end{enumerate}

By Jensen's inequality \citep[or coordinate ascent on variational free energy;][]{neal1998}, each EM iteration monotonically non-decreases the marginal log-likelihood, $\ell(\theta^{(t+1)}) \ge \ell(\theta^{(t)})$, converging to stationary points of $\ell(\theta)$ without step-size tuning \citep{wu1983}.

\subsubsection*{Inverse Temperature and the Zero-Temperature Winner-Take-All Limit}

When component log-likelihoods are parameterized by scaled geometric affinities $a_{nk} / \tau = \beta a_{nk}$ with temperature $\tau = 1/\beta > 0$ and uniform mixing priors ($\pi_k = 1/K$), responsibilities take the softmax form:
\[
r_{nk}(\tau) = \frac{\exp(a_{nk}/\tau)}{\sum_{j=1}^K \exp(a_{nj}/\tau)} = \mathrm{softmax}(\beta a_n)_k.
\]
The inverse temperature $\beta > 0$ interpolates between uniform assignments ($\beta \to 0^+ \implies r_{nk} \to 1/K$) and deterministic \textbf{Winner-Take-All (WTA)} clustering ($\beta \to \infty$, or $\tau \to 0^+$), where $r_{nk}(\tau)$ concentrates on $\arg\max_{j} a_{nj}$. For negated geometric discrepancies $a_{nk} = -d_{nk} \le 0$, the scaled negative LSE objective $-\tau \log \sum_{k=1}^K \exp(-d_{nk}/\tau)$ converges pointwise to the hard-clustering distortion:
\[
-\max_{k \in \{1, \dots, K\}} (-d_{nk}) = \min_{k \in \{1, \dots, K\}} d_{nk}.
\]

In short, \texttt{LSE} produces soft clustering, where every cluster takes a fractional share of every data point. Cooling the temperature to zero turns \texttt{LSE} into \texttt{max} and \texttt{softmax} into \texttt{argmax}, assigning each point to its single closest cluster. Swapping \texttt{LSE} for \texttt{max} therefore turns every soft EM algorithm in this paper into its classical hard-clustering counterpart. This includes Soft K-Means reducing to Lloyd's K-Means \citep{macqueen1967}, Soft K-Medians to Hard K-Medians \citep{bradley1997}, K-Attention to Hard Spherical K-Means \citep{dhillon2001}, and the soft line, subspace, and hyperplane estimators to K-Lines \citep{dhillon2003}, K-Subspaces, and K-Planes \citep{bradley2000}.

\subsection{Distance-Based Neural Computation \& Log-Sum-Exp Calculus}\label{sec:bg_lse}

In Energy-Based Models \citep{lecun2006} and distance-based neural networks \citep{oursland2024}, individual units represent cluster manifolds measuring discrepancy $d_k(x; \theta_k) \ge 0$ between input $x \in \mathbb{R}^d$ and component $k$. Writing unit $k$'s pre-loss activation as a negated distance up to an optional component-independent baseline $c(x)$,
\[
a_k(x; \theta) = -\beta\, d_k(x; \theta_k) + c(x),
\]
assigns larger, less negative activations to inputs near cluster manifold $k$ and smaller activations to distant inputs.

Pooling $a = (a_1, \dots, a_K)^\top \in \mathbb{R}^K$ through the \textbf{Log-Sum-Exp} operator,
\[
\mathrm{LSE}(a) = \log \sum_{k=1}^K \exp(a_k),
\]
provides three algebraic properties used throughout the conversion framework, all machine-checked in \texttt{Common.lean} and \texttt{Conversion.lean}:
\begin{enumerate}
  \item \textbf{The LSE--Softmax Gradient Identity.} Differentiating $\mathrm{LSE}(a)$ with respect to $a_k$ yields the softmax function:
  \[
  \frac{\partial\,\mathrm{LSE}(a)}{\partial a_k} = \frac{\exp(a_k)}{\sum_{j=1}^K \exp(a_j)} = \mathrm{softmax}(a)_k \equiv r_k, \qquad \text{with } r_k > 0 \text{ and } \sum_{k=1}^K r_k = 1.
  \]
  In mixture-model terms, $\mathrm{LSE}(a_n)$ acts as the unnormalized log marginal likelihood of sample $x_n$, and its partial derivatives are the E-step responsibilities.

  \item \textbf{Translation Equivariance and Baseline Shift Cancellation.} Adding any scalar $c \in \mathbb{R}$ across all $K$ components shifts $\mathrm{LSE}$ additively, $\mathrm{LSE}(a + c\mathbf{1}_K) = \mathrm{LSE}(a) + c$, and cancels out of the softmax ratio:
  \[
  \mathrm{softmax}(a + c\mathbf{1}_K)_k = \frac{e^c \exp(a_k)}{\sum_{j=1}^K e^c \exp(a_j)} = \mathrm{softmax}(a)_k.
  \]
  Whenever a geometric distance separates into a component-dependent term and a data-only norm---such as $-\beta\|x_n - (v_k^\top x_n)v_k\|_2^2 = -\beta\|x_n\|_2^2 + \beta(v_k^\top x_n)^2$ for unit-norm lines---the $-\beta\|x_n\|_2^2$ baseline shifts the batch loss by a parameter-independent constant $-\beta\sum_{n=1}^N \|x_n\|_2^2$ and leaves both responsibilities and parameter gradients unchanged. As shown in Section~\ref{sec:six_steps}, the same cancellation holds for any shift-invariant simplex assignment operator, including \texttt{argmax}, \texttt{sparsemax}, and $\alpha$-\texttt{entmax}.

  \item \textbf{Smooth Convexity and Categorical-Covariance Curvature.} Differentiating a second time gives $\nabla_a^2 \mathrm{LSE}(a) = \mathrm{diag}(r) - r r^\top$, the covariance matrix of a categorical distribution with probabilities $r \in \Delta^{K-1}$. Because $u^\top(\mathrm{diag}(r) - r r^\top)u = \sum_k r_k (u_k - \bar{u}_r)^2 \ge 0$ with nullspace $\mathrm{span}(\mathbf{1}_K)$, $\mathrm{LSE}$ is smooth and convex, providing an entropy-regularized maximum ($\max_k a_k \le \mathrm{LSE}(a) \le \max_k a_k + \log K$).
\end{enumerate}

\subsection{Implicit Generalized EM and Regularization as Volume Control}\label{sec:bg_vc}

Minimizing an unregularized LSE objective $\mathcal{L}_{\text{LSE}}(\theta) = -\sum_{n=1}^N \mathrm{LSE}\big(a_n(\theta)\big)$ by gradient descent gives
\[
\nabla_\theta \mathcal{L}_{\text{LSE}}(\theta) = -\sum_{n=1}^N \sum_{k=1}^K r_{nk}(\theta)\,\frac{\partial a_{nk}(\theta)}{\partial \theta}.
\]
Comparing this expression with the expected complete-data log-likelihood $Q(\theta \mid \theta^{(t)})$ from Section~\ref{sec:bg_em} reveals \textbf{Fisher's identity} \citep{oursland2025}: at $\theta = \theta^{(t)}$, the negative gradient of the marginal loss $-\nabla_\theta \mathcal{L}_{\text{LSE}}(\theta^{(t)})$ is identically equal to the M-step gradient $\nabla_\theta Q(\theta \mid \theta^{(t)})\big|_{\theta^{(t)}}$ under frozen responsibilities $r_{nk}^{(t)} = r_{nk}(\theta^{(t)})$. Taking a gradient descent step therefore improves $Q(\theta \mid \theta^{(t)})$ incrementally---performing \textbf{implicit Generalized EM} in the sense of \citet{dempster1977}---whereas solving $\nabla_\theta Q(\theta \mid \theta^{(t)}) = 0$ directly yields \textbf{explicit EM}.

When moving from centroids ($x_n - \mu_k$) to linear projections $z_{nk} = w_k^\top x_n + b_k$ with $a_{nk} = -|z_{nk}|^p$ ($p \in \{1, 2\}$), however, minimizing $\mathcal{L}_{\text{LSE}}$ alone leads to \textbf{scale collapse}. Because $\mathrm{LSE}(0, \dots, 0) = \log K > \mathrm{LSE}(a_n)$ for all $a_n \in (-\infty, 0)^K$, an unconstrained network can attain the lower bound $-N \log K$ by shrinking $w_k \to 0$ and $b_k \to 0$, collapsing all distances to zero and responsibilities to $1/K$ \citep{oursland2025,oursland2026}.

In generative Gaussian Mixture Models, maximizing the log-likelihood includes $-\frac{1}{2}\log|\Sigma_k|$; equivalently, in the minimized negative log-likelihood loss, precision collapse ($\Sigma_k^{-1} \to 0$) is prevented by the normalizing log-determinant barrier $-\frac{1}{2}\log\det(\Sigma_k^{-1}) = +\frac{1}{2}\log|\Sigma_k| \to +\infty$. This statistical mechanism is \textbf{volume control}: it prevents components from inflating their spatial volume infinitely to make all distances appear zero. Decoder-based autoencoders prevent collapse indirectly through a reconstruction objective. In decoder-free Neural EM architectures, \textbf{weight normalization and regularization act directly as volume control}, supplying three encoder-side mechanisms corresponding to Columns~2 and~3 of our taxonomy:
\begin{enumerate}
  \item \textbf{Weight Normalization via Manifold Constraints ($S^{d-1}$ and Stiefel $\mathrm{St}(d, r)$).} Constraining $\|w_k\|_2 = 1$ or $V_k^\top V_k = I_r$ fixes component scale geometrically. Enforcing these constraints via Lagrange multipliers produces spectral M-steps (\texttt{K-Attention}, \texttt{Soft K-Lines}, \texttt{Soft K-Subspaces}, and \texttt{Soft K-Planes}).

  \item \textbf{Post-Activation InfoMax Regularization \citep{oursland2026}.} Leaving $w_k \in \mathbb{R}^d$ unconstrained so that $\|w_k\|_2$ represents cluster precision, one adds InfoMax regularization via a log-variance penalty on post-activation magnitudes across the batch \citep{linsker1988,bell1995}:
  \[
  \mathcal{R}_{\text{post}}(W, b) = -\lambda \sum_{k=1}^K \log \mathrm{Var}_{\text{batch}}\!\big(|z_k|^p\big), \qquad \lambda > 0.
  \]
  Shrinking $w_k \to 0$ sends $\mathrm{Var}_{\text{batch}}(|z_k|^p) \to 0$ and $-\lambda \log \mathrm{Var}_{\text{batch}}(|z_k|^p) \to +\infty$, counteracting LSE collapse much like a log-determinant barrier. For $p = 2$, $\mathrm{Var}(z_k^2) = \mathbb{E}[z_k^4] - (\mathbb{E}[z_k^2])^2$ depends on fourth moments (excess kurtosis $\kappa_k$)---arising both from non-Gaussian within-cluster tails and, as shown in Section~\ref{sec:kurtosis_exp}, from multi-cluster batch mixture kurtosis. While directional updates under Post-Activation InfoMax regularization require a Gaussian approximation ($\kappa_k = 0$), Theorem~\ref{thm:kurtosis} shows that its radial precision scale relation $w_k^\top \Sigma_k^r w_k = 2\lambda / N_k$ holds without kurtosis error.

  \item \textbf{Pre-Activation InfoMax Regularization (Second-Moment Volume Control).} Applying the log-variance penalty to the linear pre-activations $z_{nk} = w_k^\top x_n + b_k$ \emph{before} the squaring or absolute-value nonlinearity gives
  \[
  \mathcal{R}_{\text{pre}}(W) = -\alpha_p \lambda \sum_{k=1}^K \log \mathrm{Var}_{\text{batch}}(z_k) = -\alpha_p \lambda \sum_{k=1}^K \log\!\big(w_k^\top \Sigma_{\text{batch}} w_k\big),
  \]
  where $\Sigma_{\text{batch}} = \frac{1}{N}\sum_{n=1}^N (x_n - \bar{x})(x_n - \bar{x})^\top$ is the empirical batch covariance and $\alpha_2 = 2, \alpha_1 = 1$ matches the scaling degree of $|z_k|^p$. Because the variance of a linear projection is quadratic ($w_k^\top \Sigma_{\text{batch}} w_k$) and independent of $b_k$ for any finite-covariance distribution, Pre-Activation InfoMax regularization retains the $2\lambda / N_k$ scale relation while avoiding fourth-moment kurtosis and non-central shift approximations.
\end{enumerate}

\section{The Neural-to-Symbolic Conversion Framework}\label{sec:framework}

Having reviewed how Log-Sum-Exp objectives weight parameter gradients by posterior responsibilities, we now formulate a general procedure for extracting the explicit Expectation-Maximization algorithm associated with a single-layer neural specification, and characterize when an explicit M-step exists.

Section~\ref{sec:def_neural_em} defines \emph{Neural EM} architectures and states the responsibility-weighted gradient decomposition (Theorem~\ref{thm:core_grad}). Section~\ref{sec:six_steps} presents the six-step conversion procedure, proves three-way fixed-point equivalence (Theorem~\ref{thm:soundness}) among full-batch gradient descent, objective stationarity, and explicit EM updates, extends baseline shift cancellation beyond \texttt{LSE} to general shift-invariant assignment operators (Proposition~1a), and establishes the global $N_k$-preconditioning identity (Proposition~1b). Section~\ref{sec:barriers} then characterizes the boundary between architectures that admit explicit algebraic, spectral, or convex order-statistic updates and those obstructed by active-set combinatorics (\texttt{ReLU}) or fourth-moment kurtosis (Post-Activation InfoMax regularization).

\subsection{Formal Definition of a Neural EM Architecture \& Core Gradient Identity}\label{sec:def_neural_em}

We begin by stating the common structure of the architectures considered in this paper. In classical clustering, a \emph{prototype} usually refers to a single centroid point in input space. Here we generalize the term: each neural unit $k$ parameterizes a geometric \emph{prototype}---a point centroid, a unit-sphere ray, a line, an $r$-dimensional subspace, or a hyperplane---specified by a parameter block $\theta_k$ from which distance or alignment is evaluated.

\begin{definition}[Neural EM Architecture]\label{def:neural_em}
Over an observed dataset $\mathcal{X} = \{x_n\}_{n=1}^N \subset \mathbb{R}^d$, a \emph{Neural EM architecture} is a triple $\mathcal{A} = \big(\theta,\, \{f_k(\cdot\,; \theta)\}_{k=1}^K,\, \mathcal{R}(\theta)\big)$ comprising:
\begin{enumerate}
  \item \textbf{Prototype parameters} $\theta = (\theta_1, \dots, \theta_K)$ across $K$ competing units, together with any Lagrange multipliers enforcing manifold constraints,
  \item \textbf{Component activation functions} $a_{nk}(\theta) = f_k(x_n; \theta) \in \mathbb{R}$ assigning a scalar affinity---such as a negated geometric distance or scaled inner product---between observation $x_n$ and prototype $k$, and
  \item \textbf{A volume-control regularizer or manifold Lagrangian} $\mathcal{R}(\theta)$---encoding either norm constraints on $S^{d-1}$ or $\mathrm{St}(d, r)$, or a differentiable batch variance penalty via Post-Activation or Pre-Activation InfoMax regularization---
\end{enumerate}
trained by minimizing the batch objective:
\[
\mathcal{L}(\theta) = -\sum_{n=1}^N \log \sum_{k=1}^K \exp\!\big(f_k(x_n; \theta)\big) + \mathcal{R}(\theta).
\]
\end{definition}

Applying the chain rule through the negative Log-Sum-Exp term yields the gradient decomposition verified from scalar differentiation rules in \texttt{Conversion.lean}.

\begin{theorem}[Responsibility-Weighted Gradient Decomposition --- \texttt{NeuralEM.core\_gradient\_identity}]\label{thm:core_grad}
At any parameter state $\theta$ where $\{f_k\}$ and $\mathcal{R}$ are differentiable, the batch gradient of $\mathcal{L}(\theta)$ decomposes as
\[
\nabla_\theta \mathcal{L}(\theta) = -\sum_{n=1}^N \sum_{k=1}^K r_{nk}(\theta)\,\frac{\partial a_{nk}(\theta)}{\partial \theta} + \nabla_\theta \mathcal{R}(\theta), \qquad r_{nk}(\theta) = \mathrm{softmax}\big(a_n(\theta)\big)_k = \frac{\exp(a_{nk}(\theta))}{\sum_{j=1}^K \exp(a_{nj}(\theta))}.
\]
When component parameter blocks decouple---so that $f_m(x_n; \theta) = f_m(x_n; \theta_m)$ depends only on $\theta_m$ and $\mathcal{R}(\theta) = \sum_{m=1}^K \mathcal{R}_m(\theta_m)$---each component's gradient depends only on its own responsibilities:
\[
\nabla_{\theta_k} \mathcal{L}(\theta) = -\sum_{n=1}^N r_{nk}(\theta)\,\frac{\partial a_{nk}(\theta_k)}{\partial \theta_k} + \nabla_{\theta_k} \mathcal{R}_k(\theta_k).
\]
\end{theorem}

In a general multi-layer network, backpropagation couples parameters across units and layers. In a decoupled Neural EM architecture, inter-unit coupling enters solely through the scalar responsibility weights $r_{nk}(\theta) \in \Delta^{K-1}$. Holding $r_{nk}$ fixed reduces the stationarity condition for unit $k$ to an independent optimization problem in $\theta_k$.

\subsection{The Six-Step Conversion Procedure, Soundness, and \texorpdfstring{$N_k$}{N\_k}-Preconditioning}\label{sec:six_steps}

\begin{figure}[t]
  \centering
  \includegraphics[width=\textwidth]{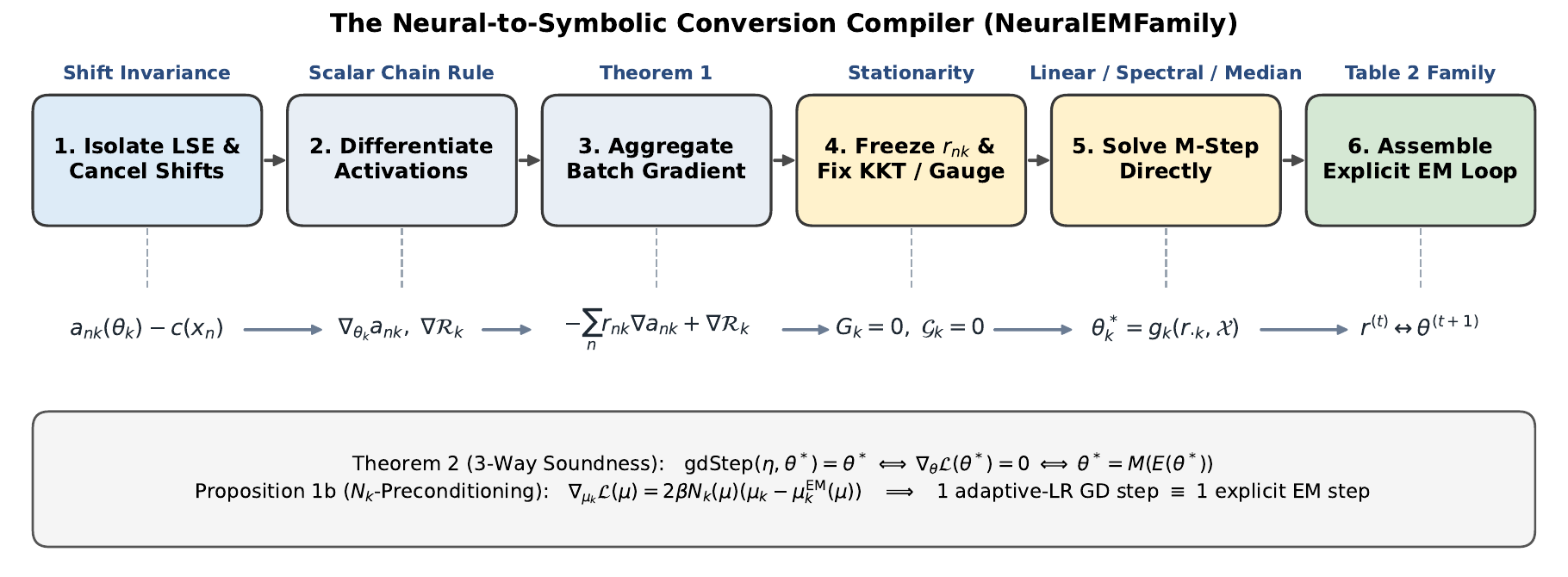}
  \caption{\textbf{The six-step Neural-to-Symbolic Conversion Compiler.} Given a single-layer Neural EM architecture, the procedure cancels shared baselines, differentiates component activations, aggregates responsibility-weighted sufficient statistics, fixes manifold and gauge constraints, and solves the M-step symbolically. Theorem~\ref{thm:soundness} guarantees that gradient descent and the compiled EM loop share identical stationary fixed points, while Proposition~1b shows that explicit EM acts as cluster-mass-preconditioned gradient descent.}
  \label{fig:compiler}
\end{figure}

Theorem~\ref{thm:core_grad} motivates a six-step conversion procedure (Figure~\ref{fig:compiler}): evaluate responsibilities $r_{nk}$ on the forward pass (the E-step), solve the resulting decoupled stationarity equation for $\theta_k$ symbolically (the M-step), and alternate until convergence.

Given a Neural EM architecture $\mathcal{A}$, the procedure executes six steps:
\begin{enumerate}
  \item \textbf{Step 1 --- Isolate Competition \& Cancel Shifts.} Identify the component activations $a_{nk}(\theta_k) = f_k(x_n; \theta_k)$ and regularizer $\mathcal{R}_k(\theta_k)$. Whenever $a_{nk}(\theta_k) = \tilde{a}_{nk}(\theta_k) + c(x_n)$ contains a component- and parameter-independent additive baseline $c(x_n)$, drop $c(x_n)$ via shift invariance before differentiating.

  \item \textbf{Step 2 --- Differentiate Component Activations.} Compute the partial derivative $\partial a_{nk}(\vartheta) / \partial \vartheta$---or, for nonsmooth convex penalties such as $L_1$ distance, the convex subdifferential $\partial_\vartheta (-a_{nk}(\vartheta))$---together with $\nabla_\vartheta \mathcal{R}_k(\vartheta)$.

  \item \textbf{Step 3 --- Aggregate the Responsibility-Weighted Batch Operator.} Form the frozen-responsibility M-step gradient operator for component $k$:
  \[
  G_k(r_{\cdot k}, \vartheta) \equiv -\sum_{n=1}^N r_{nk}\,\frac{\partial a_{nk}(\vartheta)}{\partial \vartheta} + \nabla_\vartheta \mathcal{R}_k(\vartheta) = \nabla_\vartheta \!\left[-\sum_{n=1}^N r_{nk}\,a_{nk}(\vartheta) + \mathcal{R}_k(\vartheta)\right].
  \]
  Factor $\vartheta$-independent data sums out of $G_k$ into responsibility-weighted sufficient statistics---such as cluster mass $N_k = \sum_{n=1}^N r_{nk}$, weighted first moments $\sum_{n=1}^N r_{nk} x_n$, or weighted scatter matrices $\sum_{n=1}^N r_{nk} x_n x_n^\top$---reducing the $O(N)$ batch sum to fixed-size cluster moments.

  \item \textbf{Step 4 --- Impose Stationarity, KKT Feasibility, and Gauge Fixing.} Holding $r_{nk} = r_{nk}^{(t)}$ fixed at iterate $t$, set $G_k(r_{\cdot k}^{(t)}, \vartheta) = 0$ alongside any primal manifold constraints such as $\|w_k\|_2^2 = 1$ or $V_k^\top V_k = I_r$. Whenever $a_{nk}(\vartheta)$ possesses a continuous symmetry leaving the objective unchanged, as in affine subspaces, adjoin a canonical orthogonal gauge-fixing equation $\mathcal{G}_k(r_{\cdot k}^{(t)}, \vartheta) = 0$ to isolate a unique representative on each stationary orbit.

  \item \textbf{Step 5 --- Dispatch by Algebraic Structure, Solve, and Certify Global M-Step Optimality.} Match the stationary system $G_k(r_{\cdot k}^{(t)}, \vartheta) = 0$ and $\mathcal{G}_k(r_{\cdot k}^{(t)}, \vartheta) = 0$ purely by its symbolic form---without presupposing any target clustering algorithm---against the solver families characterized in Section~\ref{sec:barriers} (Table~\ref{tab:solvability}):
  \begin{itemize}
    \item \emph{Affine in $\vartheta$:} invert the positive-definite coefficient matrix directly;
    \item \emph{Linear or quadratic on $S^{d-1}$ or $\mathrm{St}(d, r)$:} normalize the resultant vector or extract extremal eigenvectors;
    \item \emph{Quadratic with a log-variance barrier:} decouple radial precision scale from the bottom generalized eigenvector;
    \item \emph{Symmetric $L_1$ subdifferential:} balance signed responsibility mass via weighted medians or quadratic IRLS majorization.
  \end{itemize}
  Verify non-degeneracy side conditions such as $N_k^{(t)} > 0$ or matrix invertibility, and whenever multiple KKT roots exist---such as antipodal unit vectors $\pm m_k / \|m_k\|_2$ or the $d$ eigenvectors of a covariance matrix---certify global optimality by selecting the root minimizing the M-step objective $J_k(\vartheta; r_{\cdot k}^{(t)}) = -\sum_{n=1}^N r_{nk}^{(t)} a_{nk}(\vartheta) + \mathcal{R}_k(\vartheta)$. Step~5 returns one of three outcomes: an \textbf{exact explicit M-step} $\vartheta^* = g_k(r_{\cdot k}^{(t)}, \mathcal{X})$, an \textbf{approximated explicit M-step} under a stated moment closure such as Gaussian $\kappa_k = 0$, or an \textbf{unresolved barrier} where conversion halts and optimization remains in implicit Generalized EM via gradient descent.

  \item \textbf{Step 6 --- Assemble the Explicit EM Loop.} Simply alternate the resulting updates:
  \[
  \textbf{E-step: }\; r_{nk}^{(t)} \leftarrow \mathrm{softmax}\!\big(a_n(\theta^{(t)})\big)_k, \qquad \textbf{M-step: }\; \theta_k^{(t+1)} \leftarrow g_k\!\big(r_{\cdot k}^{(t)}, \mathcal{X}\big) \quad (k = 1, \dots, K).
  \]
\end{enumerate}

\subsubsection*{Three-Way Soundness, Shift-Invariant Operators, and Global Preconditioning}

Formalizing Steps~1--6 in \texttt{Conversion.lean} and \texttt{KMeansEquivalence.lean} yields three results relating the neural objective to the compiled EM algorithm.

First, whenever Step~5 produces an exact M-step solver $g_k$, gradient-descent fixed points, stationary points of $\mathcal{L}(\theta)$, and fixed points of the explicit EM update coincide.

\begin{theorem}[Three-Way Compiler Soundness --- \texttt{gd\_fixed\_point\_iff\_stationary}, \texttt{conversion\_fixed\_point\_iff}]\label{thm:soundness}
Suppose for each component $k \in \{1, \dots, K\}$ and every non-degenerate responsibility vector $r_{\cdot k}$ ($N_k = \sum_{n=1}^N r_{nk} > 0$), the M-step map $g_k$ satisfies
\[
G_k(r_{\cdot k}, \vartheta) = 0 \;\land\; \mathcal{G}_k(r_{\cdot k}, \vartheta) = 0 \quad \Longleftrightarrow \quad \vartheta = g_k(r_{\cdot k}, \mathcal{X}).
\]
Then for any nonzero step size $\eta \neq 0$ and any non-degenerate parameter state $\theta^*$ satisfying the canonical gauge $\mathcal{G}_k(r_{\cdot k}(\theta^*), \theta_k^*) = 0$, the following three conditions are equivalent:
\[
\theta^* - \eta\,\nabla_\theta \mathcal{L}(\theta^*) = \theta^* \quad \Longleftrightarrow \quad \nabla_\theta \mathcal{L}(\theta^*) = 0 \quad \Longleftrightarrow \quad \forall k,\;\; \theta_k^* = g_k\!\big(r_{\cdot k}(\theta^*), \mathcal{X}\big).
\]
\end{theorem}

Second, abstracting the responsibility map in \texttt{Conversion.lean} shows that Step~1's baseline shift cancellation does not depend on properties of the exponential or logarithm; it follows solely from translation invariance along $\mathbf{1}_K = (1, \dots, 1)^\top \in \mathbb{R}^K$.

\begin{namedthm}[Proposition 1a (Responsibility Shift-Invariance Beyond \texttt{LSE} --- \texttt{general\_shift\_invariance\_beyond\_lse})]
Let $\mathcal{S} : \mathbb{R}^K \to \Delta^{K-1}$ be any normalized, shift-invariant responsibility operator satisfying
\[
\sum_{k=1}^K \mathcal{S}(a)_k = 1 \qquad \text{and} \qquad \mathcal{S}(a + \delta\mathbf{1}_K) = \mathcal{S}(a) \qquad \forall\, a \in \mathbb{R}^K,\; \delta \in \mathbb{R}.
\]
For any parameter- and component-independent baseline $c(x_n)$, replacing activations $a_{nk}(\theta)$ with $\tilde{a}_{nk}(\theta) = a_{nk}(\theta) + c(x_n)$ leaves both E-step responsibilities and the M-step batch gradient operator unchanged:
\[
\mathcal{S}\!\big(\tilde{a}_n(\theta)\big)_k = \mathcal{S}\!\big(a_n(\theta)\big)_k, \qquad -\sum_{n=1}^N \sum_{k=1}^K \mathcal{S}\!\big(\tilde{a}_n(\theta)\big)_k \nabla_\theta \tilde{a}_{nk}(\theta) = -\sum_{n=1}^N \sum_{k=1}^K \mathcal{S}\!\big(a_n(\theta)\big)_k \nabla_\theta a_{nk}(\theta).
\]
\end{namedthm}

This operator class includes \texttt{softmax} from \texttt{LSE}, hard Winner-Take-All \texttt{argmax}, \texttt{sparsemax} via Euclidean simplex projection \citep{martins2016}, and Tsallis-regularized $\alpha$-\texttt{entmax} \citep{peters2019}. Proposition~1a implies that baseline cancellations such as dropping $-\beta\|x_n\|_2^2$ in \texttt{Soft K-Lines} (Section~\ref{sec:klines}) carry over directly to sparse assignment operators, yielding \textbf{Sparsemax K-Lines} and \textbf{Entmax K-Lines} with the same spectral M-step.

Third, while Theorem~\ref{thm:soundness} relates gradient descent and explicit EM at stationary points, formalizing Soft K-Means in \texttt{KMeansEquivalence.lean} yields a global identity valid across all parameter states.

\begin{namedthm}[Proposition 1b (Global $N_k$-Preconditioning Identity --- \texttt{neural\_soft\_kmeans\_grad\_eq\_em\_discrepancy}, \texttt{neural\_gd\_adaptive\_lr\_eq\_soft\_kmeans\_step})]
For quadratic location prototypes $a_{nk}(\mu) = -\beta \|x_n - \mu_k\|_2^2$ with $\mathcal{R} = 0$, at every parameter state $\mu \in \mathbb{R}^{K \times d}$, the neural loss gradient equals the difference between the current parameter $\mu_k$ and the explicit EM update $\mu_k^{\text{EM}}(\mu) = \frac{1}{N_k(\mu)}\sum_{n=1}^N r_{nk}(\mu)x_n$, scaled by $2\beta N_k(\mu)$ where $N_k(\mu) = \sum_{n=1}^N r_{nk}(\mu)$:
\[
\nabla_{\mu_k}\mathcal{L}(\mu) = 2\beta N_k(\mu)\,\big(\mu_k - \mu_k^{\text{EM}}(\mu)\big).
\]
Consequently, one gradient descent step with cluster-adaptive step size $\eta_k(\mu) = \big(2\beta N_k(\mu)\big)^{-1}$ equals one complete E-step and M-step of Soft K-Means:
\[
\mu_k - \frac{1}{2\beta N_k(\mu)}\nabla_{\mu_k}\mathcal{L}(\mu) = \mu_k^{\text{EM}}(\mu).
\]
\end{namedthm}

Proposition~1b clarifies the convergence difference between uniform-step-size gradient descent and EM \citep[cf.][]{xu1996}. Standard gradient descent applies a single scalar step size $\eta$ across all $K$ units, updating each prototype by $\Delta \mu_k = -2\eta\beta N_k(\mu)(\mu_k - \mu_k^{\text{EM}}(\mu))$. When cluster masses are imbalanced---for example, $N_1 \approx 0.8 N$ and $N_K \approx 0.01 N$---any constant $\eta$ stable for cluster $1$ ($\eta < 1/(\beta N_1)$) advances cluster $K$ at roughly $1\%$ of its unit-preconditioned step. Explicit EM divides out the local factor $2\beta N_k(\mu)$, updating both large and small clusters to their conditional optima in one step.

\subsection{Convertibility Conditions \& Structural Barriers}\label{sec:barriers}

\begin{figure}[t]
  \centering
  \includegraphics[width=0.98\textwidth]{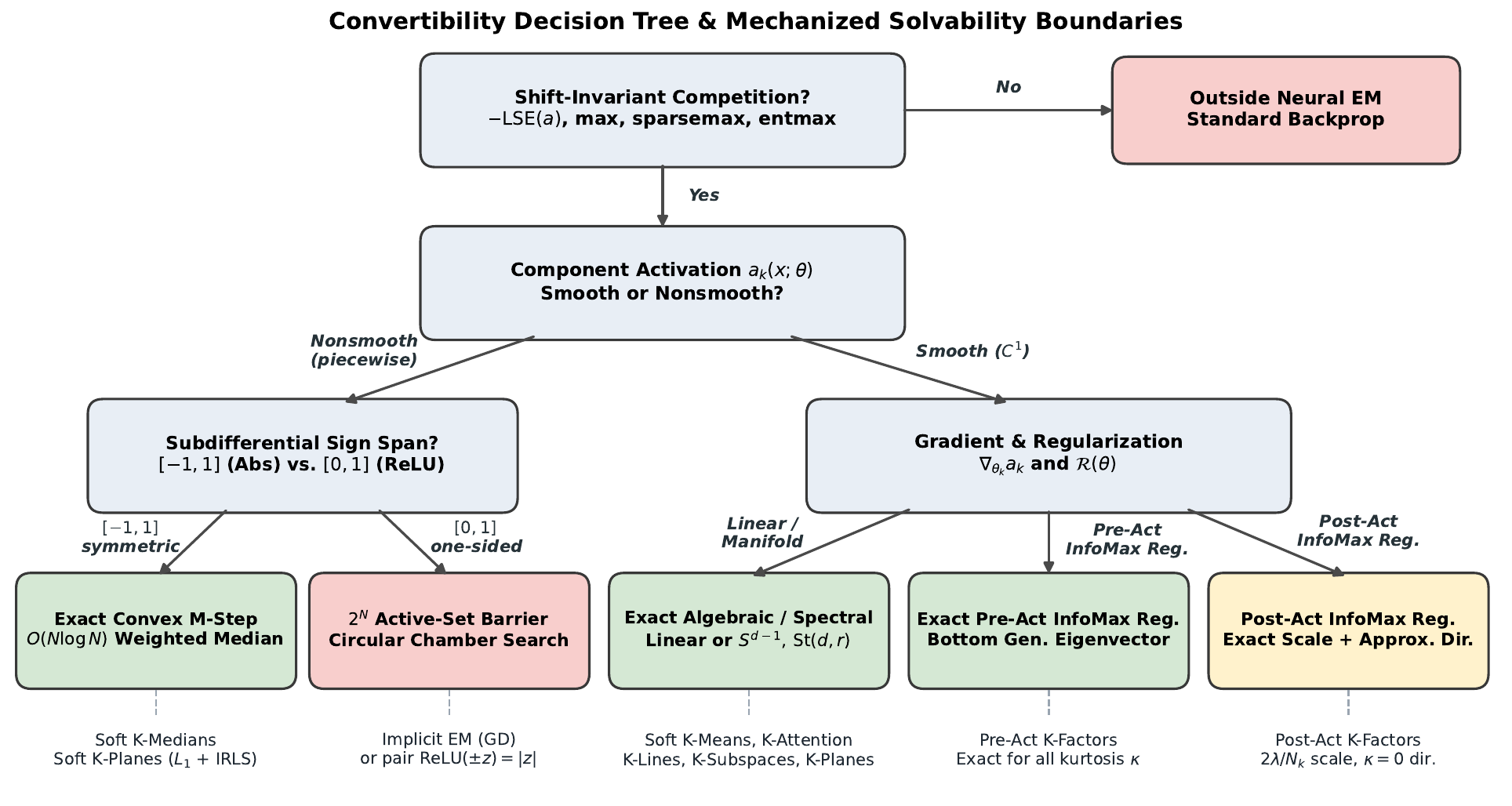}
  \caption{\textbf{Convertibility decision tree and solvability boundaries.} Green leaves denote neural architectures that compile into exact explicit EM updates via linear solvers, eigendecomposition, generalized eigendecomposition, or weighted medians. Yellow denotes Post-Activation InfoMax regularization, which preserves exact precision scale while requiring a Gaussian approximation for hyperplane direction, and red denotes structural barriers such as one-sided \texttt{ReLU} gates where $2^N$ active-set combinatorics keep optimization in gradient descent.}
  \label{fig:solvability}
\end{figure}

Not all Neural EM architectures admit an explicit M-step. Step~5 requires solving $G_k(r_{\cdot k}, \vartheta) = 0$ globally for $\vartheta$. Formalizing the positive cases and the obstructions in \texttt{Conversion.lean}, \texttt{SoftKMedians.lean}, \texttt{SolvabilityBarriers.lean}, and \texttt{SoftKPlanesAndKFactors.lean} divides single-layer architectures into six regimes (Table~\ref{tab:solvability} and Figure~\ref{fig:solvability}).

\begin{table}[t]
  \centering
  \caption{Six Single-Layer Solvability Regimes and Machine-Checked M-Step Certificates or Barriers.}
  \label{tab:solvability}
  \smallskip
  \footnotesize
  \begin{tabularx}{\textwidth}{@{}l Y Y Y@{}}
    \toprule
    \textbf{Solvability Regime} & \textbf{Architectural Form} & \textbf{Formal Certificate or Obstruction} & \textbf{Compiled M-Step Solver} \\
    \midrule
    \textbf{1. Affine Gradient} & $\nabla_{\theta_k} a_k(x; \theta_k) = b_k(x) - A_k(x)\theta_k$, $\mathcal{R}_k = 0$ & $P \times P$ matrix inverse (\texttt{affine\_gradient\_exact\_compiler}) & $\theta_k^* = (A_k^r)^{-1}\sum_n r_{nk} b_k(x_n)$, $A_k^r = \sum_n r_{nk} A_k(x_n)$ \\
    \addlinespace[3pt]
    \textbf{2. Manifold Quadratic} & Linear/quadratic energy on $S^{d-1}$ or $\mathrm{St}(d, r)$ (+ orthogonal gauge) & Cauchy--Schwarz, Rayleigh--Ritz, \& Ky Fan bounds & Unit normalization or top/bottom eigenvectors \\
    \addlinespace[3pt]
    \textbf{3. Pre-Act InfoMax Reg.} & $a_k = -|z_k|^p$ with $-\alpha_p\lambda\sum_k \log \mathrm{Var}_{\text{batch}}(z_k)$ & 2nd-moment log-Rayleigh quotient ($M_k = \Sigma_{\text{batch}}$) & Exact bottom generalized eigenvector ($\forall \kappa$) \\
    \addlinespace[3pt]
    \textbf{4. Symmetric $L_1$} & $a_k = -\beta\|x - \mu_k\|_1$ or $-\beta|w_k^\top x + b_k|$ & Two-sided subgradient $s_n \in [-1, 1]$, $s_n u_n \le |u_n|$ (\texttt{mul\_le\_fAbs}) & Convex $O(N\log N)$ weighted median (+ IRLS) \\
    \addlinespace[3pt]
    \textbf{5. Asymmetric Gate} & $a_k = \pm\mathrm{ReLU}(w_k^\top x + b_k)$ & One-sided subgradient $[0, 1]$ shatters all $2^N$ masks (\texttt{relu\_shatters\_...}) & $2^N$ active-set barrier (use Implicit EM / GD) \\
    \addlinespace[3pt]
    \textbf{6. Post-Act InfoMax Reg.} & $a_k = -z_k^2$ with $-\lambda\sum_k \log \mathrm{Var}_{\text{batch}}(z_k^2)$ & 4th-moment kurtosis $\kappa_k$; Euler $w_k \cdot \nabla\kappa_k = 0$ preserves scale & Exact $2\lambda/N_k$ scale + Gaussian-approx direction \\
    \bottomrule
  \end{tabularx}
\end{table}

\subsubsection*{Tractable Smooth Regimes: Affine Systems and Spectral Manifolds}

In the smooth tractable cases, setting the gradient to zero reduces directly to standard linear algebra. When an unconstrained prototype uses a quadratic distance---like squared Euclidean distance to a centroid---its derivative is linear in the parameters, so setting the batch gradient to zero simply solves a linear system of equations such as a weighted average. When the parameters are instead constrained to have unit length or orthonormal axes---like a directional ray on a sphere or a multi-axis subspace frame---they cannot stretch or shrink freely; equilibrium occurs when the gradient points purely along the constraint normal, turning the M-step into vector normalization or principal-component eigendecomposition.

Formally, in \textbf{Regime~1}, each unconstrained activation has an affine parameter gradient $\nabla_{\theta_k} a_k(x_n; \theta_k) = b_k(x_n) - A_k(x_n)\theta_k$ with $\theta_k \in \mathbb{R}^P$ and $A_k(x_n) \in \mathbb{R}^{P \times P}$. Setting $G_k(r_{\cdot k}, \theta_k) = 0$ yields a $P \times P$ linear system. As verified over arbitrary fields in \texttt{Conversion.affine\_gradient\_exact\_compiler}, whenever the responsibility-weighted matrix $A_k^r = \sum_{n=1}^N r_{nk} A_k(x_n)$ is invertible, it admits a unique stationary point:
\[
A_k^r \theta_k = \sum_{n=1}^N r_{nk} b_k(x_n) \quad \Longrightarrow \quad \theta_k^* = (A_k^r)^{-1}\sum_{n=1}^N r_{nk} b_k(x_n).
\]
This linear solver covers Soft K-Means, where $A_k(x_n) = 2\beta I_d$ and $b_k(x_n) = 2\beta x_n$, along with Nadaraya--Watson value regression in \textbf{K-Attention} and general responsibility-weighted least squares.

In \textbf{Regime~2}, prototype parameters lie on the unit sphere $S^{d-1}$ or the Stiefel manifold $\mathrm{St}(d, r)$, so Lagrange multipliers equate the Euclidean loss gradient to a symmetric multiplier matrix times the constrained basis:
\begin{itemize}
  \item \textbf{Linear alignment on $S^{d-1}$:} For dot-product affinities $a_{nk} = \beta(q_n \cdot k_k)$, stationarity aligns $k_k$ with the responsibility-weighted query resultant $m_k = \sum_{n=1}^N r_{nk} q_n$. Enforcing unit norm yields $k_k^* = m_k / \|m_k\|_2$, recovering the key update of \textbf{K-Attention}.
  \item \textbf{Quadratic projections on $S^{d-1}$ or $\mathrm{St}(d, r)$:} For squared projection energies, differentiating the quadratic form multiplies the basis $V_k$ by the cluster's responsibility-weighted scatter or covariance matrix $\Sigma_k^r$. Stationarity reduces to the symmetric eigenproblem $\Sigma_k^r V_k = V_k \tilde{\Lambda}_k$, solved by extracting extremal eigenvectors as in \textbf{Soft K-Lines}, \textbf{Soft K-Subspaces}, and \textbf{Soft K-Planes}.
\end{itemize}

\subsubsection*{Symmetric \texttt{Abs} vs.\ Asymmetric \texttt{ReLU}: The Role of Subdifferential Sign Span}

Both absolute value (\texttt{Abs}) and \texttt{ReLU} have a sharp kink at zero and cannot be solved by ordinary algebra, yet \texttt{Abs} converts into a fast sorting step (\textbf{Regime~4}) while \texttt{ReLU} hits an exponential wall (\textbf{Regime~5}). The difference comes down to a tug-of-war of signs. Under symmetric absolute distance, data points on one side of a prototype pull it left with slope $-1$ while points on the other side pull it right with slope $+1$; balance occurs where total responsibility weight on the left equals total responsibility weight on the right, which is simply the weighted median found by sorting. \texttt{ReLU}, by contrast, is one-sided: active points pull with slope $+1$, while inactive points go silent with slope $0$ and exert no counter-pull. Solving for the optimal \texttt{ReLU} weights requires knowing which subset of points is active, yet knowing which points are active requires already knowing the weights---creating a circular search across up to $2^N$ active subsets.

In convex-analytic terms, the subdifferential $\partial |u|$ of symmetric $L_1$ distance is $\{-1\}$ for $u < 0$, $\{+1\}$ for $u > 0$, and $[-1, 1]$ at $u = 0$. Every witness $s \in [-1, 1]$ satisfies $s \cdot u \le |u|$ for all $u \in \mathbb{R}$ (\texttt{FamilyCommon.mul\_le\_fAbs}), with equality at the point of subdifferentiation. In \texttt{SoftKMedians.lean}, we prove the two-way equivalence (\texttt{median\_mass\_balance\_gives\_subgradient} and \texttt{subgradient\_implies\_median\_mass\_balance}): a candidate median $m^*$ admits witnesses $s_n \in \partial|y_n - m^*|$ satisfying $\sum_{n=1}^N r_{nk} s_n = 0$ if and only if
\[
\big|R_{>}(m^*) - R_{<}(m^*)\big| \le R_{=}(m^*), \qquad R_{\gtrless}(m^*) = \sum_{n:\, y_n \gtrless m^*} r_{nk}, \quad R_{=}(m^*) = \sum_{n:\, y_n = m^*} r_{nk}.
\]
Because $\partial |u|$ spans both $+1$ and $-1$, positive responsibilities on $\{y_n > m^*\}$ balance positive responsibilities on $\{y_n < m^*\}$, allowing a single $O(N \log N)$ sort-and-accumulate pass to find $m^*$ and certify global optimality (\texttt{weighted\_median\_1d\_global\_min}).

For $\mathrm{ReLU}(z) = \max(0, z)$, the subdifferential is $\{0\}$ for $z < 0$, $\{1\}$ for $z > 0$, and $[0, 1]$ at $z = 0$---non-negative everywhere. Because responsibilities $r_{nk} > 0$ are strictly positive, $\sum_{n=1}^N r_{nk} g_{nk}$ with $g_{nk} \in [0, 1]$ vanishes only when every point falls in the inactive half-space. When paired with weight regularization inside LSE, $a_{nk} = +\mathrm{ReLU}(w_k^\top x_n + b_k) - \frac{\lambda}{2}\|w_k\|_2^2$, the $N$ data hyperplanes $H_n = \{(w, b) \in \mathbb{R}^{d+1} : w^\top x_n + b = 0\}$ partition parameter space into polyhedral chambers indexed by active masks $m \in \{0, 1\}^N$ where $m_n = \mathbf{1}[w_k^\top x_n + b_k > 0]$. In \texttt{SolvabilityBarriers.lean}, we verify three properties of this barrier and its resolution, detailed in Appendix~\ref{app:relu}:
\begin{enumerate}
  \item \textbf{Constructive $2^N$ Active-Set Shattering (\texttt{relu\_shatters\_all\_2\_pow\_N\_active\_sets}):} On the $N$ standard basis vectors $e_1, \dots, e_N \in \mathbb{Z}^N$, the weight family $w(m)_i \in \{\pm 1\}$ realizes all $2^N$ boolean masks \texttt{Fin N -> Bool} as strict ReLU active sets.
  \item \textbf{Circular Mask Conditioning (\texttt{relu\_conditioned\_linear\_iff}):} Within a fixed mask $m$, stationarity reduces to the linear formula $w_k^*(m) = \frac{1}{\lambda}\sum_{n=1}^N r_{nk} m_n x_n$, valid only if $(w_k^*(m), b_k)$ lies back inside the chamber defining $m$. Because the solution depends on the active mask while the active mask depends on the solution, direct M-step extraction requires searching across chambers, whereas gradient descent steps locally between adjacent chambers in $O(Nd)$ time.
  \item \textbf{Symmetry Restoration via Antipodal Pairing (\texttt{relu\_pair\_even\_odd\_decomposition}):} Pairing two opposite \texttt{ReLU} units recovers both the symmetric $L_1$ norm and linear pass-through:
  \[
  \mathrm{ReLU}(z) + \mathrm{ReLU}(-z) = |z|, \qquad \mathrm{ReLU}(z) - \mathrm{ReLU}(-z) = z.
  \]
  Summing their subdifferentials $[0, 1] + [-1, 0] = [-1, 1]$ restores two-sided sign balance and returns M-step optimization to $O(N \log N)$ order statistics.
\end{enumerate}

\subsubsection*{Resolving the Fourth-Moment Barrier in InfoMax Regularization}

When a linear hyperplane unit has no norm constraint, InfoMax regularization prevents weight collapse by penalizing low activation variance across the batch. Measuring that variance \emph{after} squaring the linear output (\textbf{Regime~6}, Post-Activation InfoMax regularization) requires taking the variance of a square, which involves fourth powers of the data---coupling the gradient to tail heaviness, or kurtosis, which has no general eigenvector solver. Fortunately, stretching the weight vector scales the fourth moment and the squared second moment at the exact same fourth-power rate, so kurtosis drops out of the weight magnitude and affects only the hyperplane's angle. Even simpler, measuring variance \emph{before} the squaring activation (\textbf{Regime~3}, Pre-Activation InfoMax regularization) regularizes the linear projection directly, using only standard second-moment covariance matrices and yielding an exact generalized-eigenvector M-step on any dataset.

Concretely, under Post-Activation InfoMax regularization (\textbf{Regime~6}), minimizing $-\lambda \sum_k \log \mathrm{Var}_{\text{batch}}(z_k^2)$ couples stationarity to excess kurtosis. As verified in \texttt{SolvabilityBarriers.infomax\_kurtosis\_decomposition\_and\_iff}, for any centered projection $z_k$ with variance $\sigma_k^2 = w_k^\top M_k w_k > 0$ and excess kurtosis $\kappa_k(w_k) = \mathbb{E}[z_k^4]/\sigma_k^4 - 3$,
\[
\mathrm{Var}(z_k^2) = \big(2 + \kappa_k(w_k)\big)\big(w_k^\top M_k w_k\big)^2, \qquad \text{and} \qquad \mathrm{Var}(z_k^2) = 2(w_k^\top M_k w_k)^2 \;\Longleftrightarrow\; \kappa_k(w_k) = 0.
\]

This fourth-moment coupling admits two clean resolutions:
\begin{enumerate}
  \item \textbf{Exact Scale + Gaussian-Approximated Direction (\texttt{Post-Activation K-Factors}):} Assuming Gaussian kurtosis $\kappa_k = 0$ \citep{isserlis1918} reduces $-\lambda \log \mathrm{Var}(z_k^2)$ to $-2\lambda \log(w_k^\top M_k w_k)$ up to an additive constant, yielding a generalized eigenproblem for the hyperplane normal direction. Meanwhile, Theorem~\ref{thm:kurtosis} (\texttt{kfactors\_kurtosis\_scale\_invariance}, Section~\ref{sec:kfactors}) proves via Euler's homogeneity identity $w_k \cdot \nabla_{w_k}\kappa_k(w_k) = 0$ that the radial precision scale relation $w_k^\top \Sigma_k^r w_k = 2\lambda / N_k$ holds without approximation even when $\kappa_k \neq 0$.
  \item \textbf{Second-Moment Redesign (\texttt{Pre-Activation K-Factors}, Regime~3):} Replacing $-\lambda \sum_k \log \mathrm{Var}_{\text{batch}}(z_k^2)$ with $-\alpha_p \lambda \sum_k \log \mathrm{Var}_{\text{batch}}(z_k)$, where $\alpha_2 = 2$ and $\alpha_1 = 1$, regularizes the quadratic projection variance $w_k^\top \Sigma_{\text{batch}} w_k$ directly. Because second moments involve neither kurtosis nor bias shift, Pre-Activation InfoMax regularization compiles into an exact generalized-eigenvector M-step for any finite-covariance distribution.
\end{enumerate}

\section{The Unified EM Clustering Taxonomy}\label{sec:taxonomy}

Varying the elementary components of a single-layer Neural EM architecture---the dimension of each cluster manifold, the norm applied to its residual, and the mechanism used for volume control---generates a structured Cartesian grid of geometric clustering algorithms (Table~\ref{tab:taxonomy}). This taxonomy places classical clustering methods from separate literatures in a common coordinate system, recovers three established soft clustering and attention estimators alongside seven newly derived explicit EM algorithms across five subspace and hyperplane families, and aligns row-by-row with the modules of our Lean~4 formalization.

\subsection{The Three Organizing Axes}\label{sec:axes}

Each geometric clustering layer in ambient space $\mathbb{R}^d$ is specified by three geometric axes, corresponding directly to the three neural architectural choices introduced in Section~\ref{sec:intro_taxonomy}: the layer evaluation function sets the \textbf{cluster manifold dimension}, the activation/loss norm sets the \textbf{residual norm}, and the loss pooling and regularization set \textbf{competition softness and volume control}.

\subsubsection*{Axis 1: Cluster Manifold Dimension}

A cluster manifold in $\mathbb{R}^d$ is an affine or directional manifold $\mathcal{M}_k \subset \mathbb{R}^d$ scoring observations by proximity or alignment:
\begin{enumerate}
  \item \textbf{Zero-Dimensional Centroids (\texttt{dim 0}, $\mu_k \in \mathbb{R}^d$).} Each component is a centroid $\mu_k$, penalizing displacement $x - \mu_k$ along all $d$ coordinates.
  \item \textbf{Directional Rays on the Unit Sphere ($S^{d-1}$, $k_k \in S^{d-1}$).} Each component is a unit vector $k_k$ ($\|k_k\|_2 = 1$), measuring angular alignment via $a_k(x) = \beta (x \cdot k_k)$---the forward pass of a dot-product attention head (\texttt{Queries} $\times$ unit \texttt{Keys}). For unit-norm inputs ($x \in S^{d-1}$), $-\frac{\beta}{2}\|x - k_k\|_2^2 = -\beta + \beta(x \cdot k_k)$, so squared Euclidean distance and dot-product attention differ only by the shift-invariant constant $-\beta$.
  \item \textbf{Homogeneous Lines Through the Origin (\texttt{dim 1}, $\mathrm{span}(v_k)$ with $v_k \in S^{d-1}$).} Each component is a sign-invariant 1D axis through the origin. Orthogonal squared distance from $x$ to $\mathrm{span}(v_k)$ is $\|x - (v_k^\top x)v_k\|_2^2 = \|x\|_2^2 - (v_k^\top x)^2$, leaving variation along $\pm v_k$ unpenalized and penalizing the $(d-1)$-dimensional orthogonal complement.
  \item \textbf{Affine Offset Lines (\texttt{dim 1}, $\mu_k + \mathrm{span}(v_k)$ with $\mu_k \in \mathbb{R}^d, v_k \in S^{d-1}$).} Translating an origin line by $\mu_k$ defines a 1D affine line anywhere in $\mathbb{R}^d$, penalizing orthogonal squared residual $\|(I_d - v_k v_k^\top)(x - \mu_k)\|_2^2$.
  \item \textbf{Affine $r$-Dimensional Subspaces (\texttt{dim r}, $\mu_k + \mathrm{span}(V_k)$ with $V_k \in \mathrm{St}(d, r)$).} Replacing $v_k$ with an orthonormal Stiefel basis $V_k \in \mathbb{R}^{d \times r}$ ($V_k^\top V_k = I_r$, $1 \le r < d$) defines an $r$-dimensional affine flat leaving $r$ tangent directions unpenalized and penalizing the $(d-r)$-dimensional orthogonal residual $\|(I_d - V_k V_k^\top)(x - \mu_k)\|_2^2$.
  \item \textbf{Codimension-1 Hyperplanes (\texttt{dim} $d - 1$, $\{x \in \mathbb{R}^d : w_k^\top x + b_k = 0\}$).} A single neural \texttt{Linear} unit $z_k = w_k^\top x + b_k$ vanishes on a $(d-1)$-dimensional affine hyperplane orthogonal to $w_k$, penalizing only the 1D signed normal displacement $z_k$. While lines (\texttt{dim 1}) and hyperplanes (\texttt{codim 1}) coincide in $\mathbb{R}^2$ ($d - 1 = 1$), for all $d \ge 3$ they represent complementary dimensions of the Grassmannian: a line constrains $d - 1$ coordinates and frees $1$, whereas a single linear unit constrains $1$ normal coordinate and frees $d - 1$ in-plane coordinates.
\end{enumerate}

\subsubsection*{Axis 2: Residual Norm ($L_2$ vs.\ $L_1$)}

Along the constrained normal coordinates of cluster manifold $\mathcal{M}_k$, the layer maps geometric displacement to scalar affinity via either a quadratic or absolute-value activation:
\begin{itemize}
  \item \textbf{$L_2$ (\texttt{NegSquare}, $a_k = -\beta z_k^2$ or $-\beta\|r_\perp\|_2^2$).} Smooth quadratic penalties correspond to Gaussian residual models, producing linear stationarity equations in Step~4 and \textbf{responsibility-weighted mean} centering paired with second-moment spectral updates.
  \item \textbf{$L_1$ (\texttt{NegAbs}, $a_k = -\beta|z_k|$ or $-\beta\|x - \mu_k\|_1$).} Nonsmooth absolute-value penalties correspond to Laplace residual models. As shown in Section~\ref{sec:barriers}, their symmetric $[-1, 1]$ subdifferentials compile into outlier-robust \textbf{responsibility-weighted median} centering paired with coordinate order-statistic updates (\texttt{dim 0}) or quadratically majorized Iteratively Reweighted Least Squares (\texttt{codim 1}).
\end{itemize}

\subsubsection*{Axis 3: Competition Softness \& Volume Control}

Across components $k = 1, \dots, K$, the taxonomy spans three columns of assignment and scale control:
\begin{itemize}
  \item \textbf{Column 1 --- Hard Limit ($\tau \to 0$, \texttt{max} / Winner-Take-All).} Replacing \texttt{LSE} with \texttt{max} ($\beta \to \infty$) produces deterministic one-hot assignments $r_{nk} \in \{0, 1\}$ minimizing $\sum_{n=1}^N \min_k d_k(x_n; \theta_k)$, corresponding to classical alternating-minimization clustering.
  \item \textbf{Column 2 --- Soft \texttt{LSE} + Structural Manifold Constraint.} Soft responsibilities $r_{nk} = \mathrm{softmax}(a_n)_k$ paired with fixed-scale geometric constraints ($\|w_k\|_2 = 1$ on $S^{d-1}$ or $V_k^\top V_k = I_r$ on $\mathrm{St}(d, r)$).
  \item \textbf{Column 3 --- Soft \texttt{LSE} + Learned Volume Control (\texttt{log det} or InfoMax regularization).} Soft responsibilities where each cluster also adapts its metric precision or scale---either generatively via covariance log-determinant barriers $+\frac{1}{2}\log|\Sigma_k|$ in the minimized negative log-likelihood (equivalently $-\frac{1}{2}\log|\Sigma_k|$ in the log-likelihood; GMMs, MoPPCA, von Mises--Fisher mixtures) or neurally via unconstrained weights $w_k \in \mathbb{R}^d$ stabilized by batch \textbf{InfoMax regularization} \citep[Post-Activation or Pre-Activation;][]{oursland2026}.
\end{itemize}

\subsection{The EM Clustering Taxonomy}\label{sec:taxonomy_table}

Table~\ref{tab:taxonomy} crosses the eight geometric/norm rows with the three assignment and volume-control columns, noting classical references alongside the algorithms derived in Section~\ref{sec:conversions} and their corresponding Lean~4 verification modules.

\begin{table}[htbp]
  \centering
  \caption{Taxonomy of EM Clustering Algorithms Compiled from Single-Layer Neural EM Architectures. Cells marked \emph{(recovered)} indicate established or attention architectures compiled directly into explicit EM; cells marked \emph{(new)} denote explicit soft clustering algorithms derived in Section~\ref{sec:conversions}.}
  \label{tab:taxonomy}
  \smallskip
  \scriptsize
  \setlength{\tabcolsep}{3.5pt}
  \begin{tabularx}{\textwidth}{@{}l l Y Y Y l@{}}
    \toprule
    \textbf{Cluster Manifold} & \textbf{Activation $a_k(x)$} & \textbf{Col.\ 1: Hard ($\tau \to 0$, \texttt{max})} & \textbf{Col.\ 2: Soft (\texttt{LSE} + Constraint)} & \textbf{Col.\ 3: Soft + Learned Volume} & \textbf{Lean 4 Module} \\
    \midrule
    \textbf{Centroids ($L_2$)} (\texttt{dim 0}) & $-\beta\|x - \mu_k\|_2^2$ & K-Means \emph{\citep{macqueen1967}} & \textbf{Soft K-Means} \emph{\citep[][cf.\ \citealt{bezdek1981}, recovered]{bishop2006}} & Full GMM \emph{\citep{dempster1977}} & \texttt{KMeansEquivalence} \\
    \addlinespace[3pt]
    \textbf{Centroids ($L_1$)} (\texttt{dim 0}) & $-\beta\|x - \mu_k\|_1$ & K-Medians \emph{\citep{bradley1997}} & \textbf{Soft K-Medians} \emph{(recovered)} & Multivariate Laplace Mixture & \texttt{SoftKMedians} \\
    \addlinespace[3pt]
    \textbf{Unit Sphere} ($S^{d-1}$) & $\beta (x \cdot k_k)$ & Spherical K-Means \emph{\citep{dhillon2001}} & \textbf{K-Attention} / Soft Spherical K-Means \emph{(recovered)} & vMF Mixture \emph{\citep{banerjee2005}} & \texttt{KAttention} \\
    \addlinespace[3pt]
    \textbf{Origin Lines} (\texttt{dim 1}) & $+\beta(v_k^\top x)^2$ (shift-eq.) & Diametrical K-Lines \emph{\citep{dhillon2003}} & \textbf{Soft K-Lines} \emph{(+ Sparsemax / Entmax, new)} & Zero-Mean 1-Factor MoPPCA & \texttt{SoftKSubspaces} \\
    \addlinespace[3pt]
    \textbf{Offset Lines} (\texttt{dim 1}) & $-\beta\|(I_d - v_k v_k^\top)(x - \mu_k)\|_2^2$ & Affine K-Lines \emph{\citep{bradley2000}} & \textbf{Soft Offset K-Lines} \emph{(new)} & 1-Factor MoPPCA \emph{\citep{tipping1999}} & \texttt{SoftKSubspaces} \\
    \addlinespace[3pt]
    \textbf{Subspaces} (\texttt{dim r}) & $-\beta\|(I_d - V_k V_k^\top)(x - \mu_k)\|_2^2$ & K-Subspaces \emph{\citep{bradley2000}} & \textbf{Soft K-Subspaces} \emph{(new)} & Mixture of PPCA \emph{\citep{tipping1999}} & \texttt{SoftKSubspaces} \\
    \addlinespace[3pt]
    \textbf{Hyperplanes ($L_2$)} (\texttt{codim 1}) & $-\beta(w_k^\top x + b_k)^2$ & K-Planes \emph{\citep{bradley2000}} & \textbf{Soft K-Planes ($L_2$)} \emph{(new)} & \textbf{K-Factors ($L_2$)} \emph{(new: Post- \& Pre-Act)} & \texttt{SoftKPlanesAndKFactors} \\
    \addlinespace[3pt]
    \textbf{Hyperplanes ($L_1$)} (\texttt{codim 1}) & $-\beta|w_k^\top x + b_k|$ & $L_1$ K-Planes \emph{\citep[cf.][]{brooks2013}} & \textbf{Soft K-Planes ($L_1$)} \emph{(new)} & \textbf{K-Factors ($L_1$)} \emph{(new: Post- \& Pre-Act)} & \texttt{SoftKPlanesAndKFactors} \\
    \bottomrule
  \end{tabularx}
\end{table}

\subsection{Structural Dualities and Historical Gaps Across the Grid}\label{sec:dualities}

Formalizing the rows of Table~\ref{tab:taxonomy} side-by-side highlights three structural relationships across the taxonomy.

\subsubsection*{1.\ Continuous Grassmannian Interpolation ($r = 0 \to 1 \to r \to d - 1$)}

All five $L_2$ Euclidean rows of Table~\ref{tab:taxonomy} are special cases of a single parameterized activation over subspace dimension $r \in \{0, 1, \dots, d - 1\}$:
\[
a_k(x) = -\beta\big\|(I_d - V_k V_k^\top)(x - \mu_k)\big\|_2^2, \qquad V_k \in \mathrm{St}(d, r).
\]
Stepping $r$ from $0$ to $d - 1$ sweeps continuously across the family:
\begin{itemize}
  \item \textbf{$r = 0$ (Centroids):} The Stiefel basis is empty, so $V_k V_k^\top = 0$, the projector reduces to $I_d$, and $a_k(x) = -\beta\|x - \mu_k\|_2^2$ recovers \textbf{Soft K-Means}.
  \item \textbf{$r = 1$ with $\mu_k = 0$ (Origin Lines):} A single unit vector $V_k = v_k \in S^{d-1}$ through the origin expands to $-\beta\|x\|_2^2 + \beta(v_k^\top x)^2$, where $-\beta\|x\|_2^2$ cancels across components to give \textbf{Soft K-Lines}.
  \item \textbf{$r = 1$ with learned $\mu_k$ (Offset Lines):} Retaining the translation vector $\mu_k$ defines \textbf{Soft Offset K-Lines}.
  \item \textbf{$1 < r < d - 1$ (Affine Subspaces):} An orthonormal $r$-frame $V_k \in \mathrm{St}(d, r)$ with offset $\mu_k$ defines \textbf{Soft K-Subspaces}.
  \item \textbf{$r = d - 1$ (Hyperplanes):} Any orthonormal $(d-1)$-frame $V_k \in \mathrm{St}(d, d-1)$ admits a unit normal $w_k \in S^{d-1}$, unique up to sign, completing an orthonormal basis of $\mathbb{R}^d$ so that $V_k V_k^\top + w_k w_k^\top = I_d$.
\end{itemize}

Substituting $I_d - V_k V_k^\top = w_k w_k^\top$ at $r = d - 1$ with bias $b_k = -w_k^\top \mu_k$ reduces the $(d-1)$-subspace residual directly to a single linear unit's squared pre-activation:
\[
\big\|(I_d - V_k V_k^\top)(x_n - \mu_k)\big\|_2^2 = \big\|w_k w_k^\top(x_n - \mu_k)\big\|_2^2 = \|w_k\|_2^2\,\big(w_k^\top x_n - w_k^\top \mu_k\big)^2 = \big(w_k^\top x_n + b_k\big)^2.
\]
This identity---verified over arbitrary fields as \texttt{subspace\_hyperplane\_codim1\_duality} in \texttt{SoftKSubspaces.lean} and confirmed numerically to \texttt{0.00e+00} loss difference and \texttt{1.57e-15} projector agreement in Section~\ref{sec:exact_exp}---shows that a $(d-1)$-dimensional \textbf{Soft K-Subspace} with top-$(d-1)$ eigenvectors $V_k$ is equivalent to a \textbf{Soft K-Plane ($L_2$)} with bottom eigenvector $w_k$.

\subsubsection*{2.\ The \texttt{PosSquare} vs.\ \texttt{NegSquare} Spectral Sign Duality}

Table~\ref{tab:taxonomy} also clarifies the relationship between \textbf{Soft K-Lines} (Row~4) and \textbf{Soft K-Planes ($L_2$)} (Row~7). Both architectures pass a unit-norm linear projection of $x$ through a squaring nonlinearity into an LSE loss:
\begin{itemize}
  \item \textbf{Soft K-Lines:} $a_k(x) = +\beta(v_k^\top x)^2$ (\texttt{Linear(no bias, unit-norm) -> PosSquare -> LSE}),
  \item \textbf{Soft K-Planes ($L_2$):} $a_k(x) = -\beta(w_k^\top x + b_k)^2$ (\texttt{Linear(unit-norm) -> NegSquare -> LSE}).
\end{itemize}

Reversing the sign of the square reverses the sign of the KKT Lagrange multiplier in Step~4, switching the M-step from \textbf{maximizing} captured Rayleigh variance $v_k^\top S_k^r v_k$ via the \textbf{top (largest) eigenvector} (\texttt{soft\_klines\_top\_eigenvector\_global\_min}) to \textbf{minimizing} normal residual variance $w_k^\top \Sigma_k^r w_k$ via the \textbf{bottom (smallest) eigenvector} (\texttt{soft\_kplanes\_bottom\_eigenvector\_global\_min}). Geometrically, \texttt{PosSquare} aligns $v_k$ with a 1D axis of maximum variance, whereas \texttt{NegSquare} aligns $w_k$ along the normal orthogonal to a $(d-1)$-dimensional subspace of high in-plane variance.

\subsubsection*{3.\ Historical Context for the Missing Cells in Columns 2 and 3}

Table~\ref{tab:taxonomy} also clarifies why several cells remained unpopulated in prior work. Multi-subspace modeling developed primarily at the two outer columns:
\begin{itemize}
  \item In \textbf{statistics and machine learning}, \citet{ghahramani1996} and \citet{tipping1999} introduced \emph{generative} Mixtures of Factor Analyzers and Probabilistic PCA (Column~3), modeling full $d \times d$ Gaussian densities $\mathcal{N}(\mu_k, W_k W_k^\top + \sigma_k^2 I_d)$ whose updates invert latent posterior covariances and estimate noise variances $\sigma_k^2$.
  \item In \textbf{mathematical programming}, \citet{bradley2000} introduced \emph{hard} K-Subspaces and $L_2$ K-Planes (Column~1) via deterministic Winner-Take-All alternating minimization, complemented by $L_1$ hyperplane fitting \citep{brooks2013}.
\end{itemize}

The intermediate manifold-constrained soft-competition regime in Column~2---soft LSE competition over Stiefel subspaces and unit-norm hyperplanes---arises naturally once one writes down the Neural EM objectives $-\sum_n \mathrm{LSE}(-\beta\|P_\perp(x_n - \mu_k)\|_2^2)$ and $-\sum_n \mathrm{LSE}(-\beta|w_k^\top x_n + b_k|^p)$. Similarly, in the hyperplane rows (Rows~7--8), a normalized generative density on $\mathbb{R}^d$ cannot assign finite probability mass to an unbounded $(d-1)$-dimensional hyperplane without modeling all $d$ covariance dimensions. While self-supervised encoders such as VICReg \citep{bardes2022} demonstrated empirically that batch variance penalties can prevent representation collapse without a generative density or decoder, smooth \textbf{InfoMax regularization} \citep{oursland2026} casts batch variance directly into log-determinant volume control through $\Sigma_{\text{batch}}$, populating Column~3 with \textbf{K-Factors}---a generalized-eigenvector hyperplane clustering algorithm with $2\lambda / N_k$ precision scaling and no decoder or full generative noise matrix.

\section{Step-by-Step Conversions Across the Family}\label{sec:conversions}

We now apply the six-step conversion procedure across each row of Table~\ref{tab:taxonomy}. Section~\ref{sec:centroids} walks through all six steps explicitly for zero-dimensional centroids under $L_2$ and $L_1$ norms. Sections~\ref{sec:kattention}--\ref{sec:kfactors} then proceed across cluster manifold dimension---from unit-sphere rays (\textbf{K-Attention}) to homogeneous lines (\textbf{Soft, Sparsemax, and Entmax K-Lines}), affine offset lines and $r$-subspaces (\textbf{Soft Offset K-Lines} and \textbf{Soft K-Subspaces}), constrained hyperplanes (\textbf{Soft K-Planes} $L_2$ and $L_1$), and unconstrained hyperplanes with InfoMax regularization (\textbf{K-Factors} $L_2$ and $L_1$, in both Post-Activation and Pre-Activation forms). Full algebraic proofs of intermediate lemmas appear in Appendix~\ref{app:derivations}, complete Knuth-style algorithm specifications appear in Appendix~\ref{app:pseudocode}, and all theorems are verified in the companion \texttt{NeuralEMFamily} Lean~4 package provided in the supplemental material.

Throughout this section, for any responsibility matrix $r \in (\Delta^{K-1})^N$ with positive cluster masses $N_k = \sum_{n=1}^N r_{nk} > 0$, we denote the responsibility-weighted cluster mean, uncentered second-moment scatter matrix, and centered cluster covariance matrix by
\begin{align*}
N_k &= \sum_{n=1}^N r_{nk}, & \mu_k^r &= \frac{1}{N_k}\sum_{n=1}^N r_{nk} x_n, \\
S_k^r &= \frac{1}{N_k}\sum_{n=1}^N r_{nk} x_n x_n^\top, & \Sigma_k^r &= \frac{1}{N_k}\sum_{n=1}^N r_{nk}(x_n - \mu_k^r)(x_n - \mu_k^r)^\top.
\end{align*}

\subsection{Zero-Dimensional Centroids: Soft/Hard K-Means (\texorpdfstring{$L_2$}{L2}) and K-Medians (\texorpdfstring{$L_1$}{L1})}\label{sec:centroids}

Zero-dimensional centroids parameterize each cluster by a location vector $\mu_k \in \mathbb{R}^d$ without directional parameters, requiring no volume regularizer ($\mathcal{R}(\mu) = 0$) because translating $\mu_k$ does not alter metric volume. Consider the $L_p^p$ distance architecture ($p \in \{2, 1\}$) with inverse temperature $\beta > 0$:
\[
a_{nk}(\mu) = -\beta \|x_n - \mu_k\|_p^p = -\beta \sum_{i=1}^d |x_{ni} - \mu_{ki}|^p, \qquad \mathcal{L}_p(\mu) = -\sum_{n=1}^N \log \sum_{k=1}^K \exp\!\big(a_{nk}(\mu)\big).
\]

\subsubsection*{Executing the Six-Step Procedure}

\paragraph{Step 1 (Isolate LSE \& Shifts).}
The activations $a_{nk}(\mu_k)$ decouple across $\mu_1, \dots, \mu_K$ and contain no component-independent baseline ($c(x_n) = 0$).

\paragraph{Step 2 (Differentiate Component Activations).}
\begin{itemize}
  \item \emph{Quadratic case ($p = 2$):} Differentiating $a_{nm}(\mu) = -\beta \sum_{j=1}^d (x_{nj} - \mu_{mj})^2$ with respect to coordinate $\mu_{ki}$ from product and coordinate Kronecker rules (\texttt{KMeansEquivalence.partial\_negSqL2Act}) gives
  \[
  \frac{\partial a_{nm}(\mu)}{\partial \mu_{ki}} = 2\beta (x_{ni} - \mu_{ki})\,\delta_{mk}.
  \]
  \item \emph{Absolute-value case ($p = 1$):} Because $|x_{ni} - \mu_{ki}|$ is convex in $\mu_{ki}$, the convex subdifferential of $-\sum_n r_{nk} a_{nk}$ is given coordinate-wise by $-\beta s_{nki}$, where $s_{nki} \in \partial_{u}|u|\big|_{u = x_{ni} - \mu_{ki}} \subseteq [-1, 1]$ satisfies $s_{nki}(x_{ni} - \mu_{ki}) = |x_{ni} - \mu_{ki}|$.
\end{itemize}

\paragraph{Step 3 (Aggregate Over the Dataset).}
Substituting Step~2 into Theorem~\ref{thm:core_grad} collapses the sum over components via $\delta_{mk}$ and produces the decoupled batch operators:
\[
\nabla_{\mu_k}\mathcal{L}_2(\mu) = -2\beta \sum_{n=1}^N r_{nk}(\mu)(x_n - \mu_k) = 2\beta N_k(\mu)\big(\mu_k - \mu_k^r(\mu)\big), \qquad \partial_{\mu_{ki}}\mathcal{L}_1(\mu) \ni -\beta \sum_{n=1}^N r_{nk}(\mu)\,s_{nki}.
\]
The $p = 2$ expression gives the global preconditioning identity (Proposition~1b) across $\mathbb{R}^{K \times d}$ prior to imposing stationarity.

\paragraph{Step 4 (Impose Frozen-Responsibility Stationarity).}
Holding $r_{nk} = r_{nk}^{(t)}$ fixed at iterate $t$ yields the M-step stationarity conditions:
\[
\sum_{n=1}^N r_{nk}^{(t)}(x_n - \mu_k) = 0 \quad (p = 2), \qquad 0 \in \sum_{n=1}^N r_{nk}^{(t)}\,\partial_{\mu_{ki}}|x_{ni} - \mu_{ki}| \quad (p = 1,\; i = 1, \dots, d).
\]

\paragraph{Step 5 (Solve Symbolically \& Certify Global Optimality).}
\begin{itemize}
  \item \emph{For $p = 2$ (\texttt{KMeansEquivalence.lean}):} Since $N_k^{(t)} = \sum_{n=1}^N r_{nk}^{(t)} > 0$, solving the linear equation gives $\mu_k^* = \mu_k^r = \frac{1}{N_k^{(t)}}\sum_{n=1}^N r_{nk}^{(t)} x_n$ (\texttt{neural\_soft\_kmeans\_stationary\_iff\_em\_fixed\_point}). Expanding $x_n - \mu_k = (x_n - \mu_k^r) + (\mu_k^r - \mu_k)$ yields the Huygens--Steiner decomposition (\texttt{huygens\_steiner\_identity}),
  \[
  \sum_{n=1}^N r_{nk}^{(t)}\|x_n - \mu_k\|_2^2 = \sum_{n=1}^N r_{nk}^{(t)}\|x_n - \mu_k^r\|_2^2 + N_k^{(t)}\|\mu_k^r - \mu_k\|_2^2,
  \]
  certifying $\mu_k^r$ as the unique global minimizer over $\mathbb{R}^d$ (\texttt{weighted\_mean\_global\_min}).

  \item \emph{For $p = 1$ (\texttt{SoftKMedians.lean}):} Each coordinate $i \in \{1, \dots, d\}$ separates into a 1D weighted $L_1$ problem $\min_{m \in \mathbb{R}} \sum_{n=1}^N r_{nk}^{(t)}|x_{ni} - m|$. Over any linearly ordered field, Theorems \texttt{median\_mass\_balance\_gives\_subgradient} and \texttt{subgradient\_implies\_median\_mass\_balance} establish the two-way equivalence: subgradient witnesses $s_{nki} \in [-1, 1]$ with $s_{nki}(x_{ni} - m^*) = |x_{ni} - m^*|$ and $\sum_{n=1}^N r_{nk}^{(t)} s_{nki} = 0$ exist if and only if $m^*$ satisfies the order-statistic balance condition
  \[
  \Big|\sum_{n:\, x_{ni} > m^*} r_{nk}^{(t)} - \sum_{n:\, x_{ni} < m^*} r_{nk}^{(t)}\Big| \le \sum_{n:\, x_{ni} = m^*} r_{nk}^{(t)}.
  \]
  Sorting $\{x_{ni}\}_{n=1}^N$ and selecting the first order statistic whose cumulative responsibility reaches $\frac{1}{2}N_k^{(t)}$ satisfies this condition in $O(N \log N)$ time, and \texttt{soft\_kmedians\_mstep\_global\_min} certifies global $d$-dimensional optimality via \texttt{mul\_le\_fAbs}.
\end{itemize}

\paragraph{Step 6 (Assemble Explicit EM \& Zero-Temperature Limit).}
Pairing the softmax E-step with these M-steps yields \textbf{Soft K-Means} ($p = 2$) and \textbf{Soft K-Medians} ($p = 1$). Replacing \texttt{LSE} with \texttt{max} ($\tau \to 0$) recovers classical K-Means sum-of-squared-errors (\texttt{neural\_wta\_loss\_eq\_classical\_kmeans\_sse}) and K-Medians Manhattan distortion (\texttt{neural\_wta\_l1\_eq\_classical\_kmedians}), with non-increasing distortion at each alternating step (\texttt{hard\_kmeans\_lloyd\_monotone}, \texttt{hard\_kmedians\_lloyd\_monotone}).

\subsection{Directional Prototypes on \texorpdfstring{$S^{d-1}$}{S\^{}\{d-1\}}: Spherical K-Means and K-Attention}\label{sec:kattention}

Consider next a single-head dot-product attention mechanism over query vectors $\{q_n\}_{n=1}^N \subset \mathbb{R}^d$ and $K$ learnable keys $\mathbf{K} = \{k_k\}_{k=1}^K \subset S^{d-1}$ constrained to the unit sphere ($\|k_k\|_2^2 = 1$), with scaling $\beta = 1/\sqrt{d}$ \citep{vaswani2017}:
\[
a_{nk}(\mathbf{K}) = \beta (q_n \cdot k_k), \qquad \mathcal{L}_{\text{attn}}(\mathbf{K}) = -\sum_{n=1}^N \log \sum_{k=1}^K \exp\!\big(\beta (q_n \cdot k_k)\big) + \sum_{k=1}^K \frac{\lambda_k}{2}\big(\|k_k\|_2^2 - 1\big).
\]
Here the sphere Lagrangian $\mathcal{R}(\mathbf{K}) = \sum_{k=1}^K \frac{\lambda_k}{2}(\|k_k\|_2^2 - 1)$ provides Column-2 volume control, preventing unbounded key norms ($\|k_k\|_2 \to \infty$).

\subsubsection*{Gradients, Antipodal Root Selection, and Value Compilation}

Differentiating $\mathcal{L}_{\text{attn}}$ (\texttt{KAttention.neural\_kattention\_grad}) gives
\[
\nabla_{k_k}\mathcal{L}_{\text{attn}}(\mathbf{K}) = -\beta \sum_{n=1}^N r_{nk} q_n + \lambda_k k_k, \qquad r_{nk} = \mathrm{softmax}\!\left(\frac{q_n \cdot k_1}{\sqrt{d}}, \dots, \frac{q_n \cdot k_K}{\sqrt{d}}\right)_k.
\]
Holding $r_{nk}$ fixed and letting $m_k = \sum_{n=1}^N r_{nk} q_n$ with norm $s_k = \|m_k\|_2 > 0$, KKT stationarity $\lambda_k k_k = \beta m_k$ with $\|k_k\|_2^2 = 1$ implies $\lambda_k^2 = \beta^2 s_k^2$, yielding two antipodal stationary points on $S^{d-1}$: $k_k^+ = +m_k / s_k$ ($\lambda_k = +\beta s_k$) and $k_k^- = -m_k / s_k$ ($\lambda_k = -\beta s_k$).

To identify the global minimizer of the M-step objective $J_k(u) = -\beta (m_k \cdot u)$ over $u \in S^{d-1}$ without square-root calculus (\texttt{KAttention.spherical\_mstep\_global\_min}), we expand $\|s_k u - m_k\|_2^2 \ge 0$ for any unit vector $\|u\|_2^2 = 1$:
\[
0 \le \|s_k u - m_k\|_2^2 = s_k^2\|u\|_2^2 - 2 s_k(m_k \cdot u) + \|m_k\|_2^2 = 2 s_k\big(s_k - m_k \cdot u\big).
\]
Dividing by $2 s_k > 0$ gives $m_k \cdot u \le s_k = m_k \cdot k_k^+$ over any ordered field, certifying $k_k^* = +m_k / \|m_k\|_2$ as the global minimizer on $S^{d-1}$ and $-m_k / \|m_k\|_2$ as the antipodal maximizer (\texttt{spherical\_antipodal\_comparison}). When paired with value vectors $\{v_k\}_{k=1}^K \subset \mathbb{R}^{d_v}$ predicting targets $\{y_n\}_{n=1}^N$ under responsibility-weighted squared error $\frac{1}{2}\sum_{n=1}^N \sum_{k=1}^K r_{nk}\|y_n - v_k\|_2^2$, Step~5 yields the Nadaraya--Watson kernel average (\texttt{attention\_value\_mstep\_iff}).

\begin{algbox}{Compiled Algorithm --- K-Attention (Algorithm~A, Appendix~\ref{app:alg_kattention})}
\begin{itemize}[leftmargin=1.5em,itemsep=2pt,topsep=2pt]
  \item \textbf{E-step (Attention Weights):} $r_{nk}^{(t)} \leftarrow \mathrm{softmax}\!\big((q_n \cdot k_1^{(t)})/\sqrt{d}, \dots, (q_n \cdot k_K^{(t)})/\sqrt{d}\big)_k$.
  \item \textbf{M-step (Normalized Query Resultant \& Values):}
  \[
  k_k^{(t+1)} \leftarrow \frac{\sum_{n=1}^N r_{nk}^{(t)} q_n}{\big\|\sum_{n=1}^N r_{nk}^{(t)} q_n\big\|_2}, \qquad v_k^{(t+1)} \leftarrow \frac{1}{N_k^{(t)}}\sum_{n=1}^N r_{nk}^{(t)} y_n.
  \]
\end{itemize}
\end{algbox}

At training time, dot-product attention therefore implements Soft Spherical K-Means paired with Nadaraya--Watson value regression: its forward softmax evaluates E-step responsibilities on $S^{d-1}$, its normalized-query key update forms the parameter-learning dual to inference-time continuous Hopfield query retrieval over fixed patterns \citep{ramsauer2021}, and its $\tau \to 0$ limit recovers \citet{dhillon2001}'s Hard Spherical K-Means (\texttt{hard\_spherical\_kmeans\_monotone}).

\subsection{Homogeneous Lines Through the Origin (\texttt{dim 1}): Soft, Sparsemax, and Entmax K-Lines}\label{sec:klines}

Suppose next that each cluster manifold $k$ is a 1D subspace $\mathrm{span}(v_k)$ through the origin spanned by a unit vector $v_k \in S^{d-1}$ ($\|v_k\|_2^2 = 1$). Unlike directional rays on $S^{d-1}$, a line through the origin is invariant to sign reversal ($\mathrm{span}(v_k) = \mathrm{span}(-v_k)$). Orthogonal projection of $x_n$ onto $\mathrm{span}(v_k)$ is $(v_k^\top x_n)v_k$, giving the negated orthogonal squared residual:
\[
a_{nk}^{\text{orth}}(V) = -\beta \big\|x_n - (v_k^\top x_n)v_k\big\|_2^2, \qquad \mathcal{R}(V) = \sum_{k=1}^K \lambda_k\big(\|v_k\|_2^2 - 1\big).
\]

\subsubsection*{Pythagorean Shift Cancellation Beyond \texttt{LSE}}

At Step~1, expanding the squared norm under $\|v_k\|_2^2 = 1$ gives the Pythagorean decomposition (\texttt{SoftKSubspaces.lineOrthRes\_sqNorm}):
\[
a_{nk}^{\text{orth}}(V) = -\beta\Big(\|x_n\|_2^2 - 2(v_k^\top x_n)^2 + (v_k^\top x_n)^2\|v_k\|_2^2\Big) = \underbrace{-\beta\|x_n\|_2^2}_{c(x_n)\text{ (independent of }k, V\text{)}} + \;\beta (v_k^\top x_n)^2.
\]
By Proposition~1a (\texttt{general\_shift\_invariance\_beyond\_lse} and \texttt{soft\_klines\_estep\_from\_orth\_residual}), the baseline $c(x_n) = -\beta\|x_n\|_2^2$ cancels inside \texttt{softmax} as well as inside any shift-invariant responsibility operator $\mathcal{S}(a_n + c(x_n)\mathbf{1}_K) = \mathcal{S}(a_n)$. Consequently:
\begin{itemize}
  \item Orthogonal line clustering under \texttt{LSE} (\textbf{Soft K-Lines}) has the same E-step responsibilities and M-step gradients as a bias-free \texttt{Linear(unit-norm) -> PosSquare -> LSE} network with $a_{nk}^{\text{pos}}(V) = +\beta(v_k^\top x_n)^2$; and
  \item Replacing \texttt{softmax} with \texttt{sparsemax} or Tsallis $\alpha$-\texttt{entmax} defines \textbf{Sparsemax K-Lines} and \textbf{Entmax K-Lines}, assigning exact zero responsibility ($r_{nk} = 0$) to poorly aligned lines while sharing the same M-step.
\end{itemize}

\subsubsection*{Spectral M-Step and Top-Eigenvector Selection}

Differentiating $\mathcal{L}_{\text{lines}}(V) = -\sum_{n=1}^N \mathrm{LSE}_k(+\beta(v_k^\top x_n)^2) + \sum_{k=1}^K \lambda_k(\|v_k\|_2^2 - 1)$ (\texttt{neural\_soft\_klines\_grad}) gives
\[
\nabla_{v_k}\mathcal{L}_{\text{lines}}(V) = -2\beta \sum_{n=1}^N r_{nk}(v_k^\top x_n)x_n + 2\lambda_k v_k = -2\beta N_k S_k^r v_k + 2\lambda_k v_k.
\]
Setting $\nabla_{v_k}\mathcal{L}_{\text{lines}} = 0$ with $\lambda_k = \beta N_k \gamma_k$ gives the eigenvalue equation $S_k^r v_k = \gamma_k v_k$ (\texttt{soft\_klines\_stationary\_iff\_eigenvector}), where $\gamma_k = v_k^\top S_k^r v_k$ is the weighted second moment captured along $v_k$. Because the M-step minimizes $-\sum_{n=1}^N r_{nk}\beta(v_k^\top x_n)^2 = -\beta N_k(v_k^\top S_k^r v_k)$ over $\|v_k\|_2^2 = 1$, Rayleigh--Ritz optimality (\texttt{soft\_klines\_top\_eigenvector\_global\_min}) selects the \textbf{top (largest-eigenvalue) unit eigenvector} of $S_k^r$:

\begin{algbox}{Compiled Algorithm --- Soft / Sparsemax / Entmax K-Lines (Algorithm~L, Appendix~\ref{app:alg_klines})}
\begin{itemize}[leftmargin=1.5em,itemsep=2pt,topsep=2pt]
  \item \textbf{E-step:} $r_{nk}^{(t)} \leftarrow \mathcal{S}\!\big(\beta(v_1^{(t)\top} x_n)^2, \dots, \beta(v_K^{(t)\top} x_n)^2\big)_k$, where $\mathcal{S} \in \{\mathrm{softmax}, \mathrm{sparsemax}, \alpha\text{-}\mathrm{entmax}, \arg\max\}$.
  \item \textbf{M-step:} $S_k^r \leftarrow \frac{1}{N_k^{(t)}}\sum_{n=1}^N r_{nk}^{(t)} x_n x_n^\top$, $\quad v_k^{(t+1)} \leftarrow \mathrm{top\_eigenvector}(S_k^r)$.
\end{itemize}
\end{algbox}

\subsection{Offset Lines (\texttt{dim 1}) and Subspaces (\texttt{dim r}): Soft Offset K-Lines \& Soft K-Subspaces}\label{sec:ksubspaces}

To allow lines and higher-dimensional subspaces to be offset from the origin, each cluster manifold $k$ is parameterized by a translation vector $\mu_k \in \mathbb{R}^d$ and an orthonormal Stiefel basis $V_k \in \mathrm{St}(d, r) = \{V \in \mathbb{R}^{d \times r} : V^\top V = I_r\}$ ($1 \le r < d$; $r = 1$ gives \textbf{Soft Offset K-Lines}, and general $r$ gives \textbf{Soft K-Subspaces}). Letting $P_\perp(V_k) = I_d - V_k V_k^\top$ denote the orthogonal complement projector, the Neural EM objective uses
\[
a_{nk}(\mu, V) = -\beta \big\|(I_d - V_k V_k^\top)(x_n - \mu_k)\big\|_2^2, \qquad \mathcal{R}(V) = \sum_{k=1}^K \mathrm{tr}\!\Big(\Lambda_k\big(V_k^\top V_k - I_r\big)\Big),
\]
where $\Lambda_k = \Lambda_k^\top \in \mathbb{R}^{r \times r}$ enforces Stiefel orthonormality. Because $\mu_k$ depends on $k$, expanding $\|(I_d - V_k V_k^\top)(x_n - \mu_k)\|_2^2 = \|x_n - \mu_k\|_2^2 - \|V_k^\top(x_n - \mu_k)\|_2^2$ (\texttt{stiefel\_pythagoras\_residual}) no longer yields a $k$-independent norm baseline.

\subsubsection*{Centroid Gauge Orbit ($\mu_k = \mu_k^r + V_k \alpha$)}

Because $P_\perp(V_k)$ is symmetric and idempotent ($P_\perp^\top = P_\perp = P_\perp^2$), differentiating $\mathcal{L}(\mu, V)$ with respect to $\mu_k$ gives
\[
\nabla_{\mu_k}\mathcal{L}(\mu, V) = -2\beta \sum_{n=1}^N r_{nk}(I_d - V_k V_k^\top)(x_n - \mu_k) = 2\beta N_k (I_d - V_k V_k^\top)(\mu_k - \mu_k^r).
\]
One cannot cancel $(I_d - V_k V_k^\top)$ from $(I_d - V_k V_k^\top)(\mu_k - \mu_k^r) = 0$ to conclude $\mu_k = \mu_k^r$: for any $\alpha \in \mathbb{R}^r$, translating $\mu_k \mapsto \mu_k + V_k \alpha$ moves the anchor point parallel to the flat $\mu_k + \mathrm{span}(V_k)$ without altering the flat, leaving $(I_d - V_k V_k^\top)(x_n - (\mu_k + V_k \alpha)) = (I_d - V_k V_k^\top)(x_n - \mu_k)$ unchanged (\texttt{soft\_ksubspaces\_gauge\_invariance}). Because $I_d - V_k V_k^\top$ has rank-$r$ nullspace $\mathrm{span}(V_k)$, Theorem \texttt{soft\_ksubspaces\_mu\_gauge\_orbit\_iff} characterizes the full stationary set:
\[
\nabla_{\mu_k}\mathcal{L}(\mu, V) = 0 \quad \Longleftrightarrow \quad \exists \alpha \in \mathbb{R}^r,\;\; \mu_k = \mu_k^r + V_k \alpha \qquad \big(\text{with } \alpha = V_k^\top(\mu_k - \mu_k^r)\big).
\]
This characterization has two practical consequences:
\begin{enumerate}
  \item \textbf{Canonical Gauge Fixing in Step~4:} Imposing the orthogonal centering gauge $\mathcal{G}_k(\mu_k, V_k) \equiv V_k^\top(\mu_k - \mu_k^r) = 0$ sets $\alpha = 0$ and selects $\mu_k^* = \mu_k^r$ uniquely (\texttt{soft\_ksubspaces\_mu\_stationary\_iff}) via $\mu_k - \mu_k^r = (I_d - V_k V_k^\top)(\mu_k - \mu_k^r) + V_k V_k^\top(\mu_k - \mu_k^r)$.
  \item \textbf{Gauge-Aware GD vs.\ EM Comparison:} Because $\nabla_{\mu_k}\mathcal{L}$ lies in $\mathrm{range}(I_d - V_k V_k^\top) = \mathrm{span}(V_k)^\perp$, unconstrained gradient descent on $\mu_k$ has zero gradient along $\mathrm{span}(V_k)$ and preserves subspace-parallel offsets $\alpha \neq 0$. As verified in Section~\ref{sec:exact_exp} (Figure~\ref{fig:gd_vs_em}c), raw iterates $\mu_k^{\text{GD}}$ and $\mu_k^{\text{EM}} = \mu_k^r$ differ by $\|V_k^\top(\mu_k^{\text{GD}} - \mu_k^r)\|_2 = O(1)$, whereas the gauge-invariant orthogonal flat offset $(I_d - V_k V_k^\top)\mu_k$ agrees to $10^{-14}$.
\end{enumerate}

\subsubsection*{Stiefel Basis Update and Codimension-1 Duality}

Because $(I_d - V_k V_k^\top)(x_n - (\mu_k^r + V_k \alpha)) = (I_d - V_k V_k^\top)(x_n - \mu_k^r)$ for every $\alpha \in \mathbb{R}^r$, substituting any point on the stationary centroid orbit into the Stiefel gradient gives
\[
\nabla_{V_k}\mathcal{L}(\mu, V) = -2\beta N_k \Sigma_k^r V_k + 2 V_k \Lambda_k = 0 \quad \Longleftrightarrow \quad \Sigma_k^r V_k = V_k \tilde{\Lambda}_k \quad (\tilde{\Lambda}_k = (\beta N_k)^{-1}\Lambda_k),
\]
verified in \texttt{soft\_ksubspaces\_stiefel\_stationarity\_iff}. By \texttt{stiefel\_pythagoras\_residual}, the M-step residual equals $\beta N_k\big(\mathrm{tr}(\Sigma_k^r) - \mathrm{tr}(V_k^\top \Sigma_k^r V_k)\big)$. By Ky Fan's trace inequality, maximizing $\mathrm{tr}(V_k^\top \Sigma_k^r V_k)$ over $V_k^\top V_k = I_r$ selects the \textbf{top $r$ orthonormal eigenvectors} of $\Sigma_k^r$:

\begin{algbox}{Compiled Algorithm --- Soft K-Subspaces \& Soft Offset K-Lines (Algorithm~S, Appendix~\ref{app:alg_ksubspaces})}
\begin{itemize}[leftmargin=1.5em,itemsep=2pt,topsep=2pt]
  \item \textbf{E-step:} $r_{nk}^{(t)} \leftarrow \mathrm{softmax}_k\!\Big(-\beta\big(\|x_n - \mu_k^{(t)}\|_2^2 - \|V_k^{(t)\top}(x_n - \mu_k^{(t)})\|_2^2\big)\Big)$.
  \item \textbf{M-step (Canonical Gauge):} $\mu_k^{(t+1)} \leftarrow \mu_k^r = \frac{1}{N_k^{(t)}}\sum_{n=1}^N r_{nk}^{(t)} x_n$, $\quad V_k^{(t+1)} \leftarrow \mathrm{top\_eigenvectors}_r(\Sigma_k^r)$.
\end{itemize}
\end{algbox}

At $r = d - 1$, $V_k V_k^\top + w_k w_k^\top = I_d$ identifies the top-$(d-1)$ subspace basis $V_k$ with the unit normal $w_k$ spanning the \textbf{bottom} 1D eigenspace of $\Sigma_k^r$ (\texttt{subspace\_hyperplane\_codim1\_duality}).

\subsection{Constrained Hyperplanes (\texttt{codim 1}): Soft K-Planes (\texorpdfstring{$L_2$}{L2} and \texorpdfstring{$L_1$}{L1})}\label{sec:kplanes}

A single constrained linear layer followed by a symmetric distance activation and LSE pooling, \texttt{Linear(unit-norm) -> NegSquare / NegAbs -> LSE}, is given by
\[
z_{nk} = w_k^\top x_n + b_k, \qquad a_{nk}(W, b) = -\beta |z_{nk}|^p \;\;(p \in \{2, 1\}), \qquad \mathcal{R}(W) = \sum_{k=1}^K \lambda_k\big(\|w_k\|_2^2 - 1\big).
\]
Each unit $(w_k, b_k)$ defines a codimension-1 hyperplane $H_k = \{x \in \mathbb{R}^d : w_k^\top x + b_k = 0\}$ at signed normal distance $z_{nk}$ from $x_n$.

\subsubsection*{Joint $(W, b)$ Compilation and Spectral Sign Reversal for $L_2$ ($p = 2$)}

Differentiating $\mathcal{L}_{\text{planes}}(W, b)$ with respect to $b_k$ (\texttt{neural\_soft\_kplanes\_grad\_b}) and $w_{ki}$ (\texttt{neural\_soft\_kplanes\_grad\_w}) in \texttt{SoftKPlanesAndKFactors.lean} gives
\[
\frac{\partial \mathcal{L}_{\text{planes}}}{\partial b_k} = 2\beta \sum_{n=1}^N r_{nk}(w_k^\top x_n + b_k), \qquad \nabla_{w_k}\mathcal{L}_{\text{planes}} = 2\beta \sum_{n=1}^N r_{nk}(w_k^\top x_n + b_k)x_n + 2\lambda_k w_k.
\]
Setting $\partial \mathcal{L}_{\text{planes}} / \partial b_k = 0$ fixes the bias to the negative projected cluster centroid,
\[
b_k = -w_k^\top \mu_k^r,
\]
so that $H_k$ passes through $\mu_k^r$. Substituting $b_k = -w_k^\top \mu_k^r$ into $\nabla_{w_k}\mathcal{L}_{\text{planes}}$ and using $\sum_{n=1}^N r_{nk}\big(w_k^\top(x_n - \mu_k^r)\big)x_n = N_k \Sigma_k^r w_k$ (\texttt{sum\_centered\_proj\_mul\_x\_eq\_cov}) reduces joint stationarity under $\lambda_k = -\beta N_k \gamma_k$ to the centered eigenvalue problem (\texttt{soft\_kplanes\_stationary\_iff\_centered\_eigenvector}):
\[
\nabla_{b_k}\mathcal{L}_{\text{planes}} = 0 \;\land\; \nabla_{w_k}\mathcal{L}_{\text{planes}} = 0 \quad \Longleftrightarrow \quad b_k = -w_k^\top \mu_k^r \;\land\; \Sigma_k^r w_k = \gamma_k w_k.
\]
Unlike \textbf{Soft K-Lines} (Section~\ref{sec:klines}, where $-2\beta N_k S_k^r v_k + 2\lambda_k v_k = 0$ rewards variance along $v_k$), \texttt{NegSquare} carries a positive leading sign ($+2\beta N_k \Sigma_k^r w_k + 2\lambda_k w_k = 0$). At $b_k = -w_k^\top \mu_k^r$, the M-step objective equals $+\beta \sum_{n=1}^N r_{nk}(w_k^\top(x_n - \mu_k^r))^2 = +\beta N_k(w_k^\top \Sigma_k^r w_k) = +\beta N_k \gamma_k$. Global M-step optimality over $\|w_k\|_2^2 = 1$ therefore selects the \textbf{bottom (smallest-eigenvalue) unit eigenvector} of $\Sigma_k^r$ (\texttt{soft\_kplanes\_bottom\_eigenvector\_global\_min}), orienting $w_k$ along the cluster's minimum-variance normal direction:

\begin{algbox}{Compiled Algorithm --- Soft K-Planes, $L_2$ (Algorithm~P, Appendix~\ref{app:alg_kplanes})}
\begin{itemize}[leftmargin=1.5em,itemsep=2pt,topsep=2pt]
  \item \textbf{E-step:} $r_{nk}^{(t)} \leftarrow \mathrm{softmax}_k\!\big(-\beta(w_k^{(t)\top} x_n + b_k^{(t)})^2\big)$.
  \item \textbf{M-step:} $w_k^{(t+1)} \leftarrow \mathrm{bottom\_eigenvector}(\Sigma_k^r)$, $\quad b_k^{(t+1)} \leftarrow -w_k^{(t+1)\top}\mu_k^r$.
\end{itemize}
\end{algbox}

\subsubsection*{Outlier-Robust $L_1$ Compilation via Exact Median Bias and Variational IRLS ($p = 1$)}

Replacing quadratic penalties with absolute normal residuals $a_{nk} = -\beta|w_k^\top x_n + b_k|$ (\textbf{Soft K-Planes $L_1$}) gives the M-step objective $\beta \sum_{n=1}^N r_{nk}|w_k^\top x_n + b_k|$ over $\|w_k\|_2 = 1, b_k \in \mathbb{R}$---the soft multi-hyperplane counterpart to $L_1$ hyperplane fitting \citep{brooks2013}:
\begin{enumerate}
  \item \textbf{Exact Bias Update (\texttt{soft\_kplanes\_l1\_bias\_global\_min}):} For any fixed normal $w_k$, $b_k^* = -\mathrm{weighted\_median}_n(w_k^\top x_n; r_{nk})$ globally minimizes $\beta \sum_{n=1}^N r_{nk}|w_k^\top x_n + b_k|$ over $\mathbb{R}$.
  \item \textbf{Variational IRLS Normal Update (\texttt{irls\_weiszfeld\_majorizer\_bound}):} For smoothed $|z|_\eta = \sqrt{z^2 + \eta^2}$ ($\eta > 0$), expanding $(|z|_\eta - |z^{(m)}|_\eta)^2 \ge 0$ gives the quadratic majorizer
  \[
  |z|_\eta \le \frac{z^2 + \eta^2}{2|z^{(m)}|_\eta} + \frac{1}{2}|z^{(m)}|_\eta,
  \]
  with equality at $z = z^{(m)}$. Defining reweighted responsibilities $\tilde{r}_{nk}^{(m)} = r_{nk} / |w_k^{(m)\top} x_n + b_k^{(m)}|_\eta$ reduces each majorized normal update to \textbf{Soft K-Planes ($L_2$)}, updating $w_k^{(m+1)}$ as the bottom unit eigenvector of the $\tilde{r}_{nk}^{(m)}$-weighted centered covariance:
\end{enumerate}

\begin{algbox}{Compiled Algorithm --- Robust Soft K-Planes, $L_1$ (Algorithm~R, Appendix~\ref{app:alg_kplanes})}
\begin{itemize}[leftmargin=1.5em,itemsep=2pt,topsep=2pt]
  \item \textbf{E-step:} $r_{nk}^{(t)} \leftarrow \mathrm{softmax}_k\!\big(-\beta|w_k^{(t)\top} x_n + b_k^{(t)}|\big)$.
  \item \textbf{M-step (Median Bias + Variational IRLS):} Alternate $b_k \leftarrow -\mathrm{weighted\_median}_n(w_k^\top x_n; r_{nk})$ with $w_k \leftarrow \mathrm{bottom\_eigenvector}(\tilde{\Sigma}_k^r)$ under majorizer weights $\tilde{r}_{nk} = r_{nk} / \sqrt{(w_k^\top x_n + b_k)^2 + \eta^2}$.
\end{itemize}
\end{algbox}

\subsection{Unconstrained Hyperplanes + InfoMax Regularization: K-Factors (\texorpdfstring{$L_2$}{L2} and \texorpdfstring{$L_1$}{L1}, Post- \& Pre-Activation)}\label{sec:kfactors}

Removing the unit-norm constraint ($w_k \in \mathbb{R}^d, b_k \in \mathbb{R}$ unconstrained) populates Column~3 of the hyperplane rows. Writing $w_k = \|w_k\|_2\,\hat{w}_k$ ($\hat{w}_k \in S^{d-1}$), the squared activation $-z_{nk}^2 = -\|w_k\|_2^2(\hat{w}_k^\top x_n + \hat{b}_k)^2$ endows cluster $k$ with a learned inverse normal variance $\|w_k\|_2^2 = (2\sigma_{\perp,k}^2)^{-1}$.

To prevent scale collapse ($w_k \to 0$; \citealt{oursland2025}), we pair $-\sum_{n=1}^N \mathrm{LSE}_k(-|z_{nk}|^p)$ with batch InfoMax regularization \citep{oursland2026} in one of two forms:
\begin{enumerate}
  \item \textbf{Post-Activation InfoMax Regularization \citep{oursland2026}:}
  \[
  \mathcal{L}_{\text{post}}(W, b) = -\sum_{n=1}^N \log \sum_{k=1}^K \exp\!\big(-|w_k^\top x_n + b_k|^p\big) - \lambda \sum_{k=1}^K \log \mathrm{Var}_{\text{batch}}\!\big(|w_k^\top x + b_k|^p\big).
  \]
  Under a Gaussian batch approximation $x \sim \mathcal{N}(\bar{x}, \Sigma_{\text{batch}})$ with centered bias $b_k = -w_k^\top \mu_k^r$, $z_k$ has variance $\sigma_k^2 = w_k^\top \Sigma_{\text{batch}} w_k$, mean shift $\delta_k = w_k^\top(\bar{x} - \mu_k^r)$, and second moment $\mathbb{E}_{\text{batch}}[z_k^2] = \sigma_k^2 + \delta_k^2 = w_k^\top M_k w_k$ where $M_k = \Sigma_{\text{batch}} + (\bar{x} - \mu_k^r)(\bar{x} - \mu_k^r)^\top \succ 0$. Approximating $\mathrm{Var}_{\text{batch}}(z_k^2) \approx 2(w_k^\top M_k w_k)^2$ ($p=2$) and $\mathrm{Var}_{\text{batch}}(|z_k|) \approx (1 - 2/\pi)(w_k^\top M_k w_k)$ ($p=1$) yields the log-quadratic regularizer $-\alpha_p \lambda \sum_{k=1}^K \log(w_k^\top M_k w_k)$ ($\alpha_2 = 2, \alpha_1 = 1$). As verified in \texttt{SoftKPlanesAndKFactors.infomax\_noncentral\_fourth\_order\_gap}, for $p = 2$ the exact non-central Gaussian variance is $2\sigma_k^4 + 4\sigma_k^2\delta_k^2$, so
  \[
  2(w_k^\top M_k w_k)^2 - \mathrm{Var}_{\text{Gaussian}}(z_k^2) = 2(\sigma_k^2 + \delta_k^2)^2 - \big(2\sigma_k^4 + 4\sigma_k^2\delta_k^2\big) = 2\delta_k^4,
  \]
  matching both $2\sigma_k^4$ and the quadratic shift $4\sigma_k^2\delta_k^2$ and differing only at fourth order $2\delta_k^4$.

  \item \textbf{Pre-Activation InfoMax Regularization (Exact K-Factors):}
  \[
  \mathcal{L}_{\text{pre}}(W, b) = -\sum_{n=1}^N \log \sum_{k=1}^K \exp\!\big(-|w_k^\top x_n + b_k|^p\big) - \alpha_p \lambda \sum_{k=1}^K \log \mathrm{Var}_{\text{batch}}(w_k^\top x + b_k).
  \]
  Because $\mathrm{Var}_{\text{batch}}(w_k^\top x + b_k) = \frac{1}{N}\sum_{n=1}^N (w_k^\top(x_n - \bar{x}))^2 = w_k^\top \Sigma_{\text{batch}} w_k$ holds identically on any dataset and does not depend on $b_k$, Pre-Activation InfoMax regularization reduces directly to $-\alpha_p \lambda \sum_{k=1}^K \log(w_k^\top M_k w_k)$ with $M_k = \Sigma_{\text{batch}}$.
\end{enumerate}

\subsubsection*{Joint $(W, b)$ Compilation and Single-Scalar $\gamma_k$ Equivalence ($p = 2$)}

Differentiating $\mathcal{L}_{\text{KF}}(W, b) = -\sum_{n=1}^N \mathrm{LSE}_k(-(w_k^\top x_n + b_k)^2) - 2\lambda \sum_{k=1}^K \log(w_k^\top M_k w_k)$ ($M_k = M_k^\top \succ 0$) from scalar rules (\texttt{neural\_kfactors\_l2\_grad\_b}, \texttt{neural\_kfactors\_l2\_grad\_w}) gives
\[
\frac{\partial \mathcal{L}_{\text{KF}}}{\partial b_k} = 2\sum_{n=1}^N r_{nk}(w_k^\top x_n + b_k), \qquad \nabla_{w_k}\mathcal{L}_{\text{KF}} = 2\sum_{n=1}^N r_{nk}(w_k^\top x_n + b_k)x_n - \frac{4\lambda}{w_k^\top M_k w_k} M_k w_k.
\]
Setting $\partial \mathcal{L}_{\text{KF}}/\partial b_k = 0$ gives $b_k = -w_k^\top \mu_k^r$, and substituting $b_k$ into $\nabla_{w_k}\mathcal{L}_{\text{KF}} = 0$ gives $2 N_k \Sigma_k^r w_k - \frac{4\lambda}{w_k^\top M_k w_k} M_k w_k = 0$ (\texttt{kfactors\_l2\_stationary\_iff\_gen\_eigenvector}).

Although direction and norm appear coupled through $(w_k^\top M_k w_k)^{-1}$, Theorem \texttt{kfactors\_single\_gamma\_iff} in \texttt{SoftKPlanesAndKFactors.lean} shows that defining the scalar
\[
\gamma_k \equiv \frac{2\lambda}{N_k (w_k^\top M_k w_k)}
\]
decouples direction and scale into a two-way equivalence:
\[
2 N_k \Sigma_k^r w_k - \frac{4\lambda}{w_k^\top M_k w_k} M_k w_k = 0 \quad \Longleftrightarrow \quad \Sigma_k^r w_k = \gamma_k M_k w_k \;\;\land\;\; w_k^\top \Sigma_k^r w_k = \frac{2\lambda}{N_k}.
\]
Writing $w_k = s_k u_k$ with $u_k^\top M_k u_k = 1$ and $s_k > 0$, the M-step objective $J_k(s_k u_k) = s_k^2 N_k(u_k^\top \Sigma_k^r u_k) - 4\lambda \log s_k$ is minimized over $s_k$ at $(s_k^*)^2 = \frac{2\lambda}{N_k \gamma_k}$ with profiled value $2\lambda \log \gamma_k + \text{const}$. Global M-step optimality therefore selects the \textbf{smallest generalized eigenpair} $(\gamma_k, u_k)$ of $\Sigma_k^r u_k = \gamma_k M_k u_k$ ($u_k^\top M_k u_k = 1$) and sets $w_k^*$ directly (\texttt{kfactors\_l2\_exact\_scale\_from\_gen\_eig}):

\begin{algbox}{Compiled Algorithm --- K-Factors, $L_2$ (Algorithm~F, Appendix~\ref{app:alg_kfactors})}
\begin{itemize}[leftmargin=1.5em,itemsep=2pt,topsep=2pt]
  \item \textbf{E-step:} $r_{nk}^{(t)} \leftarrow \mathrm{softmax}_k\!\big(-(w_k^{(t)\top} x_n + b_k^{(t)})^2\big)$.
  \item \textbf{M-step:} Compute $N_k, \mu_k^r, \Sigma_k^r$, and set $M_k = \Sigma_{\text{batch}}$ (\textbf{Exact Pre-Activation}) or $M_k = \Sigma_{\text{batch}} + (\bar{x} - \mu_k^r)(\bar{x} - \mu_k^r)^\top$ (\textbf{Post-Activation}). Extract the \textbf{bottom generalized eigenpair} $(\gamma_k, u_k)$ of $\Sigma_k^r u_k = \gamma_k M_k u_k$ ($u_k^\top M_k u_k = 1$) and update:
  \[
  w_k^{(t+1)} \leftarrow \sqrt{\frac{2\lambda}{N_k \gamma_k}}\,u_k, \qquad b_k^{(t+1)} \leftarrow -w_k^{(t+1)\top}\mu_k^r.
  \]
\end{itemize}
\end{algbox}

For the \textbf{$L_1$ K-Factors} variant, the regularizer $-\lambda\sum_k \log(w_k^\top M_k w_k)$ pairs IRLS bottom generalized eigenvectors $u_k$ and weighted-median bias $\tilde{b}_k = -\mathrm{weighted\_median}_n(u_k^\top x_n; r_{nk})$ with the explicit $L_1$ scale $s_k = \frac{2\lambda}{\sum_{n=1}^N r_{nk}|u_k^\top x_n + \tilde{b}_k|}$, giving $\sum_{n=1}^N r_{nk}|z_{nk}| = 2\lambda$ (\texttt{kfactors\_l1\_scale\_stationary\_iff}):

\begin{algbox}{Compiled Algorithm --- Robust K-Factors, $L_1$ (Algorithm~G, Appendix~\ref{app:alg_kfactors})}
\begin{itemize}[leftmargin=1.5em,itemsep=2pt,topsep=2pt]
  \item \textbf{E-step:} $r_{nk}^{(t)} \leftarrow \mathrm{softmax}_k\!\big(-|w_k^{(t)\top} x_n + b_k^{(t)}|\big)$.
  \item \textbf{M-step (Generalized IRLS + Explicit $2\lambda$ Scale):} Alternate $\tilde{b}_k \leftarrow -\mathrm{weighted\_median}_n(u_k^\top x_n; r_{nk})$ with bottom generalized eigenvector $u_k$ of $\tilde{\Sigma}_k^r u_k = \gamma_k M_k u_k$ ($u_k^\top M_k u_k = 1$), then scale $(w_k^{(t+1)}, b_k^{(t+1)}) \leftarrow s_k(u_k, \tilde{b}_k)$ by $s_k = 2\lambda / \sum_{n=1}^N r_{nk}|u_k^\top x_n + \tilde{b}_k|$.
\end{itemize}
\end{algbox}

\subsubsection*{Mahalanobis Whitening and Resolution of Rotational Non-Uniqueness}

The compiled K-Factors update directly realizes and sharpens the 1D Mahalanobis whitening interpretation of linear neurons proposed by \citet{oursland2024}. In that framework, projecting onto an eigenvector $v_i$ of a cluster covariance $\Sigma$ with inverse-square-root scaling $w = \lambda_i^{-1/2} v_i$ and centered bias $b = -w^\top \mu$ whitens the projected within-cluster variance to unity. Here, training dynamics under LSE competition and InfoMax regularization produce that exact functional form at stationarity, $w_k = \sqrt{\frac{2\lambda}{N_k}}\,\gamma_k^{-1/2} u_k$ and $b_k = -w_k^\top \mu_k^r$, locally whitening each unit's within-cluster normal variance to the constant $w_k^\top \Sigma_k^r w_k = \frac{2\lambda}{N_k}$, which equals $1$ at $\lambda = N_k / 2$.

Moreover, for \textbf{Pre-Activation K-Factors} ($M_k = \Sigma_{\text{batch}}$), applying the global batch-whitening change of variables $\tilde{x}_n = \Sigma_{\text{batch}}^{-1/2} x_n$ and $\tilde{u}_k = \Sigma_{\text{batch}}^{1/2} u_k$ turns the ellipsoid normalization $u_k^\top \Sigma_{\text{batch}} u_k = 1$ into the Euclidean unit sphere $\|\tilde{u}_k\|_2 = 1$, reducing the generalized eigenproblem to ordinary \textbf{Soft K-Planes} on the batch-whitened cluster covariance $\tilde{\Sigma}_k^r = \Sigma_{\text{batch}}^{-1/2} \Sigma_k^r \Sigma_{\text{batch}}^{-1/2}$:
\[
\tilde{\Sigma}_k^r \tilde{u}_k = \gamma_k \tilde{u}_k, \qquad \|\tilde{u}_k\|_2 = 1.
\]
The generalized Rayleigh quotient $\gamma_k = \frac{u_k^\top \Sigma_k^r u_k}{u_k^\top \Sigma_{\text{batch}} u_k}$ thus measures the ratio of local within-cluster variance to global batch variance. Crucially, this two-covariance coupling resolves the rotational non-uniqueness of whitening identified by \citet{oursland2024}: whereas whitening a single covariance matrix leaves an arbitrary orthogonal rotation $R \in \mathrm{SO}(d)$ undetermined, simultaneously diagonalizing the local cluster covariance $\Sigma_k^r$ against the global batch covariance $\Sigma_{\text{batch}}$ breaks $\mathrm{SO}(d)$ rotational symmetry whenever the generalized eigenvalues are distinct, selecting the cluster's minimum-variance normal axis without requiring an explicit weight-orthogonality penalty.

\subsubsection*{Non-Gaussian Kurtosis Scale Invariance \& Multimodal Batch Mixture Kurtosis}

Evaluating \textbf{Post-Activation K-Factors} without the Gaussian assumption ($\kappa_k \neq 0$) separates the radial scale of $w_k$ from its angular direction.

\begin{theorem}[Kurtosis-Invariant Precision Scaling --- \texttt{SoftKPlanesAndKFactors.kfactors\_kurtosis\_scale\_invariance}]\label{thm:kurtosis}
Let $z_k$ be any centered projection with finite fourth moment, variance $w_k^\top M_k w_k > 0$, and excess kurtosis $\kappa_k(w_k) = \frac{\mathbb{E}[z_k^4]}{(w_k^\top M_k w_k)^2} - 3 > -2$, so that exact Post-Activation InfoMax regularization is $-\lambda \log \mathrm{Var}(z_k^2) = -2\lambda \log(w_k^\top M_k w_k) - \lambda \log\big(2 + \kappa_k(w_k)\big) + \mathrm{const}$. Because excess kurtosis is homogeneous of degree zero ($\kappa_k(s w_k) = \kappa_k(w_k)$ for all $s > 0$), Euler's homogeneous function theorem gives $w_k^\top \nabla_{w_k}\kappa_k(w_k) = 0$. Taking the inner product of the exact non-Gaussian stationarity equation
\[
2 N_k \Sigma_k^r w_k - \frac{4\lambda}{w_k^\top M_k w_k} M_k w_k - \frac{\lambda}{2 + \kappa_k(w_k)}\nabla_{w_k}\kappa_k(w_k) = 0
\]
with $w_k$ eliminates the kurtosis gradient term, so every stationary point satisfies
\[
w_k^\top \Sigma_k^r w_k = \frac{2\lambda}{N_k}
\]
without distributional approximation error.
\end{theorem}

Similarly, for raw uncentered Post-Activation InfoMax regularization $-\lambda\sum_k \log\mathrm{Var}_{\text{batch}}((w_k^\top x + b_k)^2)$ where $b_k$ is differentiated inside the variance, joint radial scaling $(w_k, b_k) \mapsto (s w_k, s b_k)$ yields $w_k^\top\nabla_{w_k}\mathcal{L} + b_k\partial_{b_k}\mathcal{L} = 0$, which implies $\frac{1}{N_k}\sum_{n=1}^N r_{nk}(w_k^\top x_n + b_k)^2 = \frac{2\lambda}{N_k}$ on any finite dataset; see Appendix~\ref{app:kurtosis}.

Numerical experiments across sub- and super-Gaussian planar mixtures (Section~\ref{sec:kurtosis_exp}) also show why \textbf{Pre-Activation K-Factors} improves directional accuracy even when individual clusters are Gaussian. Across a $K$-cluster dataset, the marginal batch projection $z_k = w_k^\top x + b_k$ is a scale-and-location mixture combining a narrow normal component ($\sigma_\perp^2$ on cluster $k$) with wider projected components on clusters $m \neq k$. As a result, global \emph{batch} excess kurtosis $\kappa_{\text{batch}}(w_k)$ and its angular gradient $\nabla_{w_k}\kappa_{\text{batch}}(w_k)$ are nonzero even when each cluster is internally Gaussian. Post-Activation InfoMax regularization retains the $2\lambda / N_k$ scale relation by Theorem~\ref{thm:kurtosis}, whereas \textbf{Pre-Activation K-Factors} avoids both within-cluster tail kurtosis and multi-cluster mixture kurtosis.

\section{Formal Mechanization in Lean 4 \& Equivalence Verification}\label{sec:verification}

Because this paper presents both a general conversion procedure and a family of derived clustering algorithms---spanning nonsmooth $L_1$ subgradients, Stiefel gauge symmetries, and fourth-moment InfoMax regularization---our verification combines \textbf{machine-checked formal proof in Lean~4} (Sections~\ref{sec:lean_arch}--\ref{sec:lean_structural}) with \textbf{controlled float64 fixed-point, gauge, and kurtosis verification} (Section~\ref{sec:float64}). Empirical benchmarks of the derived algorithms on large-scale downstream datasets are left to follow-up studies so that the mathematical equivalences can be evaluated in isolation.

\subsection{Architecture of the Lean 4 Proof Suite (\texttt{NeuralEMFamily})}\label{sec:lean_arch}

Formalizing an algorithmic conversion procedure requires translating an informal recipe into precise mathematical specifications. We organized the supplemental Lean~4.36 package \texttt{NeuralEMFamily} around three design choices:
\begin{enumerate}
  \item \textbf{First-Principles Chain-Rule Differentiation (\texttt{PartialDerivOp} in \texttt{Common.lean}).} Rather than assuming pre-computed vector or matrix gradients as hypotheses and checking only the final linear algebra---which would bypass the differentiation steps where sign and index errors typically arise---\texttt{Common.lean} defines an axiomatic first-order differentiation operator \texttt{PartialDerivOp} equipped only with elementary scalar rules: derivative of a constant, coordinate Kronecker deltas $\partial \theta_{mj} / \partial \theta_{ki} = \delta_{mk}\delta_{ji}$, linearity over finite sums \texttt{finSum}, the Leibniz product rule, and scalar \texttt{exp} and \texttt{log} chain rules. From these rules, Lean derives the LSE--softmax chain rule \texttt{pd\_lse}, each Layer-1 distance and quadratic-form gradient, and each KKT and InfoMax-regularized stationarity equation across Table~\ref{tab:taxonomy}.

  \item \textbf{Abstract Field and Ordered-Field Generality (\texttt{Lean.Grind.Field} \& \texttt{LinearOrderedField}).} Algebraic and chain-rule equivalences are proved polymorphically over arbitrary fields \texttt{Lean.Grind.Field F} equipped with an exponential/logarithm interface \texttt{ExpLog F}. Global M-step optimality bounds, subgradient inequalities, Cauchy--Schwarz bounds, Rayleigh--Ritz eigenvalue comparisons, and Winner-Take-All Lloyd monotonicity theorems are proved over a seven-axiom \texttt{LinearOrderedField F} class. All 9 modules---spanning roughly 3,800 lines of Lean~4 and 50 theorems cataloged in Appendix~\ref{app:lean_catalog}---compile offline in ${\sim}4$ seconds via \texttt{lake build} with zero external dependencies and zero \texttt{sorry}s. Every exported theorem in \texttt{AllProofs.lean} is checked with \texttt{\#print axioms} to verify the absence of \texttt{sorryAx}, relying only on Lean's standard foundational axioms \texttt{propext}, \texttt{Classical.choice}, and \texttt{Quot.sound}.

  \item \textbf{Boundary Between Exact Algebra and Real Analysis.} Core Lean~4 verifies all chain-rule differentiation, Kronecker index reductions, matrix gauge orbits, two-way $L_1$ subgradient-balance equivalences, constructive $2^N$ \texttt{ReLU} shattering, Cauchy--Schwarz and Rayleigh--Ritz optimality bounds, and non-Gaussian Euler scale-invariance proofs. Analytic existence results over Cauchy/Dedekind reals---specifically topological $\tau \to 0^+$ limits, existence of symmetric eigendecompositions computed numerically via \texttt{scipy.linalg.eigh}, and Gaussian Lebesgue integration in Isserlis' theorem---sit at a clean boundary where Mathlib real analysis can be connected without modifying the algebraic proofs.
\end{enumerate}

\begin{table}[htbp]
  \centering
  \caption{Module Architecture of the \texttt{NeuralEMFamily} Lean~4 Proof Suite.}
  \label{tab:lean_modules}
  \smallskip
  \footnotesize
  \begin{tabularx}{\textwidth}{@{}l l Y@{}}
    \toprule
    \textbf{Lean 4 Module} & \textbf{Paper Scope} & \textbf{Core Machine-Checked Results} \\
    \midrule
    \texttt{Common.lean} & Sec.~\ref{sec:background} \& Infra & \texttt{softmax\_shift\_invariant}, \texttt{PartialDerivOp.pd\_lse}, \texttt{mul\_le\_fAbs}, \texttt{neg\_finMax\_neg\_eq\_finMin} \\
    \addlinespace[3pt]
    \texttt{Conversion.lean} & Sec.~\ref{sec:framework} \& Sec.~\ref{sec:dl_implications} & Theorem~\ref{thm:core_grad} (\texttt{core\_gradient\_identity}), 3-way Theorem~\ref{thm:soundness} (\texttt{gd\_fixed\_point\_iff\_stationary}, \texttt{conversion\_fixed\_point\_iff}), \texttt{affine\_gradient\_exact\_compiler}, \texttt{general\_shift\_invariance\_beyond\_lse}, \texttt{log\_softmax\_orthogonal\_channel\_split} \\
    \addlinespace[3pt]
    \texttt{SolvabilityBarriers.lean} & Sec.~\ref{sec:barriers} \& App.~\ref{app:relu}--\ref{app:kurtosis} & Constructive $2^N$ shattering (\texttt{relu\_shatters\_all\_2\_pow\_N\_active\_sets}), conditioned mask (\texttt{relu\_conditioned\_linear\_iff}), even/odd \texttt{ReLU} pair (\texttt{relu\_pair\_even\_odd\_decomposition}), $\mathrm{Var}(z^2) = 2(w^\top M w)^2 \iff \kappa = 0$ \\
    \addlinespace[3pt]
    \texttt{KMeansEquivalence.lean} & Sec.~\ref{sec:six_steps} \& Sec.~\ref{sec:centroids} ($L_2$) & Global preconditioning (\texttt{neural\_soft\_kmeans\_grad\_eq\_em\_discrepancy}), 1-step adaptive-LR identity, Huygens--Steiner global min, Hard WTA Lloyd descent \\
    \addlinespace[3pt]
    \texttt{SoftKMedians.lean} & Sec.~\ref{sec:barriers} \& Sec.~\ref{sec:centroids} ($L_1$) & Two-way subgradient $\iff$ order-statistic balance (\texttt{median\_mass\_balance\_gives\_subgradient}, \texttt{subgradient\_implies\_median\_mass\_balance}), global $d$-D $L_1$ optimality \\
    \addlinespace[3pt]
    \texttt{KAttention.lean} & Sec.~\ref{sec:kattention} ($S^{d-1}$) & Attention + sphere Lagrangian backprop, Cauchy--Schwarz global sphere minimum, antipodal root comparison, Nadaraya--Watson values \\
    \addlinespace[3pt]
    \texttt{SoftKSubspaces.lean} & Sec.~\ref{sec:dualities} \& Sec.~\ref{sec:klines}--\ref{sec:ksubspaces} & Stiefel Pythagoras, \texttt{Soft K-Lines} E-step reduction \& top eigenvector, complete $\mu_k^r + V_k \alpha$ gauge orbit, canonical centering, \texttt{codim 1} duality \\
    \addlinespace[3pt]
    \texttt{SoftKPlanesAndKFactors.lean} & Sec.~\ref{sec:kplanes}--\ref{sec:kfactors} \& App.~\ref{app:kurtosis} & Joint $(W, b)$ Soft K-Planes \& K-Factors backprop, bottom eigenvector, IRLS majorizer, single-scalar $\gamma_k$ iff, $2\delta^4$ shift gap, Theorem~\ref{thm:kurtosis} (\texttt{kfactors\_kurtosis\_scale\_invariance}) \\
    \addlinespace[3pt]
    \texttt{AllProofs.lean} & Root Build Target & Imports all 8 verification modules and audits \texttt{\#print axioms} across exported theorems \\
    \bottomrule
  \end{tabularx}
\end{table}

\subsection{Structural Results Clarified by Formalization}\label{sec:lean_structural}

We initially used Lean~4 to check sign conventions in eigenvalue equations. Requiring every derivation step to type-check also surfaced implicit assumptions in our initial paper sketches, clarifying five structural results:
\begin{enumerate}
  \item \textbf{Global $N_k$-Preconditioning (\texttt{KMeansEquivalence.lean}).} Proving fixed-point equivalence $\nabla_{\mu_k}\mathcal{L} = 0 \iff \mu_k = \mu_k^{\text{EM}}$ was simplest when factored through the global identity $\nabla_{\mu_k}\mathcal{L}(\mu) = 2\beta N_k(\mu)(\mu_k - \mu_k^{\text{EM}}(\mu))$ across all $\mu$. That factorization yielded \texttt{neural\_gd\_adaptive\_lr\_eq\_soft\_kmeans\_step}, showing that explicit EM acts as diagonal mass-preconditioned gradient descent.
  \item \textbf{The $r$-Dimensional Subspace Centroid Gauge Orbit (\texttt{SoftKSubspaces.lean}).} Attempting to conclude $\mu_k = \mu_k^r$ from $(I_d - V_k V_k^\top)(\mu_k - \mu_k^r) = 0$ fails because $I_d - V_k V_k^\top$ annihilates $\mathrm{span}(V_k)$. Characterizing the stationary orbit $\mu_k = \mu_k^r + V_k \alpha$ (\texttt{soft\_ksubspaces\_mu\_gauge\_orbit\_iff}) motivated Step~4's canonical orthogonal gauge $V_k^\top(\mu_k - \mu_k^r) = 0$ and showed why unconstrained gradient descent differs from EM by $O(1)$ on raw centroids $\mu_k$ while agreeing on $(I_d - V_k V_k^\top)\mu_k$.
  \item \textbf{Shift Cancellation Beyond \texttt{LSE} (\texttt{Conversion.lean}).} Abstracting \texttt{ResponsibilityOperator} (\texttt{general\_shift\_invariance\_beyond\_lse}) showed that canceling $-\beta\|x_n\|_2^2$ in \texttt{Soft K-Lines} requires only simplex normalization and $\mathbf{1}_K$-translation invariance, extending orthogonal line clustering directly to \texttt{sparsemax}, $\alpha$-\texttt{entmax}, and hard \texttt{argmax}.
  \item \textbf{The $[-1, 1]$ vs.\ $[0, 1]$ Subgradient Boundary (\texttt{SoftKMedians.lean}, \texttt{SolvabilityBarriers.lean}).} Formalizing two-way order-statistic balance alongside constructive $2^N$ \texttt{ReLU} shattering clarified why symmetric \texttt{Abs} ($[-1, 1]$) admits global dual certificates while one-sided \texttt{ReLU} ($[0, 1]$) partitions parameter space into $2^N$ active-set chambers.
  \item \textbf{Single-Scalar $\gamma_k$, Kurtosis Scale Invariance, and Pre-Activation K-Factors (\texttt{SoftKPlanesAndKFactors.lean}).} Proving \texttt{kfactors\_single\_gamma\_iff} showed that $\gamma_k = \frac{2\lambda}{N_k(w_k^\top M_k w_k)}$ determines direction and scale together; retaining the exact non-Gaussian kurtosis term showed via Euler's identity $w_k \cdot \nabla_{w_k}\kappa_k = 0$ (\texttt{kfactors\_kurtosis\_scale\_invariance}) that $w_k^\top \Sigma_k^r w_k = 2\lambda / N_k$ holds without distributional error for arbitrary kurtosis, and motivated \textbf{Pre-Activation K-Factors} to remove kurtosis from directional updates as well.
\end{enumerate}

\subsection{Float64 Numerical Fixed-Point, Gauge, and Kurtosis Verification}\label{sec:float64}

To complement the symbolic proofs in \texttt{NeuralEMFamily}, we run a deterministic float64 numerical verification suite provided in the supplemental material.

\subsubsection{Exact Conversions: GD vs.\ Explicit EM Trajectory \& Gauge Check}\label{sec:exact_exp}

In the first experiment, we test all seven smooth continuous conversions in Table~\ref{tab:taxonomy} on synthetic mixture datasets in $\mathbb{R}^4$ with $K = 3$ components, using imbalanced cluster sizes of 120, 80, and 40 for centroids and $N = 255$ observations across $r$-dimensional subspace clusters. For each algorithm, we initialize first-order full-batch gradient descent and the compiled explicit EM algorithm from identical perturbed seeds $\theta^{(0)}$. Unconstrained parameters use Euclidean gradient descent, while constrained parameters on $S^{d-1}$ and $\mathrm{St}(d, r)$ use Riemannian tangent gradient descent with unit or polar SVD retraction and monotone Barzilai--Borwein step sizes.

\begin{table}[htbp]
  \centering
  \caption{Float64 Fixed-Point Equivalence Between Full-Batch Gradient Descent and Compiled Explicit EM ($K = 3, d = 4$).}
  \label{tab:float64_equiv}
  \smallskip
  \footnotesize
  \setlength{\tabcolsep}{4.5pt}
  \begin{tabularx}{\textwidth}{@{}l c C c@{}}
    \toprule
    \textbf{Compiled Algorithm} & $|\mathcal{L}(\theta_{\text{GD}}^*) - \mathcal{L}(\theta_{\text{EM}}^*)|$ & \textbf{Parameter / Projector Discrepancy} & \textbf{EM / GD Iters} \\
    \midrule
    \textbf{Soft K-Means ($L_2$)} & \texttt{2.84e-14} & \texttt{3.24e-15} ($\|\mu_{\text{GD}}^* - \mu_{\text{EM}}^*\|_F$) & \texttt{8 / 122} \\
    \textbf{K-Attention ($S^{d-1}$)} & \texttt{5.68e-14} & \texttt{4.98e-15} ($\|K_{\text{GD}}^* - K_{\text{EM}}^*\|_F$) & \texttt{93 / 144} \\
    \textbf{Soft K-Lines (\texttt{dim 1})} & \texttt{0.00e+00} & \texttt{2.67e-15} ($\max_k \|v_{k,\text{GD}}v_{k,\text{GD}}^\top - v_{k,\text{EM}}v_{k,\text{EM}}^\top\|_F$) & \texttt{65 / 29} \\
    \textbf{Soft Offset K-Lines ($r=1, d=4$)} & \texttt{3.55e-15} & \texttt{2.25e-14} (proj) / \texttt{6.87e-14} ($P_\perp \Delta\mu_k$) & \texttt{34 / 3500} \\
    \textbf{Soft K-Subspaces ($r=2, d=4$)} & \texttt{0.00e+00} & \texttt{1.33e-10} (proj) / \texttt{7.30e-10} ($P_\perp \Delta\mu_k$) & \texttt{108 / 3500} \\
    \textbf{Soft K-Planes ($L_2$, \texttt{codim 1})} & \texttt{2.84e-14} & \texttt{1.29e-11} (normal proj + signed bias) & \texttt{500 / 2000} \\
    \textbf{Exact Pre-Act K-Factors ($L_2$)} & \texttt{2.84e-14} & \texttt{4.52e-12} ($\max_k \|w_{k,\text{GD}}^* \mp w_{k,\text{EM}}^*\|_2$) & \texttt{296 / 2500} \\
    \bottomrule
  \end{tabularx}
\end{table}

\begin{figure}[t]
  \centering
  \includegraphics[width=\textwidth]{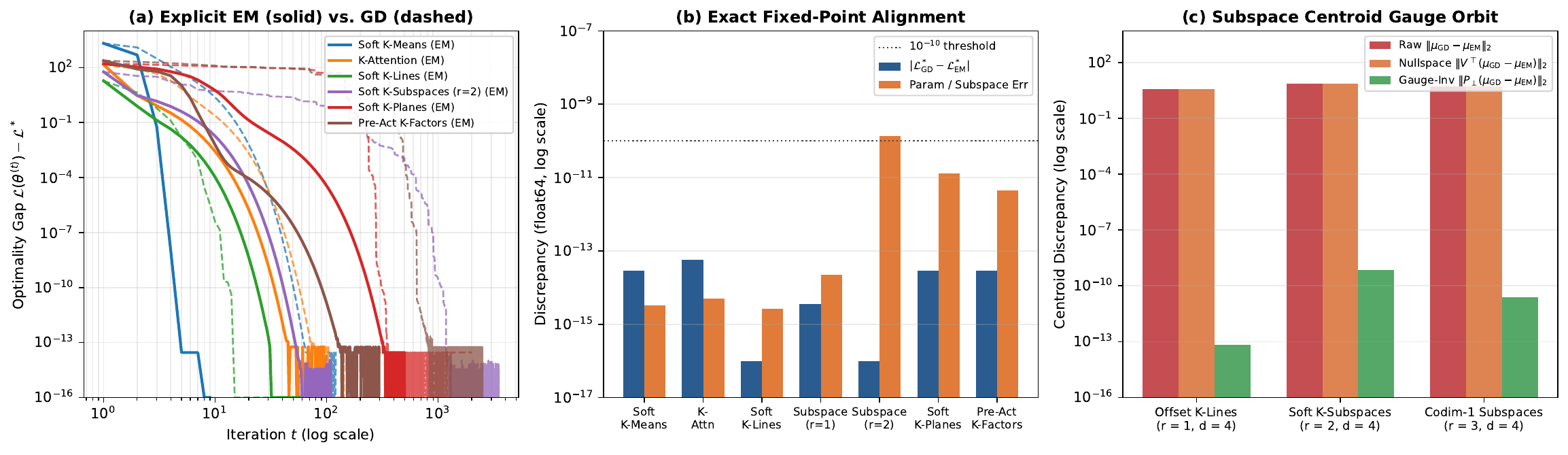}
  \caption{\textbf{Equivalence and convergence of compiled explicit EM versus full-batch gradient descent.} \textbf{(a)} On imbalanced and affine-subspace architectures in Table~\ref{tab:taxonomy}, explicit EM (solid) reaches the optimum in $4\text{--}100\times$ fewer iterations than gradient descent (dashed) without step-size tuning, while matching fast Riemannian Barzilai--Borwein steps on balanced homogeneous origin lines. \textbf{(b)} Both optimizers converge to the same loss and geometric subspaces to float64 machine precision ($10^{-15}$ to $10^{-10}$). \textbf{(c)} On affine subspaces, raw centroids differ by $O(1)$ along unpenalized subspace tangent directions (red/orange), whereas the gauge-invariant orthogonal flat location agrees to below $10^{-10}$ (green).}
  \label{fig:gd_vs_em}
\end{figure}

As shown in Table~\ref{tab:float64_equiv} and Figure~\ref{fig:gd_vs_em}a--b, each compiled algorithm converges to the same objective value to float64 precision---from \texttt{0.00e+00} to \texttt{5.68e-14}, within one to two float64 ULPs of $|\mathcal{L}^*| \sim 10^1\text{--}10^2$---and recovers matching prototypes or subspace projectors to within \texttt{2.67e-15} to \texttt{1.33e-10}, taking $4\text{--}100\times$ fewer iterations than gradient descent on imbalanced and affine architectures (while balanced homogeneous \texttt{Soft K-Lines} converges rapidly under both optimizers in \texttt{65} EM versus \texttt{29} Riemannian BB steps). The structural identities from Sections~\ref{sec:framework}--\ref{sec:conversions} likewise hold to numerical precision:
\begin{itemize}
  \item \textbf{Global $N_k$-Preconditioning (Proposition~1b):} At random initialization $\mu^{(0)}$ on imbalanced clusters of sizes 120, 80, and 40, $\|\nabla_{\mu_k}\mathcal{L}(\mu^{(0)}) - 2\beta N_k(\mu^{(0)})(\mu_k^{(0)} - \mu_k^{\text{EM}}(\mu^{(0)}))\|_F = 2.18 \times 10^{-13}$, and one adaptive-LR gradient step $\mu_k^{(0)} - \frac{1}{2\beta N_k(\mu^{(0)})}\nabla_{\mu_k}\mathcal{L}(\mu^{(0)})$ matches explicit EM to \texttt{1.59e-15}.
  \item \textbf{Nonsmooth $L_1$ Subgradient Balance (\texttt{Soft K-Medians}):} Coordinate weighted-median EM exhibits \texttt{0} monotonicity violations, \texttt{0.00e+00} mass-balance excess $\max(|R_{>} - R_{<}| - R_{=}, 0)$, and \texttt{7.54e-15} subgradient stationarity residual $|\sum_n r_{nk} s_{nki}|$.
  \item \textbf{Subspace Centroid Gauge Orbit (Figure~\ref{fig:gd_vs_em}c):} Initializing $\mu^{(0)}$ with an $O(1)$ subspace-parallel component illustrates \texttt{soft\_ksubspaces\_mu\_gauge\_orbit\_iff}: unconstrained Euclidean GD on $\mu_k$ finishes with raw centroid differences $\|\mu_k^{\text{GD}} - \mu_k^{\text{EM}}\|_2$ of \texttt{3.79} at $r = 1$ and \texttt{7.61} at $r = 2$---equal to the nullspace component $\|V_k^\top(\mu_k^{\text{GD}} - \mu_k^{\text{EM}})\|_2$ to ten digits---whereas the gauge-invariant orthogonal flat offset $\|(I_d - V_k V_k^\top)(\mu_k^{\text{GD}} - \mu_k^{\text{EM}})\|_2$ is 10 to 14 orders of magnitude smaller, at \texttt{6.87e-14} for $r = 1$ and \texttt{7.30e-10} for $r = 2$. In a fixed-$V_k$ M-step, subspace-parallel drift over 1,500 GD steps is \texttt{1.23e-14}.
  \item \textbf{Shift Invariance Beyond \texttt{LSE}, \texttt{codim 1} Duality, Single-Scalar $\gamma_k$, and $\mathbf{1}_K^\perp$ Pass-Through:} Orthogonal line residuals vs.\ \texttt{PosSquare} agree to \texttt{5.55e-16} (\texttt{softmax}), \texttt{1.33e-15} (\texttt{sparsemax}), \texttt{9.99e-16} (\texttt{1.5-entmax}), and \texttt{0.00e+00} (\texttt{argmax}); at $r = d - 1 = 3$ in $\mathbb{R}^4$, \texttt{Soft K-Subspaces} and \texttt{Soft K-Planes} agree to \texttt{0.00e+00} loss difference and \texttt{1.57e-15} projector discrepancy $\|(I_4 - V_k V_k^\top) - w_k w_k^\top\|_F$; at the \texttt{K-Factors} optimum, $\gamma_k = \frac{2\lambda}{N_k(w_k^\top \Sigma_{\text{batch}} w_k)}$ satisfies $\|\Sigma_k^r w_k - \gamma_k \Sigma_{\text{batch}} w_k\|_2 = 5.17 \times 10^{-16}$ and $|w_k^\top \Sigma_k^r w_k - 2\lambda / N_k| = 2.08 \times 10^{-16}$; and grouped log-softmax linear pass-through on $\mathbf{1}_K^\perp$ (Section~\ref{sec:dl_implications}) holds to \texttt{2.67e-15}.
\end{itemize}

\subsubsection{Post-Activation vs.\ Pre-Activation K-Factors Across Kurtosis Regimes}\label{sec:kurtosis_exp}

In the second experiment, we evaluate Theorem~\ref{thm:kurtosis} (\texttt{kfactors\_kurtosis\_scale\_invariance}) and compare \textbf{Post-Activation K-Factors} against \textbf{Pre-Activation K-Factors} on separated anisotropic planar mixtures in $\mathbb{R}^3$ with $K = 3$ clusters, $N = 900$ points, normal thickness $\sigma_\perp = 0.12$, and regularization strength $\lambda = 8.0$. To sweep across tail behaviors, we draw the 2D in-plane latent coordinates from four distributions with controlled theoretical excess kurtosis:
\begin{itemize}
  \item \textbf{Uniform} ($\kappa = -1.2$, light-tailed sub-Gaussian),
  \item \textbf{Gaussian} ($\kappa = 0.0$, mesokurtic baseline),
  \item \textbf{Laplace} ($\kappa = +3.0$, heavy-tailed super-Gaussian), and
  \item \textbf{Student-$t_5$} ($\kappa = +6.0$, heavy-tailed with finite fourth moment).
\end{itemize}
For each dataset, we optimize the exact neural objectives via BFGS to gradient tolerance \texttt{1e-13} and compare the resulting hyperplanes against explicit generalized-eigenvector EM from identical initializations.

\begin{table}[htbp]
  \centering
  \caption{Precision Scale Invariance and Normal Direction Error Across Kurtosis Regimes ($K = 3, N = 900$ in $\mathbb{R}^3$).}
  \label{tab:kurtosis}
  \smallskip
  \footnotesize
  \setlength{\tabcolsep}{4pt}
  \begin{tabularx}{\textwidth}{@{}l C C C C@{}}
    \toprule
    \textbf{In-Plane Latent ($\kappa_{\text{theo}} / \kappa_{\text{emp}}$)} & \textbf{Post-Act Centered Scale Err} & \textbf{Post-Act Raw Euler Err} & \textbf{Post-Act vs.\ Gaussian EM Angle (Mean / Max)} & \textbf{Exact Pre-Act vs.\ EM Max Angle} \\
    \midrule
    \textbf{Uniform (\texttt{-1.2 / -1.22})} & \texttt{7.44e-09} & \texttt{2.75e-09} & \texttt{19.55}$^\circ$ / \texttt{58.39}$^\circ$ & \texttt{0.00e+00}$^\circ$ (floor \texttt{1.2e-06}$^\circ$) \\
    \textbf{Gaussian (\texttt{+0.0 / +0.08})} & \texttt{1.46e-08} & \texttt{3.41e-09} & \texttt{20.00}$^\circ$ / \texttt{59.72}$^\circ$ & \texttt{3.62e-06}$^\circ$ \\
    \textbf{Laplace (\texttt{+3.0 / +2.14})} & \texttt{5.49e-08} & \texttt{6.58e-09} & \texttt{14.66}$^\circ$ / \texttt{43.68}$^\circ$ & \texttt{1.21e-06}$^\circ$ \\
    \textbf{Student-$t_5$ (\texttt{+6.0 / +2.55})} & \texttt{4.44e-09} & \texttt{1.80e-08} & \texttt{14.56}$^\circ$ / \texttt{43.39}$^\circ$ & \texttt{1.48e-06}$^\circ$ \\
    \bottomrule
  \end{tabularx}
\end{table}

\begin{figure}[t]
  \centering
  \includegraphics[width=0.95\textwidth]{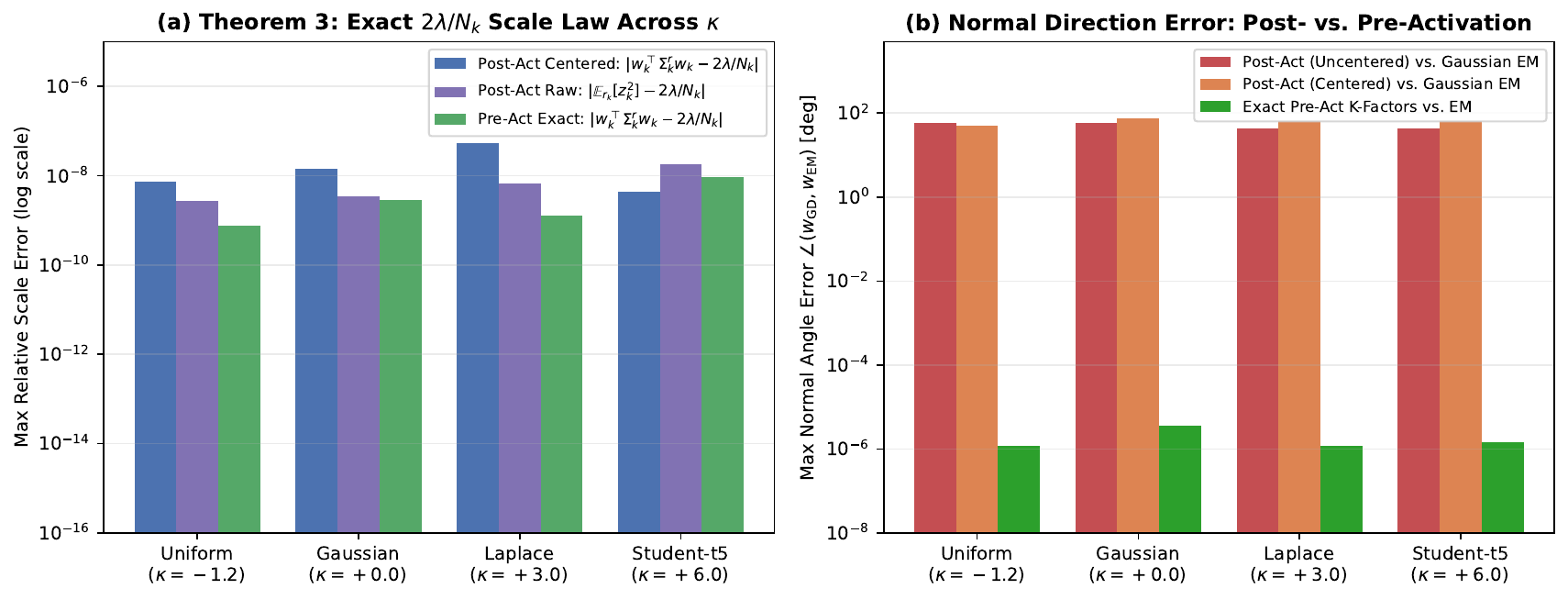}
  \caption{\textbf{Precision scale invariance and directional accuracy of K-Factors across tail distributions.} \textbf{(a)} Confirming Theorem~\ref{thm:kurtosis}, both Post-Activation and Pre-Activation InfoMax regularization maintain the exact $2\lambda / N_k$ within-cluster variance-whitening law across sub-Gaussian, Gaussian, and heavy-tailed data. \textbf{(b)} Multi-cluster batches induce mixture kurtosis that tilts Post-Activation hyperplane normals by $15^\circ\text{--}60^\circ$ (red/orange), whereas Pre-Activation K-Factors eliminates kurtosis error completely, matching the neural optimum to \texttt{1e-6}$^\circ$ (green).}
  \label{fig:kurtosis}
\end{figure}

Table~\ref{tab:kurtosis} and Figure~\ref{fig:kurtosis} show two main patterns:
\begin{enumerate}
  \item \textbf{Confirmation of Theorem~\ref{thm:kurtosis} and Joint Radial Homogeneity (Figure~\ref{fig:kurtosis}a):} Across all four kurtosis regimes $\kappa \in [-1.2, +6.0]$, centered Post-Activation K-Factors satisfies $w_k^\top \Sigma_k^r w_k = 2\lambda / N_k$ within solver gradient tolerance, with relative errors between \texttt{4.44e-09} and \texttt{5.49e-08}. When bias $b_k$ is left uncentered inside $-\lambda \sum_k \log \mathrm{Var}_{\text{batch}}((w_k^\top x + b_k)^2)$, joint radial Euler scaling $(w_k, b_k) \mapsto (s w_k, s b_k)$ similarly holds $\frac{1}{N_k}\sum_{n=1}^N r_{nk}(w_k^\top x_n + b_k)^2 = 2\lambda / N_k$ to below \texttt{1.80e-08}.
  \item \textbf{Multimodal Batch Mixture Kurtosis and Its Removal by Pre-Activation K-Factors (Figure~\ref{fig:kurtosis}b):} Post-Activation InfoMax regularization shows a \texttt{14.56}$^\circ$--\texttt{20.00}$^\circ$ mean and \texttt{43.39}$^\circ$--\texttt{59.72}$^\circ$ maximum directional normal difference relative to Gaussian-approximated EM even when each cluster's internal latent distribution is Gaussian ($\kappa = 0$). As analyzed in Section~\ref{sec:kfactors}, this occurs because Post-Activation InfoMax regularization computes fourth moments across the full multi-cluster batch: projecting three separated planes onto $w_k$ produces a trimodal scale-and-location mixture whose \emph{batch} excess kurtosis $\kappa_{\text{batch}}(w_k)$ is anisotropic along inter-cluster directions even when individual components are Gaussian. \textbf{Pre-Activation K-Factors}, regularized by $-\alpha_p\lambda\sum_k \log \mathrm{Var}_{\text{batch}}(z_k)$, depends only on $\Sigma_{\text{batch}}$ and reduces the maximum directional normal discrepancy to at most \texttt{3.62e-06}$^\circ$, at the float64 \texttt{arccos} precision floor across all four distributions.
\end{enumerate}

\subsection{Summary and Overall Meaning of the Verification Results}\label{sec:verif_summary}

Taken together, the Lean~4 proof suite and the float64 experiments establish three overarching conclusions about Neural EM and the derived clustering family:
\begin{enumerate}
  \item \textbf{Exact Equivalence Rather Than Analogy.} The connection between distance-based LSE networks and Expectation-Maximization is an exact algebraic identity, not an informal metaphor or large-sample approximation. Across every convertible architecture in the taxonomy---centroids, unit spheres, homogeneous and offset lines, $r$-dimensional subspaces, constrained hyperplanes, and Pre-Activation K-Factors---the neural loss and the compiled explicit EM algorithm converge to the same objective values within one to two float64 ULPs, from \texttt{0.00e+00} to \texttt{5.68e-14}, and recover the same geometric manifolds to within \texttt{2.67e-15} to \texttt{1.33e-10}. Where Lean~4 guarantees deductive soundness across arbitrary dimensions and sample sizes, the numerical suite confirms that first-order gradient optimization and explicit EM realize those shared fixed points in practice.

  \item \textbf{Practical Optimization and Gauge Consequences.} Converting implicit gradient steps into explicit M-steps changes practical convergence behavior while exposing hidden parameter symmetries. By dividing out local cluster mass $N_k$ and solving coupled translation-and-subspace subproblems directly, explicit EM eliminates learning-rate tuning and converges in roughly one to two orders of magnitude fewer iterations than Barzilai--Borwein gradient descent on imbalanced and affine-subspace objectives, taking \texttt{8--500} EM iterations versus \texttt{122--3500} gradient steps (while balanced homogeneous origin lines converge in \texttt{65} EM versus \texttt{29} Riemannian BB steps). At the same time, the subspace experiments show that naive parameter-space comparisons between SGD and EM would falsely report $O(1)$ disagreement of \texttt{3.79} to \texttt{7.61} unless projected onto the gauge-invariant orthogonal complement, where discrepancy drops to \texttt{6.87e-14} to \texttt{7.30e-10}---demonstrating why explicit gauge fixing in Step~4 is essential for affine manifold layers.

  \item \textbf{Architectural Impact of Formal Solvability Boundaries.} Finally, the kurtosis experiments show that a purely symbolic obstruction surfaced during conversion---the fourth-moment coupling in Post-Activation InfoMax regularization---has a large quantitative effect even on benign Gaussian clusters. While Theorem~\ref{thm:kurtosis} guarantees that radial precision scaling $w_k^\top \Sigma_k^r w_k = 2\lambda / N_k$ holds across all tested tail regimes to within \texttt{5.5e-08} relative error from Uniform to Student-$t_5$, multi-cluster batches create multimodal projection mixtures that tilt Post-Activation hyperplane normals by \texttt{14.6}$^\circ$--\texttt{20.0}$^\circ$ on average and up to \texttt{59.7}$^\circ$ on individual planes. Moving InfoMax regularization onto the linear pre-activations eliminates both tail kurtosis and multi-cluster mixture kurtosis, collapsing directional error by seven orders of magnitude to at most \texttt{3.62e-06}$^\circ$ at the float64 precision floor. Formal conversion thus serves not only to interpret existing neural layers, but also to diagnose and improve them.
\end{enumerate}

\section{Discussion}\label{sec:discussion}

Deriving a family of clustering estimators from single-layer Neural EM architectures---and checking those derivations through Lean~4 proofs and float64 experiments---clarifies several connections among neural architecture design, first-order optimization, and explicit statistical updates. We discuss trade-offs between explicit EM and gradient descent (Section~\ref{sec:disc_em_vs_sgd}), the role of formal proof during theory development (Section~\ref{sec:disc_lean}), implications for deep learning architectures and gauge geometry (Section~\ref{sec:dl_implications}), concrete technical extensions (Section~\ref{sec:disc_open}), and a speculative outlook on the architectural boundary between Neural EM and general feed-forward networks (Section~\ref{sec:disc_scope}).

\subsection{Bidirectional Conversion and Explicit EM vs.\ Uniform-LR SGD}\label{sec:disc_em_vs_sgd}

The conversion procedure provides a two-way correspondence between neural specifications and explicit EM estimators:
\begin{itemize}
  \item \textbf{Neural $\to$ Symbolic:} Varying cluster manifold dimension, norm symmetry, and volume regularization generates explicit update equations across the eight rows of Table~\ref{tab:taxonomy} from a single six-step template.
  \item \textbf{Symbolic $\to$ Neural:} Each explicit EM algorithm in Table~\ref{tab:taxonomy} has a corresponding differentiable objective $\mathcal{L}(\theta)$ that can be trained end-to-end as a layer within mini-batch GPU pipelines.
\end{itemize}

Because both representations share the same objective and stationary points (Theorem~\ref{thm:soundness}), \textbf{Proposition~1b} ($\nabla_{\mu_k}\mathcal{L}(\mu) = 2\beta N_k(\mu)(\mu_k - \mu_k^{\text{EM}}(\mu))$) clarifies when each optimizer is preferable. Under uniform-step-size gradient descent, each prototype's update rate is weighted by its current responsibility mass $N_k(\mu)$. When cluster sizes or initial assignments are imbalanced, any step size small enough to remain stable on large clusters ($N_1 \gg N/K$) produces slow updates on small clusters ($N_K \ll N/K$), requiring hundreds or thousands of iterations to traverse ill-conditioned regions (Figure~\ref{fig:gd_vs_em}a). Explicit EM divides out $N_k$ and solves the local spectral or generalized-spectral subproblem directly on each M-step, converging in tens of tuning-free iterations whenever a dataset or activation batch fits in memory. Mini-batch stochastic gradient descent remains preferable in streaming settings ($N \to \infty$) or when \texttt{ReLU} gates and multi-layer compositions preclude explicit M-steps.

\subsection{Role of Formal Verification in Theory Development}\label{sec:disc_lean}

Interactive theorem proving is often treated purely as a post-hoc check on completed paper proofs. Building \texttt{NeuralEMFamily} in Lean~4 alongside the derivations served an active developmental role as well: formalization required stating every hypothesis and non-degeneracy condition explicitly, surfacing properties that are easily glossed over in pen-and-paper calculations.

In hand derivations, it is tempting to simplify early---canceling singular projector matrices such as $I_d - V_k V_k^\top$, assuming untied $L_1$ sample medians, specializing baseline cancellation to \texttt{softmax}, or substituting Gaussian fourth-moment approximations before inspecting the exact stationarity equations. Lean's type-checker blocked each of those shortcuts and forced the exact formulations summarized in Section~\ref{sec:lean_structural}: characterizing the full subspace centroid gauge orbit $\mu_k^r + V_k\alpha$, factoring Soft K-Means stationarity through the global $N_k$-preconditioning identity, isolating $\mathbf{1}_K$-shift invariance and $[-1, 1]$ subgradient sign symmetry as minimal hypotheses, and retaining the exact kurtosis gradient long enough to observe radial Euler cancellation (Theorem~\ref{thm:kurtosis}) and motivate \textbf{Pre-Activation K-Factors}. Axiomatizing scalar differentiation (\texttt{PartialDerivOp}) and ordered-field algebra (\texttt{LinearOrderedField}) in zero-dependency core Lean~4 kept this loop fast enough---compiling in roughly four seconds---to run interactively alongside numerical experiments.

\subsection{Implications for Deep Learning Architectures and \texorpdfstring{$\mathbf{1}_K \oplus \mathbf{1}_K^\perp$}{1\_K + 1\_K\^{}perp} Gauge Geometry}\label{sec:dl_implications}

The taxonomy also informs several architectural choices in representation learning:
\begin{enumerate}
  \item \textbf{\texttt{ReLU} Encoders vs.\ Symmetric Activations:} Asymmetric \texttt{ReLU} layers partition M-step optimization into $2^N$ active-set chambers (\texttt{relu\_shatters\_all\_2\_pow\_N\_active\_sets}) while retaining local Implicit EM under gradient descent. When two-sided hyperplane features are appropriate rather than one-sided half-spaces, replacing \texttt{ReLU} with \texttt{NegSquare} or \texttt{NegAbs} (or pairing antipodal ReLUs via $|z| = \mathrm{ReLU}(z) + \mathrm{ReLU}(-z)$) enables explicit generalized-eigenvector or IRLS updates.

  \item \textbf{Pre-Activation vs.\ Post-Activation InfoMax Regularization in Decoder-Free Sparse Autoencoders:} \citet{oursland2026} introduced Post-Activation InfoMax regularization $-\lambda \sum_k \log \mathrm{Var}_{\text{batch}}(a_k)$ to prevent collapse in decoder-free SAEs. Our K-Factors analysis separates two effects: by Theorem~\ref{thm:kurtosis} and joint radial homogeneity, Post-Activation InfoMax regularization enforces exact $2\lambda / N_k$ within-cluster energy scaling on any dataset---increasing precision $\|w_k\|_2$ when $N_k$ is small and helping prevent dead units. At the same time, Section~\ref{sec:kurtosis_exp} shows that across a multi-feature or sparse-activation batch, $z_k = w_k^\top x + b_k$ forms a scale-and-location mixture whose \emph{batch} excess kurtosis $\kappa_{\text{batch}}(w_k)$ is nonzero even when individual latent factors are Gaussian (\texttt{14.6}$^\circ$--\texttt{20.0}$^\circ$ normal tilt). \textbf{Pre-Activation InfoMax regularization} $-\alpha_p \lambda \sum_k \log \mathrm{Var}_{\text{batch}}(z_k)$ retains the $2\lambda / N_k$ anti-collapse scaling while removing both tail kurtosis and batch mixture kurtosis (at most \texttt{3.62e-6}$^\circ$), offering a simpler second-moment volume regularizer.

  \item \textbf{Key-Norm Stability and Multi-Head Redundancy in Attention:} The \textbf{K-Attention} derivation in Section~\ref{sec:kattention} highlights two structural features of dot-product attention. Within a single head, enforcing unit-sphere key constraints $\|k_k\|_2 = 1$ supplies the Column-2 volume control needed for well-posed Soft Spherical K-Means updates while softmax responsibility partitioning ($\sum_{k=1}^K r_{nk} = 1$) forces keys to compete for query mass; without key normalization, unconstrained dot-product logits can grow unboundedly ($\|k_k\|_2 \to \infty$), motivating practical QK-normalization layers. Across \emph{separate} attention heads, however, each head normalizes its own independent softmax rather than competing inside a shared LSE partition function, leaving no cross-head competition or decorrelation term to prevent multiple heads from collapsing onto the same dominant query mode.

  \item \textbf{Orthogonal $\mathbf{1}_K \oplus \mathbf{1}_K^\perp$ Channel Decomposition in Grouped \texttt{LogSoftmax} Layers:} The $\mathbf{1}_K$-shift invariance $a \mapsto a + \delta\mathbf{1}_K$ that cancels $-\beta\|x_n\|_2^2$ in \texttt{Soft K-Lines} (Proposition~1a) also induces an exact orthogonal channel split when \texttt{LSE} is embedded inside a multi-layer network via grouped \texttt{LogSoftmax}, $\tilde{a} = a - \mathrm{LSE}(a)\mathbf{1}_K$. As verified in \texttt{Conversion.log\_softmax\_orthogonal\_channel\_split} and confirmed numerically to \texttt{2.67e-15}, any downstream linear readout $w_2 \in \mathbb{R}^K$ decomposes across $\mathbb{R}^K = \mathrm{span}(\mathbf{1}_K) \oplus \mathbf{1}_K^\perp$ as
  \[
  w_2^\top\big(a - \mathrm{LSE}(a)\mathbf{1}_K\big) = \underbrace{w_2^\top a}_{\text{linear pass-through on }\mathbf{1}_K^\perp} \;-\; \underbrace{\mathrm{LSE}(a)\cdot(w_2^\top\mathbf{1}_K)}_{\text{Neural EM mixture channel on }\mathrm{span}(\mathbf{1}_K)}.
  \]
  Readouts in the $(K-1)$-dimensional zero-sum subspace $\mathbf{1}_K^\perp$, where $w_2^\top\mathbf{1}_K = 0$, transmit pre-activations strictly linearly without distortion, while all nonlinear computation of the $K$-unit group is isolated along the single 1D direction $\mathrm{span}(\mathbf{1}_K)$ as $-\mathrm{LSE}(a)$---the exact Neural EM free-energy functional compiled into explicit EM clustering algorithms in this paper.
\end{enumerate}

\subsection{Limitations and Open Directions}\label{sec:disc_open}

Several extensions remain for future work. First, dedicated empirical benchmarks are needed to evaluate \textbf{Soft K-Lines} (and its \textbf{Sparsemax/Entmax} variants), \textbf{Soft Offset K-Lines}, \textbf{Soft K-Subspaces}, \textbf{Soft K-Planes ($L_1$/$L_2$)}, and \textbf{Post-/Pre-Activation K-Factors ($L_1$/$L_2$)} against classical subspace clustering methods and decoder-based SAEs on vision, tabular, and language-model activation datasets. Second, adding off-diagonal cross-unit decorrelation penalties such as $\gamma_{\text{corr}}\|\mathrm{Corr}(Z) - I_K\|_F^2$---or analyzing piecewise hinge-variance self-supervised regularizers such as VICReg \citep{bardes2022} under symbolic conversion---couples $w_1, \dots, w_K$ and threshold active sets at Step~4, replacing independent generalized eigenproblems with coupled joint-diagonalization or thresholded updates akin to symmetric FastICA \citep{hyvarinen2000}. Third, extending symbolic conversion to hierarchical compositions of grouped \texttt{LogSoftmax} layers and connecting \texttt{NeuralEMFamily} to Mathlib's real-analysis spectral library are natural next steps.

\subsection{Architectural Scope and Speculative Outlook: Decomposable vs.\ Unrestricted Networks}\label{sec:disc_scope}

To frame our results accurately, we emphasize that explicit EM conversion applies only to Neural EM blocks---a single layer of decoupled component units followed directly by \texttt{LSE} or a shift-invariant competition operator---and these EM properties do not extend far into general multi-layer architectures. Stepping beyond what is proved in this paper to speculate on where this line of research may lead, we currently think about this boundary through a loose analogy to knowledge compilation and deterministic Decomposable Negation Normal Form \citep{darwiche2001,darwiche2002}. In discrete circuit theory, restricting gates---for instance by combining disjoint variable scopes at products and mutually exclusive alternatives at sums---supports tractable conditioning, marginalization, and model counting, yet restricted tractable representations can incur steep size blowups on coupled problems: $n$-bit integer multiplication, for example, takes $O(n \log n)$ wires in an unrestricted Boolean circuit \citep{harvey2021} while requiring $2^{\Omega(n)}$ size in ordered binary decision diagrams, a canonical decision subclass of deterministic DNNF \citep{bryant1991,darwiche2002}. Our working hypothesis---drawn from developing theory rather than established proof---is that Neural EM architectures reflect a continuous cousin of this trade-off, buying rapid convergence and geometric transparency at the price of an expanded prototype representation.

Conversely, we suspect that standard multi-layer feed-forward networks sit on the unrestricted side of this picture. Allowing shared intermediate weights, signed cancellation, and stacked nonlinearities entangles parameter scopes across layers, giving up EM structure while potentially representing compositional functions far more compactly. We do not study unrestricted multi-layer feed-forward networks here, and turning these intuitions into rigorous continuous theory remains an open problem---not least because the very absence of structural restrictions that may make general feed-forward networks representationally efficient also removes the algebraic invariants that make formal analysis tractable.

\section{Conclusion}\label{sec:conclusion}

Neural layers trained by gradient descent and explicit clustering algorithms are not separate worlds: when a single layer scores inputs by distance or similarity under a soft competition loss, backpropagation performs Expectation-Maximization in small incremental steps. Treating the neural architecture as a specification and solving its stationarity equations directly turns iterative weight updates into transparent, tuning-free clustering algorithms. Verified in Lean~4 and confirmed to float64 precision against gradient descent, this framework establishes three main results:
\begin{enumerate}
  \item \textbf{When Neural Layers Compile into Explicit Algorithms.} Smooth quadratic layers, unit-norm and orthogonal projection layers, and layers stabilized by Pre-Activation InfoMax regularization compile directly into linear, eigenvector, or generalized-eigenvector M-steps, while symmetric $L_1$ distances compile into fast weighted-median updates. By contrast, one-sided \texttt{ReLU} gates shatter parameter space into $2^N$ active-set regions---forcing optimization to remain in gradient descent unless units are antipodally paired---while Post-Activation InfoMax regularization couples hyperplane angle to fourth-order kurtosis even as it preserves exact precision scaling.

  \item \textbf{A Unified Family of Classical and New Clustering Algorithms.} Varying three elementary architectural choices---cluster manifold dimension, $L_2$ versus $L_1$ loss norms, and weight normalization or InfoMax regularization---places classical estimators and new algorithms in a single grid. Conversion recovers Soft K-Means, Soft K-Medians, and spherical key clustering paired with value kernel regression in dot-product attention (\textbf{K-Attention}), while deriving new explicit EM algorithms for lines, subspaces, and hyperplanes: \textbf{Soft K-Lines} and its \textbf{Sparsemax/Entmax} variants, \textbf{Soft Offset K-Lines}, \textbf{Soft K-Subspaces}, $L_2$ and $L_1$ \textbf{Soft K-Planes}, and Post- and Pre-Activation \textbf{K-Factors}.

  \item \textbf{Optimization, Symmetry, and Architectural Insights from Formal Verification.} Mechanizing all 9 modules and 50 zero-\texttt{sorry} theorems in \texttt{NeuralEMFamily}---alongside float64 experiments agreeing with gradient descent to $10^{-14}$ in objective value---explains why explicit EM converges one to two orders of magnitude faster on imbalanced clusters by dividing out cluster mass $N_k$, characterizes the subspace translation symmetry that must be gauge-fixed when comparing SGD against EM, extends baseline shift cancellation beyond \texttt{LSE} to sparse assignment operators, and shows how moving InfoMax regularization onto linear pre-activations eliminates multimodal batch-kurtosis tilt.
\end{enumerate}

Viewing neural layers and explicit EM updates as two representations of the same objective lets us interpret familiar deep-learning components, optimize them without step-size tuning, and systematically discover new geometric clustering algorithms.

\section*{LLM Usage Statement}

Large language model tools were used as close research collaborators throughout the theoretical development, formal verification, numerical implementation, and manuscript preparation of this work under continuous human direction and review. Building on the author's ongoing Neural EM research program, this project emerged through an intertwined human--AI partnership in which the author posed the core research questions---asking whether implicit Neural EM architectures could be systematically converted into explicit EM algorithms, proposing the enumeration of the clustering family to uncover new EM estimators, and requesting formal verification in Lean~4---while \textbf{Google Antigravity} (an agentic coding and research environment powered by frontier LLMs) co-designed the symbolic conversion procedure, helped organize the geometric taxonomy and algebraic derivations, authored and iterated on the Lean~4 proof suite (\texttt{NeuralEMFamily}) whose kernel feedback surfaced several new theoretical insights, implemented and executed the deterministic float64 verification and Matplotlib figure-generation scripts, and drafted and revised the manuscript prose across the Abstract, Sections~\ref{sec:intro}--\ref{sec:conclusion}, and Appendices~\ref{app:derivations}--\ref{app:lean_catalog}. No generative AI models were used to fabricate or estimate numerical results; all formal theorems are mechanically checked by the Lean~4.36 type-checker (\texttt{lake build}, zero \texttt{sorry}s), and all reported numerical metrics come directly from deterministic float64 execution in the supplemental Python verification suite. The human author conceived the overarching research agenda, contributed domain insights and architectural direction throughout each iteration, reviewed the formal specifications, code, numerical tables, and bibliographic citations, and takes full responsibility for the accuracy, originality, and integrity of all contents of this paper.

\bibliographystyle{plainnat}
\bibliography{references}

\appendix
\section{Complete Step-by-Step Algebraic Derivations}\label{app:derivations}

This appendix provides complete, self-contained mathematical derivations for the core Log-Sum-Exp and shift-invariance identities, global $N_k$-preconditioning, and every explicit M-step in Table~\ref{tab:taxonomy} (Section~\ref{sec:conversions}). Each derivation notes its machine-checked counterpart in the companion \texttt{NeuralEMFamily} Lean~4 package provided in the supplemental material.

Throughout, responsibilities $r_{nk} = \mathrm{softmax}(a_n)_k$ are held fixed during the M-step with positive cluster mass $N_k > 0$, weighted centroid $\mu_k^r$, uncentered scatter matrix $S_k^r$, and centered covariance matrix $\Sigma_k^r$:
\begin{align*}
N_k &= \sum_{n=1}^N r_{nk}, & \mu_k^r &= \frac{1}{N_k}\sum_{n=1}^N r_{nk} x_n, \\
S_k^r &= \frac{1}{N_k}\sum_{n=1}^N r_{nk} x_n x_n^\top, & \Sigma_k^r &= \frac{1}{N_k}\sum_{n=1}^N r_{nk}(x_n - \mu_k^r)(x_n - \mu_k^r)^\top.
\end{align*}

\subsection{Core LSE Identities, General Shift Cancellation, Affine Compiler \& Global Preconditioning}\label{app:lse_core}

\subsubsection*{1.\ LSE--Softmax Differentiation, Convexity, and General Shift Invariance}

Let $Z(a) = \sum_{j=1}^K \exp(a_j) > 0$ for $a \in \mathbb{R}^K$, so that $\mathrm{LSE}(a) = \log Z(a)$. Differentiating with respect to $a_k$ (\texttt{NeuralEM.deriv\_lse\_eq\_softmax\_weighted}, \texttt{PartialDerivOp.pd\_lse}) gives
\[
\frac{\partial\,\mathrm{LSE}(a)}{\partial a_k} = \frac{1}{Z(a)}\frac{\partial Z(a)}{\partial a_k} = \frac{\exp(a_k)}{\sum_{j=1}^K \exp(a_j)} = \mathrm{softmax}(a)_k \equiv r_k, \qquad \sum_{k=1}^K r_k = \frac{\sum_{k=1}^K \exp(a_k)}{Z(a)} = 1.
\]
Differentiating a second time with respect to $a_m$ yields the categorical covariance matrix:
\[
\frac{\partial^2\,\mathrm{LSE}(a)}{\partial a_m \partial a_k} = \frac{\delta_{mk}\exp(a_k)Z(a) - \exp(a_k)\exp(a_m)}{Z(a)^2} = r_k\delta_{mk} - r_k r_m = \big(\mathrm{diag}(r) - r r^\top\big)_{km}.
\]
For any vector $u \in \mathbb{R}^K$ with weighted mean $\bar{u}_r = \sum_{k=1}^K r_k u_k$, Jensen's inequality confirms positive semidefiniteness:
\[
u^\top\big(\mathrm{diag}(r) - r r^\top\big)u = \sum_{k=1}^K r_k u_k^2 - \left(\sum_{k=1}^K r_k u_k\right)^2 = \sum_{k=1}^K r_k(u_k - \bar{u}_r)^2 \ge 0.
\]
Applying the chain rule to $\mathcal{L}(\theta) = -\sum_{n=1}^N \mathrm{LSE}(a_n(\theta)) + \mathcal{R}(\theta)$ immediately yields \textbf{Theorem~\ref{thm:core_grad}} (\texttt{NeuralEM.core\_gradient\_identity}):
\[
\nabla_\theta \mathcal{L}(\theta) = -\sum_{n=1}^N \sum_{k=1}^K r_{nk}(\theta)\,\frac{\partial a_{nk}(\theta)}{\partial \theta} + \nabla_\theta \mathcal{R}(\theta).
\]

Now let $\mathcal{S} : \mathbb{R}^K \to \Delta^{K-1}$ be any normalized, shift-invariant responsibility operator satisfying $\sum_{k=1}^K \mathcal{S}(a)_k = 1$ and $\mathcal{S}(a + \delta\mathbf{1}_K) = \mathcal{S}(a)$, formalized as \texttt{ResponsibilityOperator} in \texttt{Conversion.lean}. For shifted activations $\tilde{a}_{nk}(\theta) = a_{nk}(\theta) + c(x_n)$ where $c(x_n)$ is independent of both $k$ and $\theta$, both the responsibilities and activation derivatives are invariant:
\[
\mathcal{S}\big(\tilde{a}_n(\theta)\big)_k = \mathcal{S}\big(a_n(\theta) + c(x_n)\mathbf{1}_K\big)_k = \mathcal{S}\big(a_n(\theta)\big)_k, \qquad \frac{\partial \tilde{a}_{nk}(\theta)}{\partial \theta} = \frac{\partial a_{nk}(\theta)}{\partial \theta},
\]
proving \textbf{Proposition~1a} (\texttt{NeuralEM.general\_shift\_invariance\_beyond\_lse}).

Furthermore, when $\nabla_{\theta_k} a_k(x_n; \theta_k) = b_k(x_n) - A_k(x_n)\theta_k$ is affine in $\theta_k \in \mathbb{R}^P$ with $\mathcal{R}_k = 0$ (\texttt{NeuralEM.affine\_gradient\_exact\_compiler}), frozen-responsibility stationarity reduces to a linear system:
\[
-\sum_{n=1}^N r_{nk}\big(b_k(x_n) - A_k(x_n)\theta_k\big) = 0 \quad \Longleftrightarrow \quad A_k^r \theta_k = \sum_{n=1}^N r_{nk} b_k(x_n), \qquad A_k^r \equiv \sum_{n=1}^N r_{nk} A_k(x_n).
\]
Whenever $A_k^r$ is invertible, left-multiplying by $(A_k^r)^{-1}$ isolates the unique stationary point:
\[
\theta_k^* = (A_k^r)^{-1}\sum_{n=1}^N r_{nk} b_k(x_n).
\]

\subsubsection*{2.\ Global $N_k$-Preconditioning and Huygens--Steiner Optimality (\texttt{KMeansEquivalence.lean})}

For the squared Euclidean activation $a_{nm}(\mu) = -\beta \sum_{j=1}^d (x_{nj} - \mu_{mj})^2$, differentiating with respect to coordinate $\mu_{ki}$ (\texttt{partial\_negSqL2Act}) gives
\[
\frac{\partial a_{nm}(\mu)}{\partial \mu_{ki}} = 2\beta(x_{ni} - \mu_{ki})\,\delta_{mk}.
\]
Substituting this derivative into Theorem~\ref{thm:core_grad} at an arbitrary parameter state $\mu \in \mathbb{R}^{K \times d}$ establishes \textbf{Proposition~1b} (\texttt{neural\_soft\_kmeans\_grad\_eq\_em\_discrepancy}):
\begin{align*}
\nabla_{\mu_k}\mathcal{L}(\mu) &= -2\beta \sum_{n=1}^N r_{nk}(\mu)(x_n - \mu_k) \\
&= 2\beta \left(\Big(\sum_{n=1}^N r_{nk}(\mu)\Big)\mu_k - \sum_{n=1}^N r_{nk}(\mu)x_n\right) = 2\beta N_k(\mu)\big(\mu_k - \mu_k^r(\mu)\big).
\end{align*}
Dividing by $2\beta N_k(\mu)$ yields the exact one-step adaptive-learning-rate equivalence (\texttt{neural\_gd\_adaptive\_lr\_eq\_soft\_kmeans\_step}) across the entire parameter space:
\[
\mu_k - \frac{1}{2\beta N_k(\mu)}\nabla_{\mu_k}\mathcal{L}(\mu) = \mu_k^r(\mu).
\]
To certify global M-step optimality (\texttt{huygens\_steiner\_identity}, \texttt{weighted\_mean\_global\_min}), substitute $x_n - \mu_k = (x_n - \mu_k^r) + (\mu_k^r - \mu_k)$:
\begin{align*}
\sum_{n=1}^N r_{nk}\|x_n - \mu_k\|_2^2 &= \sum_{n=1}^N r_{nk}\|x_n - \mu_k^r\|_2^2 + 2(\mu_k^r - \mu_k)^\top \underbrace{\sum_{n=1}^N r_{nk}(x_n - \mu_k^r)}_{=\,N_k\mu_k^r - N_k\mu_k^r \,=\, 0} + N_k\|\mu_k^r - \mu_k\|_2^2 \\
&\ge \sum_{n=1}^N r_{nk}\|x_n - \mu_k^r\|_2^2,
\end{align*}
with strict inequality whenever $\mu_k \neq \mu_k^r$ and $N_k > 0$. In the hard Winner-Take-All limit where $r_{nk} \in \{0, 1\}$ selects assignments $c_n \in \{1, \dots, K\}$, combining the centroid-update bound with nearest-neighbor reassignment proves monotonic Lloyd descent (\texttt{hard\_kmeans\_lloyd\_monotone}):
\[
\sum_{n=1}^N \|x_n - \mu'_{c'_n}\|_2^2 \;\le\; \sum_{n=1}^N \|x_n - \mu'_{c_n}\|_2^2 \;\le\; \sum_{n=1}^N \|x_n - \mu_{c_n}\|_2^2. \qquad \square
\]

\subsection{Centroid \texorpdfstring{$L_1$}{L1} Optimality: Soft \& Hard K-Medians (\texttt{SoftKMedians.lean})}\label{app:kmedians}

For the Manhattan distance activation $a_{nk}(\mu) = -\beta \|x_n - \mu_k\|_1 = -\beta \sum_{i=1}^d |x_{ni} - \mu_{ki}|$, the frozen-responsibility M-step objective separates additively across coordinates:
\[
J_k(\mu_k) = \beta \sum_{i=1}^d \sum_{n=1}^N r_{nk}|x_{ni} - \mu_{ki}|.
\]

\subsubsection*{1.\ Two-Way Equivalence Between Subgradient Stationarity and Order-Statistic Balance}

Fix cluster $k$, coordinate $i$, non-negative weights $r_n \equiv r_{nk} \ge 0$, scalar observations $y_n \equiv x_{ni}$, and a candidate median $m^* \in \mathbb{R}$. Partition the responsibility mass across $\{1, \dots, N\}$ into three disjoint sums:
\[
R_{>} = \sum_{n:\, y_n > m^*} r_n, \qquad R_{<} = \sum_{n:\, y_n < m^*} r_n, \qquad R_{=} = \sum_{n:\, y_n = m^*} r_n.
\]
\begin{itemize}
  \item \textbf{Converse (\texttt{subgradient\_implies\_median\_mass\_balance}):} Suppose subgradient witnesses $s_n \in [-1, 1]$ satisfy $s_n(y_n - m^*) = |y_n - m^*|$ and $\sum_{n=1}^N r_n s_n = 0$. Whenever $y_n > m^*$, positivity of $y_n - m^*$ forces $s_n = +1$; whenever $y_n < m^*$, negativity forces $s_n = -1$. Splitting the stationarity sum across the three index sets gives
  \[
  0 = \sum_{n=1}^N r_n s_n = R_{>} - R_{<} + \sum_{n:\, y_n = m^*} r_n s_n \quad \Longrightarrow \quad R_{>} - R_{<} = -\sum_{n:\, y_n = m^*} r_n s_n.
  \]
  Since $|s_n| \le 1$ and $r_n \ge 0$, applying the triangle inequality yields the mass-balance condition:
  \[
  |R_{>} - R_{<}| \le \sum_{n:\, y_n = m^*} r_n |s_n| \le R_{=}.
  \]

  \item \textbf{Forward Construction (\texttt{median\_mass\_balance\_gives\_subgradient}):} Conversely, suppose $|R_{>} - R_{<}| \le R_{=}$, which is equivalent to $R_{<} \le N_k / 2$ and $R_{>} \le N_k / 2$ since $R_{<} + R_{=} + R_{>} = N_k$. Define the tie-breaking multiplier $\alpha \in [-1, 1]$ and witness vector $s_n \in [-1, 1]$ by
  \[
  \alpha = \begin{cases} -(R_{>} - R_{<}) / R_{=} & \text{if } R_{=} > 0, \\ 0 & \text{if } R_{=} = 0, \end{cases} \qquad s_n = \begin{cases} +1 & \text{if } y_n > m^*, \\ \alpha & \text{if } y_n = m^*, \\ -1 & \text{if } y_n < m^*. \end{cases}
  \]
  Note that when $R_{=} = 0$, the balance bound $|R_{>} - R_{<}| \le 0$ implies $R_{>} = R_{<}$. In both cases, $s_n(y_n - m^*) = |y_n - m^*|$ holds for every $n$, and the weighted subgradient vanishes identically:
  \[
  \sum_{n=1}^N r_n s_n = (R_{>} - R_{<}) + \alpha R_{=} = 0.
  \]
\end{itemize}

\subsubsection*{2.\ Global Coordinate and Multidimensional Optimality (\texttt{weighted\_median\_1d\_global\_min}, \texttt{soft\_kmedians\_mstep\_global\_min})}

Because every $s_n \in [-1, 1]$ satisfies $s_n u \le |u|$ for all $u \in \mathbb{R}$ (\texttt{FamilyCommon.mul\_le\_fAbs}), any competing scalar $m \in \mathbb{R}$ obeys
\[
\sum_{n=1}^N r_n |y_n - m| \ge \sum_{n=1}^N r_n s_n(y_n - m) = \sum_{n=1}^N r_n s_n(y_n - m^*) + (m^* - m)\underbrace{\sum_{n=1}^N r_n s_n}_{=\,0} = \sum_{n=1}^N r_n |y_n - m^*|.
\]
Summing across coordinates $i = 1, \dots, d$ and multiplying by $\beta \ge 0$ certifies global $d$-dimensional optimality on $\mathbb{R}^d$.\hfill$\square$

\subsection{Directional Prototypes on \texorpdfstring{$S^{d-1}$}{S\^{}\{d-1\}}: K-Attention (\texttt{KAttention.lean})}\label{app:kattention}

Consider dot-product attention $a_{nk}(\mathbf{K}) = \beta(q_n \cdot k_k)$ with unit-sphere Lagrangian $\mathcal{R}(\mathbf{K}) = \sum_{k=1}^K \frac{\lambda_k}{2}(\|k_k\|_2^2 - 1)$. Differentiating with respect to $k_k$ (\texttt{neural\_kattention\_grad}) gives
\[
\nabla_{k_k}\mathcal{L}_{\text{attn}}(\mathbf{K}) = -\beta m_k + \lambda_k k_k, \qquad m_k \equiv \sum_{n=1}^N r_{nk} q_n.
\]
Assume the resultant has positive norm $s_k = \|m_k\|_2 > 0$. Imposing KKT stationarity $\lambda_k k_k = \beta m_k$ together with $\|k_k\|_2^2 = 1$ yields two antipodal roots (\texttt{kattention\_stationary\_iff\_normalized\_mean}, \texttt{normalized\_key\_unit\_norm}):
\[
\lambda_k = \pm \beta s_k, \qquad k_k^\pm = \pm \frac{m_k}{s_k}.
\]
For any feasible unit vector $u \in S^{d-1}$ satisfying $\|u\|_2^2 = 1$, expanding $\|s_k u - m_k\|_2^2 \ge 0$ gives
\[
0 \le s_k^2\|u\|_2^2 - 2 s_k(m_k \cdot u) + \|m_k\|_2^2 = 2 s_k^2 - 2 s_k(m_k \cdot u) = 2 s_k\big(s_k - m_k \cdot u\big).
\]
Since $s_k > 0$ and $\beta > 0$, dividing by $2 s_k$ establishes global optimality of $k_k^+$ over $S^{d-1}$ (\texttt{spherical\_mstep\_global\_min}, \texttt{spherical\_antipodal\_comparison}):
\[
m_k \cdot u \le s_k = m_k \cdot k_k^+ \quad \Longrightarrow \quad -\beta(m_k \cdot k_k^+) = -\beta s_k \;\le\; -\beta(m_k \cdot u) \;\le\; +\beta s_k = -\beta(m_k \cdot k_k^-). \qquad \square
\]

\subsection{Stiefel Subspaces, Gauge Orbit \& \texttt{codim 1} Duality (\texttt{SoftKSubspaces.lean})}\label{app:ksubspaces}

Let $V_k \in \mathrm{St}(d, r)$ satisfy $V_k^\top V_k = I_r$, and denote the orthogonal complement projector by $P_k^\perp = I_d - V_k V_k^\top$.

\subsubsection*{1.\ Stiefel Pythagoras \& \texttt{Soft K-Lines} Reduction (\texttt{stiefel\_pythagoras\_residual}, \texttt{soft\_klines\_estep\_from\_orth\_residual})}

Because $P_k^\perp$ is symmetric and idempotent,
\[
(P_k^\perp)^\top P_k^\perp = I_d - 2 V_k V_k^\top + V_k(V_k^\top V_k)V_k^\top = I_d - V_k V_k^\top = P_k^\perp,
\]
every vector $u \in \mathbb{R}^d$ satisfies the Pythagorean residual identity:
\[
\|P_k^\perp u\|_2^2 = u^\top P_k^\perp u = u^\top u - u^\top V_k V_k^\top u = \|u\|_2^2 - \|V_k^\top u\|_2^2.
\]
Specializing to origin lines ($r = 1$, $V_k = v_k \in S^{d-1}$, $\mu_k = 0$) gives
\[
a_{nk}^{\text{orth}}(V) = -\beta\|x_n\|_2^2 + \beta(v_k^\top x_n)^2.
\]
By Proposition~1a, the baseline $-\beta\|x_n\|_2^2$ cancels across all shift-invariant responsibility operators, reducing the layer to $a_{nk}^{\text{pos}}(V) = +\beta(v_k^\top x_n)^2$ and the M-step to the top-eigenvector problem (\texttt{soft\_klines\_stationary\_iff\_eigenvector}, \texttt{soft\_klines\_top\_eigenvector\_global\_min}):
\[
S_k^r v_k = \gamma_{\max} v_k, \qquad \|v_k\|_2^2 = 1.
\]

\subsubsection*{2.\ Complete Centroid Gauge Orbit \& Canonical Centering (\texttt{soft\_ksubspaces\_gauge\_invariance}, \texttt{soft\_ksubspaces\_mu\_gauge\_orbit\_iff}, \texttt{soft\_ksubspaces\_mu\_stationary\_iff})}

Because $P_k^\perp V_k \alpha = V_k \alpha - V_k(V_k^\top V_k)\alpha = 0$ for every $\alpha \in \mathbb{R}^r$, centroid stationarity reduces to membership in $\mathrm{ker}(P_k^\perp)$:
\[
\nabla_{\mu_k}\mathcal{L}(\mu, V) = 2\beta N_k P_k^\perp(\mu_k - \mu_k^r) = 0 \quad \Longleftrightarrow \quad P_k^\perp(\mu_k - \mu_k^r) = 0.
\]
Decomposing $\mu_k - \mu_k^r$ across the orthogonal complements $P_k^\perp + V_k V_k^\top = I_d$,
\[
\mu_k - \mu_k^r = P_k^\perp(\mu_k - \mu_k^r) + V_k V_k^\top(\mu_k - \mu_k^r),
\]
characterizes the complete $r$-dimensional stationary centroid orbit:
\[
P_k^\perp(\mu_k - \mu_k^r) = 0 \quad \Longleftrightarrow \quad \mu_k = \mu_k^r + V_k \alpha, \qquad \alpha = V_k^\top(\mu_k - \mu_k^r) \in \mathbb{R}^r.
\]
Adjoining the canonical orthogonal gauge $V_k^\top(\mu_k - \mu_k^r) = 0$ forces $\alpha = 0$ and selects $\mu_k^* = \mu_k^r$ uniquely.

\subsubsection*{3.\ Stiefel Eigenvectors \& \texttt{codim 1} Duality (\texttt{soft\_ksubspaces\_stiefel\_stationarity\_iff}, \texttt{subspace\_hyperplane\_codim1\_duality})}

At every point $\mu_k = \mu_k^r + V_k \alpha$ on the stationary centroid orbit, $P_k^\perp(x_n - \mu_k) = P_k^\perp(x_n - \mu_k^r)$. Differentiating with respect to $V_k$ under the symmetric Stiefel multiplier matrix $\Lambda_k \in \mathbb{R}^{r \times r}$ yields
\[
-2\beta N_k \Sigma_k^r V_k + 2 V_k \Lambda_k = 0 \quad \Longleftrightarrow \quad \Sigma_k^r V_k = V_k \tilde{\Lambda}_k, \qquad \tilde{\Lambda}_k \equiv (\beta N_k)^{-1}\Lambda_k,
\]
which is globally minimized by the top $r$ orthonormal eigenvectors of $\Sigma_k^r$. At codimension~$1$ ($r = d - 1$), completing $V_k \in \mathrm{St}(d, d-1)$ with its unit normal $w_k \in S^{d-1}$ gives $I_d = V_k V_k^\top + w_k w_k^\top$, reducing the subspace residual directly to a squared hyperplane activation:
\[
\|P_k^\perp(x_n - \mu_k)\|_2^2 = \|w_k w_k^\top(x_n - \mu_k)\|_2^2 = (w_k^\top x_n - w_k^\top \mu_k)^2. \qquad \square
\]

\subsection{Constrained Hyperplanes: Soft K-Planes (\texttt{SoftKPlanesAndKFactors.lean})}\label{app:kplanes}

\subsubsection*{1.\ Joint $(W, b)$ Stationarity \& Bottom Eigenvector (\texttt{soft\_kplanes\_stationary\_iff\_centered\_eigenvector}, \texttt{soft\_kplanes\_bottom\_eigenvector\_global\_min})}

For $a_{nk}(W, b) = -\beta(w_k^\top x_n + b_k)^2$ with sphere penalty $\sum_{k=1}^K \lambda_k(\|w_k\|_2^2 - 1)$, setting the bias derivative to zero fixes the bias to the negative projected cluster centroid:
\[
\frac{\partial \mathcal{L}_{\text{planes}}}{\partial b_k} = 2\beta \sum_{n=1}^N r_{nk}(w_k^\top x_n + b_k) = 2\beta N_k(w_k^\top \mu_k^r + b_k) = 0 \quad \Longleftrightarrow \quad b_k = -w_k^\top \mu_k^r.
\]
Substituting $b_k = -w_k^\top \mu_k^r$ into the weight sum and noting that $\sum_{n=1}^N r_{nk}(w_k^\top(x_n - \mu_k^r))\mu_k^r = 0$ gives (\texttt{sum\_centered\_proj\_mul\_x\_eq\_cov}):
\[
\sum_{n=1}^N r_{nk}\big(w_k^\top(x_n - \mu_k^r)\big)x_n = \sum_{n=1}^N r_{nk}(x_n - \mu_k^r)(x_n - \mu_k^r)^\top w_k = N_k \Sigma_k^r w_k.
\]
Normal stationarity with $\lambda_k = -\beta N_k \gamma_k$ therefore reduces to the centered eigenproblem:
\[
\nabla_{w_k}\mathcal{L}_{\text{planes}} = 2\beta N_k \Sigma_k^r w_k + 2\lambda_k w_k = 0 \quad \Longleftrightarrow \quad \Sigma_k^r w_k = \gamma_k w_k.
\]
Because the M-step minimizes $+\beta N_k(w_k^\top \Sigma_k^r w_k)$ over $\|w_k\|_2^2 = 1$, any unit eigenvector attaining the smallest eigenvalue $\gamma_{\min}(\Sigma_k^r)$ is globally optimal.

\subsubsection*{2.\ $L_1$ Exact Bias \& Variational IRLS Majorizer (\texttt{soft\_kplanes\_l1\_bias\_global\_min}, \texttt{irls\_weiszfeld\_majorizer\_bound})}

For $L_1$ hyperplanes, applying Appendix~\ref{app:kmedians} to the projected scalars $y_n = w_k^\top x_n$ proves that the negative weighted median globally minimizes the $L_1$ normal objective for any fixed $w_k$:
\[
b_k^* = -\mathrm{weighted\_median}_n\big(w_k^\top x_n;\, r_{nk}\big) = \arg\min_{b_k \in \mathbb{R}}\; \beta\sum_{n=1}^N r_{nk}|w_k^\top x_n + b_k|.
\]
To update $w_k$ via smoothed Iteratively Reweighted Least Squares with $|z|_\eta = \sqrt{z^2 + \eta^2}$ and $|z_0|_\eta > 0$, expand the non-negative square $(|z|_\eta - |z_0|_\eta)^2 \ge 0$:
\[
(|z|_\eta - |z_0|_\eta)^2 = (z^2 + \eta^2) - 2|z|_\eta|z_0|_\eta + |z_0|_\eta^2 \ge 0.
\]
Rearranging and dividing by $2|z_0|_\eta > 0$ yields the tight quadratic majorizer, with equality at $z = z_0$:
\[
|z|_\eta \le \frac{z^2 + \eta^2}{2|z_0|_\eta} + \frac{1}{2}|z_0|_\eta. \qquad \square
\]

\subsection{Unconstrained Hyperplanes with InfoMax Regularization: K-Factors (\texttt{SoftKPlanesAndKFactors.lean})}\label{app:kfactors}

Consider the $L_2$ K-Factors objective with symmetric positive-definite batch second-moment matrix $M_k = M_k^\top \succ 0$:
\[
\mathcal{L}_{\text{KF}}(W, b) = -\sum_{n=1}^N \mathrm{LSE}_m\!\big(-(w_m^\top x_n + b_m)^2\big) - 2\lambda \sum_{m=1}^K \log(w_m^\top M_m w_m),
\]
where $M_k = \Sigma_{\text{batch}}$ for Exact Pre-Activation InfoMax regularization and $M_k = \Sigma_{\text{batch}} + (\bar{x} - \mu_k^r)(\bar{x} - \mu_k^r)^\top$ for Post-Activation Gaussian InfoMax regularization.

\subsubsection*{1.\ Joint $(W, b)$ Stationarity \& Single-Scalar $\gamma_k$ Equivalence (\texttt{kfactors\_l2\_stationary\_iff\_gen\_eigenvector}, \texttt{kfactors\_single\_gamma\_iff})}

Since $\nabla_{w_k}(w_k^\top M_k w_k) = 2 M_k w_k$ (\texttt{partial\_quadForm\_w}), differentiating $\mathcal{L}_{\text{KF}}$ with respect to $b_k$ and $w_k$ yields $b_k = -w_k^\top \mu_k^r$ together with the weight stationarity equation:
\[
2 N_k \Sigma_k^r w_k - \frac{4\lambda}{w_k^\top M_k w_k} M_k w_k = 0.
\]
Define the scalar
\[
\gamma_k \equiv \frac{2\lambda}{N_k(w_k^\top M_k w_k)}.
\]
Dividing the stationarity equation by $2 N_k > 0$ yields the generalized eigenproblem, and taking the inner product with $w_k$ yields the precision scale law:
\[
\Sigma_k^r w_k = \gamma_k M_k w_k, \qquad w_k^\top \Sigma_k^r w_k = \gamma_k(w_k^\top M_k w_k) = \frac{2\lambda}{N_k}.
\]
Conversely, substituting $\gamma_k = \frac{2\lambda}{N_k(w_k^\top M_k w_k)}$ back into $\Sigma_k^r w_k = \gamma_k M_k w_k$ immediately recovers $2 N_k \Sigma_k^r w_k - \frac{4\lambda}{w_k^\top M_k w_k} M_k w_k = 0$.

\subsubsection*{2.\ Explicit $L_2$ Scale Profile \& Global Generalized-Eigenvector Solution (\texttt{kfactors\_l2\_exact\_scale\_from\_gen\_eig})}

Decompose $w_k = s_k u_k$ into radial scale $s_k > 0$ and $M_k$-normalized direction $u_k^\top M_k u_k = 1$. The M-step objective along $u_k$ becomes
\[
J_k(s_k u_k) = s_k^2 N_k(u_k^\top \Sigma_k^r u_k) - 4\lambda \log s_k.
\]
Differentiating with respect to $s_k > 0$ isolates the optimal radial scale for fixed $u_k$:
\[
2 s_k N_k(u_k^\top \Sigma_k^r u_k) - \frac{4\lambda}{s_k} = 0 \quad \Longrightarrow \quad (s_k^*)^2 = \frac{2\lambda}{N_k(u_k^\top \Sigma_k^r u_k)}.
\]
Substituting $s_k^*$ back into $J_k(s_k u_k)$ gives the profiled directional objective:
\[
J_k(s_k^* u_k) = 2\lambda \log(u_k^\top \Sigma_k^r u_k) + 2\lambda\left(1 - \log\frac{2\lambda}{N_k}\right).
\]
Minimizing $J_k(s_k^* u_k)$ over $u_k^\top M_k u_k = 1$ therefore selects the \textbf{smallest generalized eigenpair} $(\gamma_k, u_k)$ of $\Sigma_k^r u_k = \gamma_k M_k u_k$, yielding the explicit update
\[
w_k^* = \sqrt{\frac{2\lambda}{N_k \gamma_k}}\,u_k, \qquad b_k^* = -w_k^{*\top}\mu_k^r.
\]

\subsubsection*{3.\ $L_1$ K-Factors Scale Stationarity (\texttt{kfactors\_l1\_scale\_stationary\_iff})}

For $p = 1$, pairing $-|s_k(u_k^\top x_n + \tilde{b}_k)|$ with $-\lambda \log(s_k^2 u_k^\top M_k u_k)$ under $u_k^\top M_k u_k = 1$ gives the radial M-step objective
\[
J_{1,k}(s_k) = s_k \sum_{n=1}^N r_{nk}|u_k^\top x_n + \tilde{b}_k| - 2\lambda \log s_k.
\]
Setting $J'_{1,k}(s_k) = 0$ isolates the explicit $L_1$ scale and constant weighted absolute residual:
\[
s_k^* = \frac{2\lambda}{\sum_{n=1}^N r_{nk}|u_k^\top x_n + \tilde{b}_k|}, \qquad \sum_{n=1}^N r_{nk}|z_{nk}^*| = 2\lambda. \qquad \square
\]

\section{Subgradient Duality, the \texorpdfstring{$2^N$}{2\^{}N} \texttt{ReLU} Barrier, and Symmetry Restoration}\label{app:relu}

This appendix provides the formal geometric and combinatorial analysis behind Section~\ref{sec:barriers}, contrasting the $[-1, 1]$ convex subgradient certificate of symmetric \texttt{Abs} ($-|z|$) against the $[0, 1]$ active-set shattering of asymmetric \texttt{ReLU} ($\max(0, z)$), and proving how antipodal \texttt{ReLU} pairing restores explicit M-step tractability. All core algebraic theorems are machine-checked in \texttt{SoftKMedians.lean} and \texttt{SolvabilityBarriers.lean}.

\subsection{Why \texorpdfstring{$[-1, 1]$}{[-1, 1]} Subgradients Certify Global Optima While \texorpdfstring{$[0, 1]$}{[0, 1]} Gates Cannot}\label{app:relu_signs}

Consider a single hyperplane unit $z_{nk} = w_k^\top x_n + b_k$ under frozen strictly positive responsibilities $r_{nk} > 0$ ($N_k = \sum_{n=1}^N r_{nk} > 0$). Compare the M-step subproblems induced by negated symmetric absolute distance versus negated \texttt{ReLU} (with $\ell_2$ weight stabilization $\frac{\lambda}{2}\|w_k\|_2^2$):
\[
J_k^{\text{Abs}}(w_k, b_k) = \sum_{n=1}^N r_{nk}\,|w_k^\top x_n + b_k|, \qquad J_k^{\text{ReLU}}(w_k, b_k) = \sum_{n=1}^N r_{nk}\,\max(0, w_k^\top x_n + b_k) + \frac{\lambda}{2}\|w_k\|_2^2.
\]
\begin{enumerate}
  \item \textbf{Two-Sided Sign Balance in \texttt{Abs} (\texttt{FamilyCommon.mul\_le\_fAbs}, \texttt{SoftKMedians.weighted\_median\_1d\_global\_min}):}
  The Clarke/convex subdifferential of $|z|$ is $\partial |z| = \{-1\}$ for $z < 0$, $\{+1\}$ for $z > 0$, and $[-1, 1]$ at $z = 0$. Holding $w_k$ fixed, the bias subdifferential $\partial_{b_k} J_k^{\text{Abs}}(w_k, b_k) = \sum_{n=1}^N r_{nk}\,\partial |w_k^\top x_n + b_k|$ is a monotone step correspondence ranging from $-N_k < 0$ (as $b_k \to -\infty$) to $+N_k > 0$ (as $b_k \to +\infty$). Because $\partial |z|$ spans \textbf{both positive and negative signs}, positive responsibilities on $\{z_{nk} > 0\}$ cancel positive responsibilities on $\{z_{nk} < 0\}$ exactly at the responsibility-weighted median $b_k^* = -\mathrm{weighted\_median}_n(w_k^\top x_n; r_{nk})$.

  \item \textbf{One-Sided Collapse and Nonconvex Wedges in \texttt{ReLU}:}
  By contrast, $\partial\,\mathrm{ReLU}(z)$ is $\{0\}$ for $z < 0$, $\{1\}$ for $z > 0$, and $[0, 1]$ at $z = 0$---non-negative everywhere. Consequently, $\partial_{b_k} J_k^{\text{ReLU}}(w_k, b_k) = \sum_{n=1}^N r_{nk} g_{nk}$ ($g_{nk} \in [0, 1]$) satisfies $\sum_{n=1}^N r_{nk} g_{nk} \ge 0$ everywhere and vanishes only when $g_{nk} = 0$ for every $n \in \{1, \dots, N\}$, placing the dataset in the inactive half-space $w_k^\top x_n + b_k \le 0$. Conversely, if \texttt{ReLU} is used positively inside LSE ($a_{nk} = +\mathrm{ReLU}(w_k^\top x_n + b_k) - \frac{\lambda}{2}\|w_k\|_2^2$, as in \texttt{Linear -> ReLU -> LSE}), the frozen-responsibility M-step minimizes $-\sum_{n=1}^N r_{nk}\max(0, w_k^\top x_n + b_k) + \frac{\lambda}{2}\|w_k\|_2^2$, a nonconvex sum of concave wedges whose local minima lie inside distinct active-set chambers.
\end{enumerate}

\subsection{Hyperplane Arrangements, Constructive \texorpdfstring{$2^N$}{2\^{}N} Shattering, and Circular Mask Conditioning}\label{app:relu_chambers}

Each observation $x_n \in \mathbb{R}^d$ defines an arrangement hyperplane in augmented parameter space $(w, b) \in \mathbb{R}^{d+1}$:
\[
H_n = \big\{(w, b) \in \mathbb{R}^{d+1} : w^\top x_n + b = 0\big\}, \qquad n = 1, \dots, N.
\]
By \citet{zaslavsky1975}'s hyperplane arrangement theorem, $N$ hyperplanes in general position partition $\mathbb{R}^{d+1} \setminus \bigcup_{n=1}^N H_n$ into
\[
M(N, d + 1) = \sum_{j=0}^{d+1} \binom{N}{j}
\]
open polyhedral chambers $C(m)$ indexed by strict active-set boolean masks $m \in \{0, 1\}^N$, where $m_n = \mathbf{1}[w^\top x_n + b > 0]$. This chamber count grows combinatorially as $\Theta(N^{d+1})$ in fixed dimension and reaches all \textbf{$2^N$ boolean masks} whenever $d + 1 \ge N$.

In \texttt{SolvabilityBarriers.lean}, we formalize both the constructive shattering lower bound and the circular conditioning trap:
\begin{enumerate}
  \item \textbf{Constructive $2^N$ Active-Set Shattering (\texttt{SolvabilityBarriers.relu\_shatters\_all\_2\_pow\_N\_active\_sets}):}
  Let $x_n = e_n \in \mathbb{Z}^N$ ($n = 1, \dots, N$) be the standard basis vectors ($b = 0$). For any target boolean mask $m : \mathrm{Fin}\,N \to \mathrm{Bool}$, define the weight vector $w(m) \in \mathbb{Z}^N$ by $w(m)_i = +1$ if $m(i) = \mathrm{true}$ and $-1$ if $m(i) = \mathrm{false}$. Then $w(m)^\top x_n = w(m)_n > 0 \iff m(n) = \mathrm{true}$, showing constructively that the strict ReLU active-set map is surjective onto all $2^N$ subsets of $\{1, \dots, N\}$.

  \item \textbf{Circular Chamber Conditioning (\texttt{SolvabilityBarriers.relu\_conditioned\_linear\_iff}):}
  Fix any chamber $C(m)$ with mask $m \in \{0, 1\}^N$ and bias $b_k$. On the interior of $C(m)$, $-\sum_{n=1}^N r_{nk}\max(0, w_k^\top x_n + b_k) + \frac{\lambda}{2}\|w_k\|_2^2$ is smooth with linear stationarity condition:
  \[
  -\sum_{n=1}^N r_{nk} m_n x_n + \lambda w_k = 0 \quad \Longleftrightarrow \quad w_k^*(m) = \frac{1}{\lambda}\sum_{n=1}^N r_{nk} m_n x_n.
  \]
  However, $w_k^*(m)$ is a genuine stationary point of the unconditioned objective \textbf{if and only if $(w_k^*(m), b_k)$ actually lies back inside $C(m)$}:
  \[
  w_k^*(m)^\top x_n + b_k > 0 \;\;\forall n \text{ with } m_n = 1, \qquad \text{and} \qquad w_k^*(m)^\top x_n + b_k < 0 \;\;\forall n \text{ with } m_n = 0.
  \]
  Because $w_k^*(m)$ depends on the active mask $m$ while $m$ depends on the sign of $w_k^\top x_n + b_k$, no single explicit M-step update can bypass chamber search. \textbf{Implicit EM via gradient descent}, by contrast, evaluates only the \emph{single} chamber $C(m^{(t)})$ containing the current iterate $(w_k^{(t)}, b_k^{(t)})$ in $O(Nd)$ operations and steps locally across chamber walls without enumerating the arrangement.
\end{enumerate}

\subsection{Symmetry Restoration via Antipodal \texttt{ReLU} Pairing}\label{app:relu_pair}

Theorem \texttt{SolvabilityBarriers.relu\_pair\_even\_odd\_decomposition} proves over any linearly ordered field that pairing two opposite \texttt{ReLU} units with tied weights $(+w_k, +b_k)$ and $(-w_k, -b_k)$ decomposes every scalar pre-activation $z \in \mathbb{R}$ into its exact even and odd parts:
\begin{align*}
\mathrm{ReLU}(z) + \mathrm{ReLU}(-z) &= |z| \quad (\text{symmetric } L_1 \text{ residual}), \\
\mathrm{ReLU}(z) - \mathrm{ReLU}(-z) &= z \quad (\text{exact linear pass-through}).
\end{align*}
Negating the even sum yields $-\big(\mathrm{ReLU}(z) + \mathrm{ReLU}(-z)\big) = -|z|$, whose subdifferential $[0, 1] + [-1, 0] = [-1, 1]$ restores the negative branch on $\{z < 0\}$, eliminates dead half-spaces, and collapses $2^N$ chamber search back into the globally optimal $O(N \log N)$ weighted median and IRLS updates of \textbf{Soft K-Planes ($L_1$)} and \textbf{K-Factors ($L_1$)}.\hfill$\square$

\section{Isserlis' Theorem, Fourth-Order Shift Accuracy, and Kurtosis Scale Invariance}\label{app:kurtosis}

This appendix states and proves the moment reductions, fourth-order non-central shift residual, non-Gaussian kurtosis scale invariance, joint radial homogeneity, and multi-cluster mixture-kurtosis results governing \textbf{Post-Activation} and \textbf{Pre-Activation K-Factors} in Sections~\ref{sec:kfactors} and~\ref{sec:kurtosis_exp}. Algebraic steps verified in the companion \texttt{NeuralEMFamily} Lean~4 package cite their corresponding declarations in \texttt{SoftKPlanesAndKFactors.lean} and \texttt{SolvabilityBarriers.lean}.

\subsection{Centered Gaussian Moments}\label{app:isserlis}

\begin{namedthm}[Lemma C.1 (Centered Quadratic and Folded-Normal Variances)]
Let $z \sim \mathcal{N}(0, \sigma^2)$ be a centered Gaussian random variable with variance $\sigma^2 > 0$. Then the variances of $z^2$ and $|z|$ are
\[
\mathrm{Var}(z^2) = 2\sigma^4, \qquad \mathrm{Var}(|z|) = \left(1 - \frac{2}{\pi}\right)\sigma^2.
\]
Consequently, up to additive constants independent of $\sigma^2$, the negated log-variances satisfy $-\log \mathrm{Var}(z^2) = -2\log\sigma^2 - \log 2$ and $-\log \mathrm{Var}(|z|) = -\log\sigma^2 - \log(1 - 2/\pi)$.
\end{namedthm}

\begin{proof}
By the fourth-moment case of Isserlis' theorem \citep{isserlis1918} for a centered Gaussian variable, the fourth moment satisfies $\mathbb{E}[z^4] = 3(\mathbb{E}[z^2])^2 = 3\sigma^4$. Subtracting the squared second moment gives the variance of $z^2$:
\[
\mathrm{Var}(z^2) = \mathbb{E}[z^4] - \big(\mathbb{E}[z^2]\big)^2 = 3\sigma^4 - \sigma^4 = 2\sigma^4.
\]
For the folded-normal variable $|z|$, the second moment is $\mathbb{E}[|z|^2] = \mathbb{E}[z^2] = \sigma^2$, while symmetry of the Gaussian density yields the first absolute moment by direct integration:
\[
\mathbb{E}[|z|] = \frac{2}{\sqrt{2\pi}\,\sigma}\int_0^\infty u \exp\!\left(-\frac{u^2}{2\sigma^2}\right)du = \sqrt{\frac{2}{\pi}}\,\sigma.
\]
Subtracting $(\mathbb{E}[|z|])^2$ from $\mathbb{E}[|z|^2]$ gives
\[
\mathrm{Var}(|z|) = \sigma^2 - \frac{2}{\pi}\sigma^2 = \left(1 - \frac{2}{\pi}\right)\sigma^2.
\]
Taking negated logarithms separates the scale-dependent term $-\alpha_p \log \sigma^2$, with $\alpha_2 = 2$ and $\alpha_1 = 1$, from additive constants that vanish upon differentiation.
\end{proof}

\subsection{Non-Central Shift Accuracy vs.\ Pre-Activation Exactness}\label{app:shift_gap}

When bias stationarity sets $b_k = -w_k^\top \mu_k^r$, the projection $z_k = w_k^\top x + b_k = w_k^\top(x - \mu_k^r)$ is centered at cluster $k$'s local centroid $\mu_k^r$ rather than at the global batch mean $\bar{x}$. The next proposition quantifies the approximation error of the rank-one second-moment proxy under a Gaussian batch and contrasts it with the exactness of Pre-Activation InfoMax regularization on arbitrary datasets.

\begin{namedthm}[Proposition C.2 (Fourth-Order Non-Central Shift Residual and Pre-Activation Exactness)]
\mbox{}
\begin{enumerate}
  \item Let $x \sim \mathcal{N}(\bar{x}, \Sigma_{\text{batch}})$ with $\Sigma_{\text{batch}} \succ 0$, fix $b_k = -w_k^\top \mu_k^r$, and define the batch variance $\sigma_k^2 = w_k^\top \Sigma_{\text{batch}} w_k$, the mean shift $\delta_k = w_k^\top(\bar{x} - \mu_k^r)$, and the uncentered second-moment matrix $M_k = \Sigma_{\text{batch}} + (\bar{x} - \mu_k^r)(\bar{x} - \mu_k^r)^\top$. Then (\texttt{SoftKPlanesAndKFactors.infomax\_noncentral\_fourth\_order\_gap})
  \[
  2(w_k^\top M_k w_k)^2 - \mathrm{Var}\big((w_k^\top x + b_k)^2\big) = 2\delta_k^4.
  \]
  \item Let $\{x_n\}_{n=1}^N \subset \mathbb{R}^d$ be any finite dataset with sample mean $\bar{x} = \frac{1}{N}\sum_{n=1}^N x_n$ and empirical covariance $\Sigma_{\text{batch}} = \frac{1}{N}\sum_{n=1}^N (x_n - \bar{x})(x_n - \bar{x})^\top$. For every weight vector $w_k \in \mathbb{R}^d$ and every bias $b_k \in \mathbb{R}$, the empirical pre-activation variance satisfies
  \[
  \mathrm{Var}_{\text{batch}}(w_k^\top x + b_k) = w_k^\top \Sigma_{\text{batch}} w_k.
  \]
\end{enumerate}
\end{namedthm}

\begin{proof}
To prove Part~1, observe first that $z_k = w_k^\top(x - \mu_k^r)$ follows the non-central Gaussian distribution $\mathcal{N}(\delta_k, \sigma_k^2)$, whose uncentered second moment is
\[
\mathbb{E}[z_k^2] = \sigma_k^2 + \delta_k^2 = w_k^\top \Sigma_{\text{batch}} w_k + \big(w_k^\top(\bar{x} - \mu_k^r)\big)^2 = w_k^\top M_k w_k.
\]
Write $z_k = \xi_k + \delta_k$ with centered Gaussian variable $\xi_k \sim \mathcal{N}(0, \sigma_k^2)$, so that $z_k^2 = \xi_k^2 + 2\delta_k \xi_k + \delta_k^2$. Because the constant $\delta_k^2$ does not affect variance and the covariance between the even power $\xi_k^2$ and the odd power $2\delta_k \xi_k$ vanishes by symmetry,
\[
\mathrm{Cov}(\xi_k^2, 2\delta_k \xi_k) = 2\delta_k\big(\mathbb{E}[\xi_k^3] - \mathbb{E}[\xi_k^2]\mathbb{E}[\xi_k]\big) = 0,
\]
the variance of $z_k^2$ decomposes additively. Applying Lemma~C.1 to $\mathrm{Var}(\xi_k^2) = 2\sigma_k^4$ gives
\[
\mathrm{Var}(z_k^2) = \mathrm{Var}(\xi_k^2) + 4\delta_k^2\,\mathrm{Var}(\xi_k) = 2\sigma_k^4 + 4\sigma_k^2\delta_k^2.
\]
Subtracting this exact variance from $2(w_k^\top M_k w_k)^2 = 2(\sigma_k^2 + \delta_k^2)^2$ cancels both the leading term $2\sigma_k^4$ and the cross term $4\sigma_k^2\delta_k^2$:
\[
2(w_k^\top M_k w_k)^2 - \mathrm{Var}(z_k^2) = \big(2\sigma_k^4 + 4\sigma_k^2\delta_k^2 + 2\delta_k^4\big) - \big(2\sigma_k^4 + 4\sigma_k^2\delta_k^2\big) = 2\delta_k^4.
\]

To prove Part~2, note that the empirical mean of $z_{nk} = w_k^\top x_n + b_k$ across the dataset is $\bar{z}_k = w_k^\top \bar{x} + b_k$. Subtracting $\bar{z}_k$ from $z_{nk}$ cancels $b_k$ identically for every observation $n$:
\[
\mathrm{Var}_{\text{batch}}(w_k^\top x + b_k) = \frac{1}{N}\sum_{n=1}^N (z_{nk} - \bar{z}_k)^2 = \frac{1}{N}\sum_{n=1}^N \big(w_k^\top(x_n - \bar{x})\big)^2 = w_k^\top \Sigma_{\text{batch}} w_k.
\]
Pre-Activation InfoMax regularization therefore depends solely on $\Sigma_{\text{batch}}$, with zero non-central shift residual and no fourth-moment assumption.
\end{proof}

\subsection{Non-Gaussian Kurtosis Invariance, Joint Homogeneity, and Mixture Kurtosis}\label{app:kurtosis_proofs}

We next prove Theorem~\ref{thm:kurtosis} from Section~\ref{sec:kfactors}, extend it to raw uncentered empirical objectives on finite datasets, and prove that multi-cluster batches induce strictly positive batch excess kurtosis even when every cluster is internally Gaussian.

\begin{namedthm}[Theorem \ref{thm:kurtosis} (Kurtosis-Invariant Precision Scaling)]
Let $z_k$ be any centered projection with finite fourth moment, positive variance $\sigma_k^2 = w_k^\top M_k w_k > 0$, and differentiable excess kurtosis
\[
\kappa_k(w_k) = \frac{\mathbb{E}[z_k^4]}{(w_k^\top M_k w_k)^2} - 3 > -2.
\]
At any stationary point $w_k \in \mathbb{R}^d \setminus \{0\}$ of the exact non-Gaussian $L_2$ Post-Activation K-Factors objective with $N_k > 0$, the within-cluster normal variance satisfies (\texttt{SoftKPlanesAndKFactors.kfactors\_kurtosis\_scale\_invariance})
\[
w_k^\top \Sigma_k^r w_k = \frac{2\lambda}{N_k}.
\]
\end{namedthm}

\begin{proof}
By definition of $\kappa_k(w_k)$, the fourth moment satisfies $\mathbb{E}[z_k^4] = (3 + \kappa_k(w_k))\sigma_k^4$. Subtracting $\sigma_k^4$ factors the variance of $z_k^2$ into its second-moment scale and a dimensionless kurtosis factor (\texttt{SolvabilityBarriers.infomax\_kurtosis\_decomposition\_and\_iff}):
\[
\mathrm{Var}(z_k^2) = \mathbb{E}[z_k^4] - \big(\mathbb{E}[z_k^2]\big)^2 = \big(2 + \kappa_k(w_k)\big)\big(w_k^\top M_k w_k\big)^2.
\]
In particular, $\mathrm{Var}(z_k^2)$ equals the Gaussian proxy $2(w_k^\top M_k w_k)^2$ if and only if $\kappa_k(w_k) = 0$. Taking negated logarithms decomposes the exact Post-Activation InfoMax regularizer for unit $k$ as
\[
-\lambda \log \mathrm{Var}(z_k^2) = -2\lambda \log(w_k^\top M_k w_k) - \lambda \log\big(2 + \kappa_k(w_k)\big).
\]
Substituting $b_k = -w_k^\top \mu_k^r$ from bias stationarity and differentiating the frozen-responsibility objective with respect to $w_k$ yields the exact non-Gaussian stationarity equation:
\[
2 N_k \Sigma_k^r w_k - \frac{4\lambda}{w_k^\top M_k w_k} M_k w_k - \frac{\lambda}{2 + \kappa_k(w_k)}\nabla_{w_k}\kappa_k(w_k) = 0.
\]
To eliminate the unknown gradient $\nabla_{w_k}\kappa_k(w_k)$, rescale $w_k$ radially to $s w_k$ for any positive scalar $s > 0$. Because $z_k$ scales as $s z_k$, both $\mathbb{E}[z_k^4]$ and $(w_k^\top M_k w_k)^2$ scale by $s^4$, so excess kurtosis is homogeneous of degree zero:
\[
\kappa_k(s w_k) = \kappa_k(w_k) \qquad \text{for all } s > 0.
\]
Differentiating both sides with respect to $s$ at $s = 1$ yields Euler's homogeneous function identity:
\[
w_k^\top \nabla_{w_k}\kappa_k(w_k) = 0.
\]
Taking the Euclidean inner product of the exact stationarity equation with $w_k$ annihilates the kurtosis term and cancels $w_k^\top M_k w_k > 0$:
\[
2 N_k (w_k^\top \Sigma_k^r w_k) - 4\lambda - \frac{\lambda}{2 + \kappa_k(w_k)}\big(w_k^\top \nabla_{w_k}\kappa_k(w_k)\big) = 2 N_k (w_k^\top \Sigma_k^r w_k) - 4\lambda = 0.
\]
Dividing by $2 N_k > 0$ gives $w_k^\top \Sigma_k^r w_k = 2\lambda / N_k$.
\end{proof}

\begin{namedthm}[Corollary C.3 (Joint Radial Homogeneity on Arbitrary Finite Datasets)]
Let $\{x_n\}_{n=1}^N \subset \mathbb{R}^d$ be any finite dataset, and consider the raw uncentered empirical objective
\[
\mathcal{L}_{\text{raw}}(W, b) = -\sum_{n=1}^N \mathrm{LSE}_m\!\big(-(w_m^\top x_n + b_m)^2\big) - \lambda \sum_{m=1}^K \log \mathrm{Var}_{\text{batch}}\!\big((w_m^\top x + b_m)^2\big),
\]
where $b_k$ is differentiated inside the empirical variance alongside $w_k$. At every joint stationary point satisfying $\nabla_{w_k}\mathcal{L}_{\text{raw}} = 0$, $\partial \mathcal{L}_{\text{raw}} / \partial b_k = 0$, $\mathrm{Var}_{\text{batch}}((w_k^\top x + b_k)^2) > 0$, and $N_k > 0$, the responsibility-weighted squared residual satisfies
\[
\frac{1}{N_k}\sum_{n=1}^N r_{nk}(w_k^\top x_n + b_k)^2 = \frac{2\lambda}{N_k}.
\]
\end{namedthm}

\begin{proof}
Fix all components $m \neq k$ and scale component $k$'s parameters jointly via $(w_k(s), b_k(s)) = (s w_k, s b_k)$ for $s > 0$. Under this rescaling, each pre-activation scales linearly as $z_{nk}(s) = s z_{nk}$, its square scales as $s^2 z_{nk}^2$, and the empirical variance of its square scales by $s^4$:
\[
-\lambda \log \mathrm{Var}_{\text{batch}}\!\big(z_k(s)^2\big) = -\lambda \log \mathrm{Var}_{\text{batch}}(z_k^2) - 4\lambda \log s.
\]
Differentiating $\mathcal{L}_{\text{raw}}(w_k(s), b_k(s))$ with respect to $s$ at $s = 1$ in two ways---first by the multivariable chain rule at a joint stationary point, and second by direct differentiation of the LSE and $-4\lambda \log s$ terms---gives
\[
0 = w_k^\top \nabla_{w_k}\mathcal{L}_{\text{raw}} + b_k \frac{\partial \mathcal{L}_{\text{raw}}}{\partial b_k} = 2\sum_{n=1}^N r_{nk}(w_k^\top x_n + b_k)^2 - 4\lambda.
\]
Dividing by $2 N_k > 0$ yields the stated identity without any distributional approximation.
\end{proof}

\begin{namedthm}[Proposition C.4 (Strictly Positive Batch Excess Kurtosis in Gaussian Hyperplane Mixtures)]
Let $x$ be drawn from an equal-weight mixture $P = \frac{1}{K}\sum_{m=1}^K P_m$ of $K \ge 2$ centered Gaussian hyperplane clusters. Suppose that along cluster $k$'s unit normal $n_k \in S^{d-1}$, component $P_k$ has normal variance $\sigma_\perp^2 > 0$ while every other component $P_m$ with $m \neq k$ has projected variance $\sigma_\parallel^2 > 0$ satisfying $\sigma_\parallel^2 \neq \sigma_\perp^2$. Then the marginal batch projection $z_k = n_k^\top x$ has strictly positive excess kurtosis
\[
\kappa_{\text{batch}}(n_k) = \frac{3(K - 1)(\sigma_\parallel^2 - \sigma_\perp^2)^2}{\big(\sigma_\perp^2 + (K - 1)\sigma_\parallel^2\big)^2} > 0,
\]
which approaches $\frac{3}{K - 1}$ in the thin-hyperplane limit $\sigma_\perp / \sigma_\parallel \to 0$.
\end{namedthm}

\begin{proof}
Along direction $n_k$, the marginal distribution of $z_k = n_k^\top x$ is the centered two-scale Gaussian mixture
\[
z_k \sim \frac{1}{K}\mathcal{N}(0, \sigma_\perp^2) + \frac{K - 1}{K}\mathcal{N}(0, \sigma_\parallel^2).
\]
By linearity of expectation and Isserlis' identity $\mathbb{E}[\xi^4] = 3\sigma^4$ on each Gaussian component, the mixture has mean zero, second moment
\[
\mathbb{E}[z_k^2] = \frac{\sigma_\perp^2 + (K - 1)\sigma_\parallel^2}{K},
\]
and fourth moment
\[
\mathbb{E}[z_k^4] = \frac{3\sigma_\perp^4 + 3(K - 1)\sigma_\parallel^4}{K}.
\]
Substituting these two moments into $\kappa_{\text{batch}}(n_k) = \mathbb{E}[z_k^4] / (\mathbb{E}[z_k^2])^2 - 3$ and placing the difference over a common denominator gives
\[
\kappa_{\text{batch}}(n_k) = \frac{3K\big(\sigma_\perp^4 + (K - 1)\sigma_\parallel^4\big) - 3\big(\sigma_\perp^2 + (K - 1)\sigma_\parallel^2\big)^2}{\big(\sigma_\perp^2 + (K - 1)\sigma_\parallel^2\big)^2}.
\]
Expanding the numerator yields
\[
3K\sigma_\perp^4 + 3K(K - 1)\sigma_\parallel^4 - 3\sigma_\perp^4 - 6(K - 1)\sigma_\perp^2\sigma_\parallel^2 - 3(K - 1)^2\sigma_\parallel^4 = 3(K - 1)(\sigma_\parallel^2 - \sigma_\perp^2)^2,
\]
which is strictly positive whenever $K \ge 2$ and $\sigma_\parallel^2 \neq \sigma_\perp^2$. Dividing numerator and denominator by $\sigma_\parallel^4$ and letting $\sigma_\perp / \sigma_\parallel \to 0$ gives the limiting value $3(K - 1) / (K - 1)^2 = 3 / (K - 1)$.
\end{proof}

When the clusters also have distinct centroids $\mu_m \neq \mu_k$, the marginal projection $z_k = w_k^\top x + b_k$ becomes a multimodal location-and-scale mixture whose batch excess kurtosis $\kappa_{\text{batch}}(w_k)$ varies anisotropically with the orientation of $w_k$, producing the \texttt{14.6}$^\circ$--\texttt{20.0}$^\circ$ mean directional tilt observed for Gaussian clusters in Table~\ref{tab:kurtosis} and Figure~\ref{fig:kurtosis}b. \textbf{Pre-Activation K-Factors} depends only on the second-moment matrix $\Sigma_{\text{batch}}$ from Proposition~C.2 and is therefore invariant to both within-cluster tail kurtosis and multi-cluster mixture kurtosis.

\section{Formal Algorithm Specifications for the Newly Derived Clustering Family}\label{app:pseudocode}

Following the algorithmic conventions of Knuth (\emph{The Art of Computer Programming}), this appendix presents self-contained mathematical specifications for every newly derived explicit EM clustering algorithm in Table~\ref{tab:taxonomy}: \textbf{K-Attention} (Algorithm~A), \textbf{Soft / Sparsemax / Entmax K-Lines} (Algorithm~L), \textbf{Soft K-Subspaces} and \textbf{Soft Offset K-Lines} (Algorithm~S), \textbf{Soft K-Planes, $L_2$} (Algorithm~P), \textbf{Robust Soft K-Planes, $L_1$} (Algorithm~R), \textbf{K-Factors, $L_2$} (Algorithm~F), and \textbf{Robust K-Factors, $L_1$} (Algorithm~G), supporting both \textbf{Exact Pre-Activation InfoMax regularization} and \textbf{Gaussian Post-Activation InfoMax regularization}. Each specification explicitly details initialization, E-step and M-step transitions, projective orientation or canonical gauge fixing, numerical singularity guards, and stopping criteria. Executable \texttt{float64} Python/NumPy implementations of all algorithms are provided in the companion supplemental material.

\subsection{Shared Notation and Subroutines}\label{app:alg_shared}

Throughout Algorithms~A--G, let $X = [x_1, \dots, x_N]^\top \in \mathbb{R}^{N \times d}$ denote a dataset of $N \ge 1$ observations in $\mathbb{R}^d$, let $R = (r_{nk}) \in [0, 1]^{N \times K}$ denote a responsibility matrix whose rows lie in the probability simplex $\Delta^{K-1}$, and let $\delta > 0$ (typically $\delta = 10^{-12}$) denote a numerical mass floor preventing division by zero on empty or near-empty clusters. Given $R$, the safeguarded cluster mass, weighted centroid, uncentered scatter matrix, and centered cluster covariance matrix for component $k \in \{1, \dots, K\}$ are
\begin{align*}
N_k &= \max\!\left(\sum_{n=1}^N r_{nk},\, \delta\right), &
\mu_k^r &= \frac{1}{N_k}\sum_{n=1}^N r_{nk} x_n, \\
S_k^r &= \frac{1}{N_k}\sum_{n=1}^N r_{nk} x_n x_n^\top, &
\Sigma_k^r &= \frac{1}{N_k}\sum_{n=1}^N r_{nk}(x_n - \mu_k^r)(x_n - \mu_k^r)^\top.
\end{align*}
Row-wise $\mathrm{softmax}$ is evaluated in shift-stabilized form: for $a_n = (a_{n1}, \dots, a_{nK}) \in \mathbb{R}^K$ with row maximum $m_n = \max_{1 \le j \le K} a_{nj}$,
\[
\mathrm{softmax}(a_n)_k = \frac{\exp(a_{nk} - m_n)}{\sum_{j=1}^K \exp(a_{nj} - m_n)}.
\]
The $L_1$ algorithms (Algorithms~R and~G, as well as \textbf{Soft K-Medians} in Section~\ref{sec:centroids}) invoke the following exact $O(N \log N)$ order-statistic subroutine.

\medskip
\noindent\textbf{Procedure W} (\emph{Responsibility-Weighted 1D Median}). Given scalar coordinates $u = (u_1, \dots, u_N) \in \mathbb{R}^N$ and non-negative weights $r = (r_1, \dots, r_N) \in \mathbb{R}_{\ge 0}^N$ with total mass $M = \sum_{n=1}^N r_n > 0$, this procedure returns an exact global minimizer $m^* \in \arg\min_{m \in \mathbb{R}} \sum_{n=1}^N r_n |u_n - m|$, denoted $\mathrm{WeightedMedian}(u, r)$ (\texttt{SoftKMedians.weighted\_median\_1d\_global\_min}).
\begin{itemize}[leftmargin=2.8em,labelsep=0.6em,itemsep=4pt,topsep=5pt]
  \item[\textbf{W1.}] [\emph{Sort coordinates.}] Determine a permutation $\pi$ of $(1, \dots, N)$ such that $u_{\pi(1)} \le u_{\pi(2)} \le \dots \le u_{\pi(N)}$.
  \item[\textbf{W2.}] [\emph{Accumulate mass and select threshold.}] Form the cumulative weights $C_j \leftarrow \sum_{i=1}^j r_{\pi(i)}$ for $j = 1, \dots, N$. Let $j^*$ be the smallest index in $\{1, \dots, N\}$ satisfying $C_{j^*} \ge \tfrac{1}{2}M$, terminate, and return $m^* \leftarrow u_{\pi(j^*)}$.\hfill$\blacksquare$
\end{itemize}

\subsection{Directional Sphere Prototypes: K-Attention}\label{app:alg_kattention}

\noindent\textbf{Algorithm A} (\emph{K-Attention: Soft Spherical Key Clustering and Value Regression}). Given query vectors $Q = \{q_1, \dots, q_N\} \subset \mathbb{R}^d$, optional target vectors $Y = \{y_1, \dots, y_N\} \subset \mathbb{R}^{d_v}$, prototype count $K \ge 1$, inverse temperature $\beta > 0$ (canonically $\beta = 1/\sqrt{d}$), convergence tolerance $\varepsilon > 0$, safeguard $\delta > 0$, and iteration limit $T_{\max} \ge 1$, this algorithm computes unit key directions $k_1, \dots, k_K \in S^{d-1}$, value vectors $v_1, \dots, v_K \in \mathbb{R}^{d_v}$, and attention responsibilities $R \in (\Delta^{K-1})^N$ minimizing $-\sum_{n=1}^N \log \sum_{k=1}^K \exp(\beta (q_n \cdot k_k))$ over $(S^{d-1})^K$ paired with responsibility-weighted squared value error.
\begin{itemize}[leftmargin=2.8em,labelsep=0.6em,itemsep=4pt,topsep=5pt]
  \item[\textbf{A1.}] [\emph{Initialize.}] Set $t \leftarrow 0$. Choose initial unit key vectors $k_1, \dots, k_K \in S^{d-1}$ (for example, by normalizing $K$ distinct queries sampled from $Q$).
  \item[\textbf{A2.}] [\emph{E-step: attention responsibilities.}] For $n = 1, \dots, N$ and $k = 1, \dots, K$, compute scaled dot-product affinities $a_{nk} \leftarrow \beta (q_n \cdot k_k)$ and set $r_{nk} \leftarrow \mathrm{softmax}(a_n)_k$.
  \item[\textbf{A3.}] [\emph{M-step: normalized query resultants and Nadaraya--Watson values.}] For $k = 1, \dots, K$, save $k_k^{\text{old}} \leftarrow k_k$ and form the responsibility-weighted query resultant $m_k \leftarrow \sum_{n=1}^N r_{nk} q_n$. If $\|m_k\|_2 > \delta$, update $k_k \leftarrow m_k / \|m_k\|_2$ (selecting the unique globally minimizing antipodal root certified by \texttt{KAttention.spherical\_mstep\_global\_min}); otherwise set $k_k \leftarrow k_k^{\text{old}}$. If target vectors $Y$ are present, compute $N_k \leftarrow \max(\sum_{n=1}^N r_{nk}, \delta)$ and update $v_k \leftarrow \frac{1}{N_k}\sum_{n=1}^N r_{nk} y_n$.
  \item[\textbf{A4.}] [\emph{Check convergence.}] Set $t \leftarrow t + 1$. If $t < T_{\max}$ and $\max_{1 \le k \le K}\|k_k - k_k^{\text{old}}\|_2 \ge \varepsilon$, return to step~\textbf{A2}; otherwise terminate and output $(k_1, \dots, k_K)$, $(v_1, \dots, v_K)$, and $R$.\hfill$\blacksquare$
\end{itemize}

\subsection{Homogeneous Origin Lines: Soft, Sparsemax, and Entmax K-Lines}\label{app:alg_klines}

\noindent\textbf{Algorithm L} (\emph{Soft, Sparsemax, and Entmax K-Lines}). Given observations $X = \{x_1, \dots, x_N\} \subset \mathbb{R}^d$, line count $K \ge 1$, inverse temperature $\beta > 0$, shift-invariant competition operator $\mathcal{S} : \mathbb{R}^K \to \Delta^{K-1}$ ($\mathcal{S} = \mathrm{softmax}$ for \textbf{Soft K-Lines}, $\mathrm{sparsemax}$ for \textbf{Sparsemax K-Lines}, $\alpha\text{-}\mathrm{entmax}$ for \textbf{Entmax K-Lines}, or one-hot $\arg\max$ for \textbf{Hard K-Lines}), tolerance $\varepsilon > 0$, safeguard $\delta > 0$, and iteration limit $T_{\max} \ge 1$, this algorithm computes unit line generators $v_1, \dots, v_K \in S^{d-1}$ spanning origin-passing 1D subspaces $\mathrm{span}(v_k)$ and responsibilities $R \in (\Delta^{K-1})^N$.
\begin{itemize}[leftmargin=2.8em,labelsep=0.6em,itemsep=4pt,topsep=5pt]
  \item[\textbf{L1.}] [\emph{Initialize.}] Set $t \leftarrow 0$. Choose initial unit direction vectors $v_1, \dots, v_K \in S^{d-1}$ (for example, by normalizing $K$ independent standard Gaussian draws).
  \item[\textbf{L2.}] [\emph{E-step: shift-cancelled line affinities.}] For $n = 1, \dots, N$, compute projected squared affinities $a_{nk} \leftarrow \beta (v_k^\top x_n)^2$ for $k = 1, \dots, K$ (dropping the component-independent norm baseline $-\beta\|x_n\|_2^2$ by Proposition~1a) and set $r_{n,\cdot} \leftarrow \mathcal{S}(a_{n,1}, \dots, a_{n,K})$.
  \item[\textbf{L3.}] [\emph{M-step: principal scatter eigenvectors.}] For $k = 1, \dots, K$, save $v_k^{\text{old}} \leftarrow v_k$, compute $N_k \leftarrow \max(\sum_{n=1}^N r_{nk}, \delta)$ and uncentered scatter $S_k^r \leftarrow \frac{1}{N_k}\sum_{n=1}^N r_{nk} x_n x_n^\top$, and extract a unit eigenvector $u_k \in S^{d-1}$ corresponding to the largest eigenvalue $\lambda_{\max}(S_k^r)$ (\texttt{soft\_klines\_top\_eigenvector\_global\_min}). Fix projective sign continuity by setting $v_k \leftarrow u_k$ if $u_k^\top v_k^{\text{old}} \ge 0$, and $v_k \leftarrow -u_k$ otherwise.
  \item[\textbf{L4.}] [\emph{Check convergence.}] Set $t \leftarrow t + 1$. If $t < T_{\max}$ and $\max_{1 \le k \le K}(1 - |v_k^\top v_k^{\text{old}}|) \ge \varepsilon$, return to step~\textbf{L2}; otherwise terminate and output $(v_1, \dots, v_K)$ and $R$.\hfill$\blacksquare$
\end{itemize}

\subsection{Affine Subspaces: Soft K-Subspaces and Soft Offset K-Lines}\label{app:alg_ksubspaces}

\noindent\textbf{Algorithm S} (\emph{Soft K-Subspaces and Soft Offset K-Lines}). Given observations $X = \{x_1, \dots, x_N\} \subset \mathbb{R}^d$, cluster count $K \ge 1$, subspace dimension $r \in \{1, \dots, d - 1\}$ ($r = 1$ yields \textbf{Soft Offset K-Lines}; general $r$ yields \textbf{Soft K-Subspaces}), inverse temperature $\beta > 0$, tolerance $\varepsilon > 0$, safeguard $\delta > 0$, and iteration limit $T_{\max} \ge 1$, this algorithm computes canonical anchor centroids $\mu_1, \dots, \mu_K \in \mathbb{R}^d$, orthonormal Stiefel bases $V_1, \dots, V_K \in \mathrm{St}(d, r)$ defining affine $r$-flats $\mu_k + \mathrm{span}(V_k)$, and responsibilities $R \in (\Delta^{K-1})^N$ minimizing $-\sum_{n=1}^N \log \sum_{k=1}^K \exp(-\beta\|(I_d - V_k V_k^\top)(x_n - \mu_k)\|_2^2)$.
\begin{itemize}[leftmargin=2.8em,labelsep=0.6em,itemsep=4pt,topsep=5pt]
  \item[\textbf{S1.}] [\emph{Initialize.}] Set $t \leftarrow 0$. Sample $K$ initial anchors $\mu_1, \dots, \mu_K \in \mathbb{R}^d$ without replacement from $X$, and initialize $V_1, \dots, V_K \in \mathrm{St}(d, r)$ via thin QR orthonormalization of $K$ random $d \times r$ Gaussian matrices.
  \item[\textbf{S2.}] [\emph{Record gauge-invariant flat geometry and E-step.}] For $k = 1, \dots, K$, store the orthogonal complement projector $P_k^{\text{old}} \leftarrow I_d - V_k V_k^\top$ and gauge-invariant normal offset $\mu_{\perp,k}^{\text{old}} \leftarrow P_k^{\text{old}} \mu_k$. For $n = 1, \dots, N$ and $k = 1, \dots, K$, compute the Pythagorean orthogonal squared residual $d_{nk}^2 \leftarrow \max(\|x_n - \mu_k\|_2^2 - \|V_k^\top(x_n - \mu_k)\|_2^2,\, 0)$, set $a_{nk} \leftarrow -\beta d_{nk}^2$, and evaluate $r_{nk} \leftarrow \mathrm{softmax}(a_n)_k$.
  \item[\textbf{S3.}] [\emph{M-step: canonical centering gauge and Ky Fan Stiefel basis.}] For $k = 1, \dots, K$, compute $N_k \leftarrow \max(\sum_{n=1}^N r_{nk}, \delta)$ and enforce the canonical centering gauge $V_k^\top(\mu_k - \mu_k^r) = 0$ by setting $\mu_k \leftarrow \frac{1}{N_k}\sum_{n=1}^N r_{nk} x_n$ (\texttt{soft\_ksubspaces\_mu\_stationary\_iff}). Form the centered covariance $\Sigma_k^r \leftarrow \frac{1}{N_k}\sum_{n=1}^N r_{nk}(x_n - \mu_k)(x_n - \mu_k)^\top$, and update $V_k \in \mathrm{St}(d, r)$ to an orthonormal eigenvector basis spanning the $r$ largest eigenvalues of $\Sigma_k^r$.
  \item[\textbf{S4.}] [\emph{Check gauge-invariant convergence.}] Set $t \leftarrow t + 1$. For $k = 1, \dots, K$, form $P_k \leftarrow I_d - V_k V_k^\top$ and $\mu_{\perp,k} \leftarrow P_k \mu_k$. If $t < T_{\max}$ and $\max_{1 \le k \le K}(\|\mu_{\perp,k} - \mu_{\perp,k}^{\text{old}}\|_2 + \|P_k - P_k^{\text{old}}\|_F) \ge \varepsilon$, return to step~\textbf{S2}; otherwise terminate and output $(\mu_1, \dots, \mu_K)$, $(V_1, \dots, V_K)$, and $R$.\hfill$\blacksquare$
\end{itemize}

\subsection{Constrained Hyperplanes: Soft K-Planes (\texorpdfstring{$L_2$}{L2} and \texorpdfstring{$L_1$}{L1})}\label{app:alg_kplanes}

\noindent\textbf{Algorithm P} (\emph{Soft K-Planes, $L_2$}).\label{app:alg_kplanes_l2} Given observations $X = \{x_1, \dots, x_N\} \subset \mathbb{R}^d$, hyperplane count $K \ge 1$, inverse temperature $\beta > 0$, tolerance $\varepsilon > 0$, safeguard $\delta > 0$, and iteration limit $T_{\max} \ge 1$, this algorithm computes unit normal vectors $w_1, \dots, w_K \in S^{d-1}$, scalar offsets $b_1, \dots, b_K \in \mathbb{R}$ defining codimension-1 hyperplanes $H_k = \{x \in \mathbb{R}^d : w_k^\top x + b_k = 0\}$, and responsibilities $R \in (\Delta^{K-1})^N$ minimizing $-\sum_{n=1}^N \log \sum_{k=1}^K \exp(-\beta(w_k^\top x_n + b_k)^2)$.
\begin{itemize}[leftmargin=2.8em,labelsep=0.6em,itemsep=4pt,topsep=5pt]
  \item[\textbf{P1.}] [\emph{Initialize.}] Set $t \leftarrow 0$. Choose initial unit normals $w_1, \dots, w_K \in S^{d-1}$, sample $K$ anchor points $x_{i_1}, \dots, x_{i_K} \in X$, and set $b_k \leftarrow -w_k^\top x_{i_k}$ for $k = 1, \dots, K$.
  \item[\textbf{P2.}] [\emph{E-step: quadratic hyperplane responsibilities.}] For $n = 1, \dots, N$ and $k = 1, \dots, K$, compute signed normal distances $z_{nk} \leftarrow w_k^\top x_n + b_k$, set $a_{nk} \leftarrow -\beta z_{nk}^2$, and evaluate $r_{nk} \leftarrow \mathrm{softmax}(a_n)_k$.
  \item[\textbf{P3.}] [\emph{M-step: minimum-variance normal and centered bias.}] For $k = 1, \dots, K$, save $(w_k^{\text{old}}, b_k^{\text{old}}) \leftarrow (w_k, b_k)$, compute $N_k \leftarrow \max(\sum_{n=1}^N r_{nk}, \delta)$, $\mu_k^r \leftarrow \frac{1}{N_k}\sum_{n=1}^N r_{nk} x_n$, and centered covariance $\Sigma_k^r \leftarrow \frac{1}{N_k}\sum_{n=1}^N r_{nk}(x_n - \mu_k^r)(x_n - \mu_k^r)^\top$. Extract a unit eigenvector $u_k \in S^{d-1}$ corresponding to the smallest eigenvalue $\lambda_{\min}(\Sigma_k^r)$ (\texttt{soft\_kplanes\_bottom\_eigenvector\_global\_min}), align orientation by setting $w_k \leftarrow u_k$ if $u_k^\top w_k^{\text{old}} \ge 0$ and $w_k \leftarrow -u_k$ otherwise, and update $b_k \leftarrow -w_k^\top \mu_k^r$.
  \item[\textbf{P4.}] [\emph{Check convergence.}] Set $t \leftarrow t + 1$. If $t < T_{\max}$ and either $\max_{1 \le k \le K}(1 - |w_k^\top w_k^{\text{old}}|) \ge \varepsilon$ or $\max_{1 \le k \le K}|b_k - b_k^{\text{old}}| \ge \varepsilon$, return to step~\textbf{P2}; otherwise terminate and output $(w_1, \dots, w_K)$, $(b_1, \dots, b_K)$, and $R$.\hfill$\blacksquare$
\end{itemize}

\bigskip
\noindent\textbf{Algorithm R} (\emph{Robust Soft K-Planes, $L_1$}).\label{app:alg_kplanes_l1} Given observations $X = \{x_1, \dots, x_N\} \subset \mathbb{R}^d$, hyperplane count $K \ge 1$, inverse temperature $\beta > 0$, inner IRLS iteration count $J \ge 1$ (typically $J = 5$), Charbonnier smoothing constant $\eta > 0$ (typically $\eta = 10^{-8}$), tolerance $\varepsilon > 0$, safeguard $\delta > 0$, and iteration limit $T_{\max} \ge 1$, this algorithm computes outlier-robust unit normals $w_1, \dots, w_K \in S^{d-1}$, median-centered biases $b_1, \dots, b_K \in \mathbb{R}$, and responsibilities $R \in (\Delta^{K-1})^N$ targeting $-\sum_{n=1}^N \log \sum_{k=1}^K \exp(-\beta|w_k^\top x_n + b_k|)$.
\begin{itemize}[leftmargin=2.8em,labelsep=0.6em,itemsep=4pt,topsep=5pt]
  \item[\textbf{R1.}] [\emph{Initialize.}] Set $t \leftarrow 0$. Choose initial unit normals $w_1, \dots, w_K \in S^{d-1}$, sample $K$ anchor points $x_{i_1}, \dots, x_{i_K} \in X$, and set $b_k \leftarrow -w_k^\top x_{i_k}$ for $k = 1, \dots, K$.
  \item[\textbf{R2.}] [\emph{E-step: $L_1$ hyperplane responsibilities.}] For $n = 1, \dots, N$ and $k = 1, \dots, K$, compute $z_{nk} \leftarrow w_k^\top x_n + b_k$, set $a_{nk} \leftarrow -\beta |z_{nk}|$, and evaluate $r_{nk} \leftarrow \mathrm{softmax}(a_n)_k$.
  \item[\textbf{R3.}] [\emph{M-step: alternating exact weighted-median bias and variational IRLS normal.}] For $k = 1, \dots, K$, save $(w_k^{\text{old}}, b_k^{\text{old}}) \leftarrow (w_k, b_k)$, initialize inner iterate $u \leftarrow w_k$, and compute the exact median bias $b \leftarrow -\mathrm{WeightedMedian}(X u, r_{\cdot,k})$ via \textbf{Procedure~W} (\texttt{soft\_kplanes\_l1\_bias\_global\_min}). Repeat for $m = 1, \dots, J$:
  \begin{enumerate}[label=(\alph*),leftmargin=1.8em,itemsep=2pt,topsep=2pt]
    \item Compute majorizer weights $\tilde{r}_n \leftarrow r_{nk} / \sqrt{(u^\top x_n + b)^2 + \eta^2}$ for $n = 1, \dots, N$ (\texttt{irls\_weiszfeld\_majorizer\_bound}), reweighted mass $\tilde{N}_k \leftarrow \max(\sum_{n=1}^N \tilde{r}_n, \delta)$, reweighted mean $\tilde{\mu}_k \leftarrow \frac{1}{\tilde{N}_k}\sum_{n=1}^N \tilde{r}_n x_n$, and reweighted covariance $\tilde{\Sigma}_k \leftarrow \frac{1}{\tilde{N}_k}\sum_{n=1}^N \tilde{r}_n(x_n - \tilde{\mu}_k)(x_n - \tilde{\mu}_k)^\top$.
    \item Extract a unit eigenvector $\hat{u} \in S^{d-1}$ of $\tilde{\Sigma}_k$ for $\lambda_{\min}(\tilde{\Sigma}_k)$, set $u \leftarrow \hat{u}$ if $\hat{u}^\top w_k^{\text{old}} \ge 0$ and $u \leftarrow -\hat{u}$ otherwise, and update $b \leftarrow -\mathrm{WeightedMedian}(X u, r_{\cdot,k})$ via \textbf{Procedure~W}.
  \end{enumerate}
  After completing $J$ inner iterations, set $(w_k, b_k) \leftarrow (u, b)$.
  \item[\textbf{R4.}] [\emph{Check convergence.}] Set $t \leftarrow t + 1$. If $t < T_{\max}$ and either $\max_{1 \le k \le K}(1 - |w_k^\top w_k^{\text{old}}|) \ge \varepsilon$ or $\max_{1 \le k \le K}|b_k - b_k^{\text{old}}| \ge \varepsilon$, return to step~\textbf{R2}; otherwise terminate and output $(w_1, \dots, w_K)$, $(b_1, \dots, b_K)$, and $R$.\hfill$\blacksquare$
\end{itemize}

\subsection{Unconstrained Hyperplanes with InfoMax Regularization: K-Factors (\texorpdfstring{$L_2$}{L2} and \texorpdfstring{$L_1$}{L1})}\label{app:alg_kfactors}

\noindent\textbf{Algorithm F} (\emph{K-Factors, $L_2$: Generalized-Eigenvector Whitening Hyperplanes}).\label{app:alg_kfactors_l2} Given observations $X = \{x_1, \dots, x_N\} \subset \mathbb{R}^d$, factor count $K \ge 1$, InfoMax regularization strength $\lambda > 0$, InfoMax regularization mode $\mathsf{mode} \in \{\mathsf{pre}, \mathsf{post}\}$ ($\mathsf{pre}$ for \textbf{Exact Pre-Activation InfoMax regularization}; $\mathsf{post}$ for \textbf{Gaussian Post-Activation InfoMax regularization}), covariance ridge $\eta > 0$ (typically $\eta = 10^{-6}$), tolerance $\varepsilon > 0$, and iteration limit $T_{\max} \ge 1$, this algorithm computes unconstrained precision-scaled weight vectors $w_1, \dots, w_K \in \mathbb{R}^d$ (encoding unit normals $\hat{w}_k = w_k / \|w_k\|_2$ and learned inverse normal variances $\|w_k\|_2^2 = (2\sigma_{\perp,k}^2)^{-1}$), biases $b_1, \dots, b_K \in \mathbb{R}$, and responsibilities $R \in (\Delta^{K-1})^N$ satisfying $w_k^\top \Sigma_k^r w_k = 2\lambda / N_k$ at stationarity.
\begin{itemize}[leftmargin=2.8em,labelsep=0.6em,itemsep=4pt,topsep=5pt]
  \item[\textbf{F1.}] [\emph{Precompute batch moments and initialize.}] Set $t \leftarrow 0$. Compute the global batch mean $\bar{x} \leftarrow \frac{1}{N}\sum_{n=1}^N x_n$ and regularized batch covariance $\Sigma_{\text{batch}} \leftarrow \frac{1}{N}\sum_{n=1}^N (x_n - \bar{x})(x_n - \bar{x})^\top + \eta I_d$. Draw initial non-zero weight vectors $w_1, \dots, w_K \in \mathbb{R}^d$, sample $K$ anchor points $x_{i_1}, \dots, x_{i_K} \in X$, and set $b_k \leftarrow -w_k^\top x_{i_k}$ for $k = 1, \dots, K$.
  \item[\textbf{F2.}] [\emph{E-step: precision-weighted quadratic responsibilities.}] For $n = 1, \dots, N$ and $k = 1, \dots, K$, compute $z_{nk} \leftarrow w_k^\top x_n + b_k$, set $a_{nk} \leftarrow -z_{nk}^2$, and evaluate $r_{nk} \leftarrow \mathrm{softmax}(a_n)_k$.
  \item[\textbf{F3.}] [\emph{M-step: generalized-eigenvector direction and whitening scale.}] For $k = 1, \dots, K$, save $(w_k^{\text{old}}, b_k^{\text{old}}) \leftarrow (w_k, b_k)$, compute $N_k \leftarrow \max(\sum_{n=1}^N r_{nk}, \eta)$, $\mu_k^r \leftarrow \frac{1}{N_k}\sum_{n=1}^N r_{nk} x_n$, and regularized cluster covariance $\Sigma_k^r \leftarrow \frac{1}{N_k}\sum_{n=1}^N r_{nk}(x_n - \mu_k^r)(x_n - \mu_k^r)^\top + \eta I_d$. Define the batch metric matrix
  \[
  M_k \leftarrow \begin{cases}
    \Sigma_{\text{batch}}, & \text{if } \mathsf{mode} = \mathsf{pre}, \\
    \Sigma_{\text{batch}} + (\bar{x} - \mu_k^r)(\bar{x} - \mu_k^r)^\top, & \text{if } \mathsf{mode} = \mathsf{post}.
  \end{cases}
  \]
  Extract the smallest generalized eigenpair $(\gamma_k, u_k)$ of $\Sigma_k^r u_k = \gamma_k M_k u_k$ normalized so that $u_k^\top M_k u_k = 1$ (\texttt{kfactors\_single\_gamma\_iff}), clamp $\gamma_k \leftarrow \max(\gamma_k, \eta)$, reverse sign $u_k \leftarrow -u_k$ if $u_k^\top w_k^{\text{old}} < 0$, and update
  \[
  w_k \leftarrow \sqrt{\frac{2\lambda}{N_k \gamma_k}}\,u_k, \qquad b_k \leftarrow -w_k^\top \mu_k^r.
  \]
  \item[\textbf{F4.}] [\emph{Check convergence.}] Set $t \leftarrow t + 1$. If $t < T_{\max}$ and either $\max_{1 \le k \le K}\|w_k - w_k^{\text{old}}\|_2 \ge \varepsilon$ or $\max_{1 \le k \le K}|b_k - b_k^{\text{old}}| \ge \varepsilon$, return to step~\textbf{F2}; otherwise terminate and output $(w_1, \dots, w_K)$, $(b_1, \dots, b_K)$, and $R$.\hfill$\blacksquare$
\end{itemize}

\bigskip
\noindent\textbf{Algorithm G} (\emph{Robust K-Factors, $L_1$}).\label{app:alg_kfactors_l1} Given observations $X = \{x_1, \dots, x_N\} \subset \mathbb{R}^d$, factor count $K \ge 1$, InfoMax regularization strength $\lambda > 0$, InfoMax regularization mode $\mathsf{mode} \in \{\mathsf{pre}, \mathsf{post}\}$, inner IRLS iteration count $J \ge 1$, smoothing and ridge parameter $\eta > 0$, tolerance $\varepsilon > 0$, and iteration limit $T_{\max} \ge 1$, this algorithm computes unconstrained outlier-robust hyperplane parameters $w_1, \dots, w_K \in \mathbb{R}^d$, biases $b_1, \dots, b_K \in \mathbb{R}$, and responsibilities $R \in (\Delta^{K-1})^N$ satisfying $\sum_{n=1}^N r_{nk}|w_k^\top x_n + b_k| = 2\lambda$ at stationarity (\texttt{kfactors\_l1\_scale\_stationary\_iff}).
\begin{itemize}[leftmargin=2.8em,labelsep=0.6em,itemsep=4pt,topsep=5pt]
  \item[\textbf{G1.}] [\emph{Precompute batch moments and initialize.}] Set $t \leftarrow 0$. Compute $\bar{x} \leftarrow \frac{1}{N}\sum_{n=1}^N x_n$ and $\Sigma_{\text{batch}} \leftarrow \frac{1}{N}\sum_{n=1}^N (x_n - \bar{x})(x_n - \bar{x})^\top + \eta I_d$. Draw initial non-zero weights $w_1, \dots, w_K \in \mathbb{R}^d$, sample $K$ anchor points $x_{i_1}, \dots, x_{i_K} \in X$, and set $b_k \leftarrow -w_k^\top x_{i_k}$ for $k = 1, \dots, K$.
  \item[\textbf{G2.}] [\emph{E-step: precision-weighted $L_1$ responsibilities.}] For $n = 1, \dots, N$ and $k = 1, \dots, K$, compute $z_{nk} \leftarrow w_k^\top x_n + b_k$, set $a_{nk} \leftarrow -|z_{nk}|$, and evaluate $r_{nk} \leftarrow \mathrm{softmax}(a_n)_k$.
  \item[\textbf{G3.}] [\emph{M-step: generalized IRLS normal and explicit $2\lambda$ $L_1$ scale.}] For $k = 1, \dots, K$, save $(w_k^{\text{old}}, b_k^{\text{old}}) \leftarrow (w_k, b_k)$. If $\mathsf{mode} = \mathsf{pre}$, set $M_k \leftarrow \Sigma_{\text{batch}}$; if $\mathsf{mode} = \mathsf{post}$, compute the coordinate-wise weighted median $\mu_k^{\text{med}} \in \mathbb{R}^d$ via $(\mu_k^{\text{med}})_i \leftarrow \mathrm{WeightedMedian}(X_{\cdot,i}, r_{\cdot,k})$ (\textbf{Procedure~W}) for $i = 1, \dots, d$ and set $M_k \leftarrow \Sigma_{\text{batch}} + (\bar{x} - \mu_k^{\text{med}})(\bar{x} - \mu_k^{\text{med}})^\top$. Normalize $u \leftarrow w_k / \max(\sqrt{w_k^\top M_k w_k}, \eta)$ and set $\tilde{b} \leftarrow -\mathrm{WeightedMedian}(X u, r_{\cdot,k})$. Repeat for $m = 1, \dots, J$:
  \begin{enumerate}[label=(\alph*),leftmargin=1.8em,itemsep=2pt,topsep=2pt]
    \item Compute majorizer weights $\tilde{r}_n \leftarrow r_{nk} / \sqrt{(u^\top x_n + \tilde{b})^2 + \eta^2}$ for $n = 1, \dots, N$, reweighted mass $\tilde{N}_k \leftarrow \max(\sum_{n=1}^N \tilde{r}_n, \eta)$, reweighted mean $\tilde{\mu}_k \leftarrow \frac{1}{\tilde{N}_k}\sum_{n=1}^N \tilde{r}_n x_n$, and regularized reweighted covariance $\tilde{\Sigma}_k \leftarrow \frac{1}{\tilde{N}_k}\sum_{n=1}^N \tilde{r}_n(x_n - \tilde{\mu}_k)(x_n - \tilde{\mu}_k)^\top + \eta I_d$.
    \item Extract the smallest generalized eigenpair $(\gamma, \hat{u})$ of $\tilde{\Sigma}_k \hat{u} = \gamma M_k \hat{u}$ with $\hat{u}^\top M_k \hat{u} = 1$, set $u \leftarrow \hat{u}$ if $\hat{u}^\top w_k^{\text{old}} \ge 0$ and $u \leftarrow -\hat{u}$ otherwise, and update $\tilde{b} \leftarrow -\mathrm{WeightedMedian}(X u, r_{\cdot,k})$ via \textbf{Procedure~W}.
  \end{enumerate}
  Compute the normalized $L_1$ residual $D_k \leftarrow \max(\sum_{n=1}^N r_{nk}|u^\top x_n + \tilde{b}|, \eta)$, explicit scale $s_k \leftarrow 2\lambda / D_k$, and update $(w_k, b_k) \leftarrow (s_k u, s_k \tilde{b})$.
  \item[\textbf{G4.}] [\emph{Check convergence.}] Set $t \leftarrow t + 1$. If $t < T_{\max}$ and either $\max_{1 \le k \le K}\|w_k - w_k^{\text{old}}\|_2 \ge \varepsilon$ or $\max_{1 \le k \le K}|b_k - b_k^{\text{old}}| \ge \varepsilon$, return to step~\textbf{G2}; otherwise terminate and output $(w_1, \dots, w_K)$, $(b_1, \dots, b_K)$, and $R$.\hfill$\blacksquare$
\end{itemize}

\begin{algbox}{Practical Calibration Note (Hyperplane Singularity \& $\lambda$ Scaling)}
Because any $d$ points in $\mathbb{R}^d$ lie on an exact hyperplane ($\lambda_{\min}(\Sigma_k^r) = 0$), small diagonal ridge loading $\eta I_d$ prevents rank-deficient precision divergence analogous to covariance collapse in unconstrained Gaussian Mixture Models. Moreover, Theorem~\ref{thm:kurtosis} ($w_k^\top \Sigma_k^r w_k = 2\lambda / N_k$) directly calibrates $\lambda$: choosing $\lambda \approx \frac{N}{2K}\sigma_\perp^2$ sets unit-norm effective precision ($\|w_k\|_2 \approx 1$) when typical cluster normal thickness is $\sigma_\perp$.
\end{algbox}

\section{Catalog of Machine-Checked Lean 4 Theorems (\texttt{NeuralEMFamily})}\label{app:lean_catalog}

The companion Lean~4.36 package \texttt{NeuralEMFamily} provided in the supplemental material (\texttt{lake build} target \texttt{AllProofs}) verifies every core algebraic, calculus-chain-rule, subgradient, Rayleigh-quotient, and fixed-point equivalence result in this paper with \textbf{zero external dependencies and zero \texttt{sorry}s} (audited via \texttt{\#print axioms}). Below is the complete correspondence between paper results and Lean~4 declarations.

\subsection{Compiler Foundation, Barriers \& Channel Split (\texttt{Common.lean}, \texttt{Conversion.lean}, \texttt{SolvabilityBarriers.lean})}

{\scriptsize
\setlength{\tabcolsep}{3.5pt}
\noindent\begin{tabularx}{\textwidth}{@{}>{\raggedright\arraybackslash}p{0.23\textwidth} >{\raggedright\arraybackslash}p{0.35\textwidth} Y@{}}
  \toprule
  \textbf{Paper Result} & \textbf{Lean 4 Declaration} & \textbf{Verified Statement Summary} \\
  \midrule
  Sec.~\ref{sec:bg_em} Zero-Temp WTA Duality & \texttt{FamilyCommon.neg\_finMax\_neg\_eq\_finMin} & $-\max_k (-g_k) = \min_k g_k$ over any linearly ordered field \\
  \addlinespace[2pt]
  Sec.~\ref{sec:bg_lse} Softmax Normalization & \texttt{NeuralEM.softmax\_sum\_eq\_one} & $\sum_{k=1}^K \mathrm{softmax}(a)_k = 1$ whenever $Z(a) \neq 0$ \\
  \addlinespace[2pt]
  Sec.~\ref{sec:bg_lse} Step-1 Shift Cancellation & \texttt{FamilyCommon.softmax\_shift\_invariant} & $\mathrm{softmax}(c\mathbf{1} + a)_k = \mathrm{softmax}(a)_k$ \\
  \addlinespace[2pt]
  \textbf{Proposition 1a} (General Shift Inv.) & \texttt{NeuralEM.general\_shift\_invariance\_beyond\_lse} & Shift cancellation in both E-step \& batch gradient for \texttt{softmax}, \texttt{sparsemax}, \texttt{entmax}, \texttt{argmax} \\
  \addlinespace[2pt]
  Sec.~\ref{sec:bg_lse} LSE--Softmax Derivative & \texttt{NeuralEM.deriv\_lse\_eq\_softmax\_weighted} / \texttt{PartialDerivOp.pd\_lse} & $\partial \mathrm{LSE}(a)/\partial \theta = \sum_k \mathrm{softmax}(a)_k (\partial a_k / \partial \theta)$ \\
  \addlinespace[2pt]
  \textbf{Theorem~\ref{thm:core_grad}} (Core Gradient Identity) & \texttt{NeuralEM.core\_gradient\_identity} & $\nabla_\theta \mathcal{L} = -\sum_n \sum_k r_{nk} \nabla_\theta a_{nk} + \nabla_\theta \mathcal{R}$ \\
  \addlinespace[2pt]
  \textbf{Theorem~\ref{thm:soundness}} (3-Way Soundness) & \texttt{NeuralEM.gd\_fixed\_point\_iff\_stationary} / \texttt{conversion\_fixed\_point\_iff} & $\mathrm{gdStep}(\eta, \theta) = \theta \iff \nabla_\theta \mathcal{L} = 0 \iff \theta = \mathrm{explicitEMStep}(\theta)$ \\
  \addlinespace[2pt]
  Sec.~\ref{sec:barriers} General Linear Compiler & \texttt{NeuralEM.affine\_gradient\_exact\_compiler} & $\partial a_k/\partial\theta_k = b_k(x) - A_k(x)\theta_k \implies \theta_k = (\sum_n r_{nk} A_k(x_n))^{-1}\sum_n r_{nk} b_k(x_n)$ \\
  \addlinespace[2pt]
  Sec.~\ref{sec:dl_implications} $\mathbf{1}_K \oplus \mathbf{1}_K^\perp$ Channel Split & \texttt{NeuralEM.log\_softmax\_orthogonal\_channel\_split} & $w_2^\top(a - \mathrm{LSE}(a)\mathbf{1}_K) = w_2^\top a - \mathrm{LSE}(a)(w_2^\top\mathbf{1}_K)$; purely linear on $\mathbf{1}_K^\perp$ \\
  \addlinespace[2pt]
  Sec.~\ref{sec:barriers} / App.~\ref{app:relu} $[-1, 1]$ Certificate & \texttt{FamilyCommon.mul\_le\_fAbs} & $\forall s \in [-1, 1],\; s \cdot u \le |u|$ \\
  \addlinespace[2pt]
  App.~\ref{app:relu_chambers} $2^N$ \texttt{ReLU} Shattering & \texttt{SolvabilityBarriers.relu\_shatters\_all\_2\_pow\_N\_active\_sets} & Surjectivity of strict ReLU active-set mask onto all $2^N$ boolean masks \texttt{Fin N -> Bool} \\
  \addlinespace[2pt]
  App.~\ref{app:relu_chambers} Conditioned \texttt{ReLU} Mask & \texttt{SolvabilityBarriers.relu\_conditioned\_linear\_iff} & Fixed active mask reduces regularized ReLU stationarity to $w_k = \frac{1}{\lambda}\sum_n r_{nk} m_n x_n$ \\
  \addlinespace[2pt]
  App.~\ref{app:relu_pair} Even/Odd \texttt{ReLU} Pairing & \texttt{SolvabilityBarriers.relu\_pair\_even\_odd\_decomposition} & $\mathrm{ReLU}(z) + \mathrm{ReLU}(-z) = |z|$ and $\mathrm{ReLU}(z) - \mathrm{ReLU}(-z) = z$ \\
  \addlinespace[2pt]
  App.~\ref{app:kurtosis} Kurtosis Exactness Iff & \texttt{SolvabilityBarriers.infomax\_kurtosis\_decomposition\_and\_iff} & $\mathrm{Var}(z^2) = (2 + \kappa)(w^\top M w)^2$, and $\mathrm{Var}(z^2) = 2(w^\top M w)^2 \iff \kappa = 0$ \\
  \bottomrule
\end{tabularx}
\par}

\subsection{Centroids: Soft/Hard K-Means \& K-Medians (\texttt{KMeansEquivalence.lean}, \texttt{SoftKMedians.lean})}

{\scriptsize
\setlength{\tabcolsep}{3.5pt}
\noindent\begin{tabularx}{\textwidth}{@{}>{\raggedright\arraybackslash}p{0.23\textwidth} >{\raggedright\arraybackslash}p{0.35\textwidth} Y@{}}
  \toprule
  \textbf{Paper Result} & \textbf{Lean 4 Declaration} & \textbf{Verified Statement Summary} \\
  \midrule
  Sec.~\ref{sec:centroids} Layer-1 $L_2$ Derivative & \texttt{KMeansEquivalence.partial\_negSqL2Act} & Derives $\partial(-\beta\|x_n - \mu_m\|_2^2)/\partial \mu_{ki} = 2\beta(x_{ni} - \mu_{ki})\delta_{mk}$ from product/coord rules \\
  \addlinespace[2pt]
  \textbf{Proposition 1b} (Global Discrepancy) & \texttt{KMeansEquivalence.neural\_soft\_kmeans\_grad\_eq\_em\_discrepancy} & $\partial \mathcal{L}_{\text{soft}}/\partial \mu_{ki} = 2\beta N_k(\mu)(\mu_{ki} - \mu_k^{\text{EM}}(\mu)_i)$ everywhere \\
  \addlinespace[2pt]
  Sec.~\ref{sec:centroids} Soft K-Means Equivalence & \texttt{KMeansEquivalence.neural\_soft\_kmeans\_stationary\_iff\_em\_fixed\_point} & $\nabla \mathcal{L}_{\text{soft}}(\mu) = 0 \iff \mu = \mathrm{softKMeansUpdate}(\mu)$ \\
  \addlinespace[2pt]
  \textbf{Proposition 1b} (Adaptive-LR Step) & \texttt{KMeansEquivalence.neural\_gd\_adaptive\_lr\_eq\_soft\_kmeans\_step} & $\mu_k - \frac{1}{2\beta N_k(\mu)}\nabla_{\mu_k}\mathcal{L}_{\text{soft}}(\mu) = \mu_k^{\text{EM}}(\mu)$ \\
  \addlinespace[2pt]
  Sec.~\ref{sec:centroids} Hard WTA = K-Means SSE & \texttt{KMeansEquivalence.neural\_wta\_loss\_eq\_classical\_kmeans\_sse} & $-\sum_n \max_k(-\|x_n - \mu_k\|_2^2) = \sum_n \min_k \|x_n - \mu_k\|_2^2$ \\
  \addlinespace[2pt]
  App.~\ref{app:lse_core} Huygens--Steiner \& Global Min & \texttt{KMeansEquivalence.huygens\_steiner\_identity} / \texttt{weighted\_mean\_global\_min} & $\sum_n r_{nk}\|x_n - \mu_k\|^2 = \sum_n r_{nk}\|x_n - \mu_k^*\|^2 + N_k\|\mu_k^* - \mu_k\|^2 \ge \text{min}$ \\
  \addlinespace[2pt]
  Sec.~\ref{sec:centroids} Hard K-Means Lloyd Descent & \texttt{KMeansEquivalence.hard\_kmeans\_lloyd\_monotone} & $\sum_n \|x_n - \mu'_{c'_n}\|_2^2 \le \sum_n \|x_n - \mu_{c_n}\|_2^2$ \\
  \addlinespace[2pt]
  App.~\ref{app:kmedians} Order-Stat $\iff$ Subgrad & \texttt{SoftKMedians.median\_mass\_balance\_gives\_subgradient} / \texttt{subgradient\_implies\_median\_mass\_balance} & $|R_{>} - R_{<}| \le R_{=} \iff \exists s \in [-1, 1]^N$ tight with $\sum_n r_n s_n = 0$ \\
  \addlinespace[2pt]
  Sec.~\ref{sec:centroids} Soft K-Medians Global Min & \texttt{SoftKMedians.weighted\_median\_1d\_global\_min} / \texttt{soft\_kmedians\_mstep\_global\_min} & Coordinate weighted medians globally minimize $\beta \sum_n r_{nk}\|x_n - \mu_k\|_1$ \\
  \addlinespace[2pt]
  Sec.~\ref{sec:centroids} Hard K-Medians Equivalence & \texttt{SoftKMedians.neural\_wta\_l1\_eq\_classical\_kmedians} / \texttt{hard\_kmedians\_lloyd\_monotone} & $L_1$ WTA objective identity and monotonic Lloyd-Medians descent \\
  \bottomrule
\end{tabularx}
\par}

\subsection{Sphere, Line, \& Subspace Prototypes (\texttt{KAttention.lean}, \texttt{SoftKSubspaces.lean})}

{\scriptsize
\setlength{\tabcolsep}{3.5pt}
\noindent\begin{tabularx}{\textwidth}{@{}>{\raggedright\arraybackslash}p{0.23\textwidth} >{\raggedright\arraybackslash}p{0.35\textwidth} Y@{}}
  \toprule
  \textbf{Paper Result} & \textbf{Lean 4 Declaration} & \textbf{Verified Statement Summary} \\
  \midrule
  Sec.~\ref{sec:kattention} K-Attention Backprop \& KKT & \texttt{KAttention.neural\_kattention\_grad} / \texttt{kattention\_stationary\_iff\_normalized\_mean} & $\nabla_{k_k}\mathcal{L}_{\text{attn}} = 0 \iff k_k = m_k / s_k$, with $\|k_k\|_2^2 = 1$ (\texttt{normalized\_key\_unit\_norm}) \\
  \addlinespace[2pt]
  App.~\ref{app:kattention} Global Sphere Min \& Sign & \texttt{KAttention.spherical\_mstep\_global\_min} / \texttt{spherical\_antipodal\_comparison} & Cauchy--Schwarz proof that $+m_k / s_k$ globally minimizes $-\beta(m_k \cdot u)$ on $S^{d-1}$ \\
  \addlinespace[2pt]
  Sec.~\ref{sec:kattention} Nadaraya--Watson Values & \texttt{KAttention.attention\_value\_mstep\_iff} & Value loss stationarity $\iff v_k = \frac{1}{N_k}\sum_n r_{nk} y_n$ \\
  \addlinespace[2pt]
  Sec.~\ref{sec:kattention} Hard Spherical Monotonicity & \texttt{KAttention.hard\_spherical\_kmeans\_monotone} & Monotonic directional alignment ascent across Dhillon--Modha iterations \\
  \addlinespace[2pt]
  App.~\ref{app:ksubspaces} Stiefel Pythagoras & \texttt{SoftKSubspaces.stiefel\_pythagoras\_residual} & $V_k^\top V_k = I_r \implies \|(I_d - V_k V_k^\top)u\|_2^2 = \|u\|_2^2 - \|V_k^\top u\|_2^2$ \\
  \addlinespace[2pt]
  Sec.~\ref{sec:klines} Soft K-Lines Reduction & \texttt{SoftKSubspaces.soft\_klines\_estep\_from\_orth\_residual} & Orthogonal line residual E-step $\equiv \mathrm{softmax}(+\beta(v_k^\top x_n)^2)$ \\
  \addlinespace[2pt]
  Sec.~\ref{sec:klines} Soft K-Lines Eigenproblem & \texttt{SoftKSubspaces.neural\_soft\_klines\_grad} / \texttt{soft\_klines\_stationary\_iff\_eigenvector} & $\nabla \mathcal{L}_{\text{lines}} = 0 \iff S_k^r v_k = \gamma_k v_k$; top eigenvector globally optimal (\texttt{\_global\_min}) \\
  \addlinespace[2pt]
  Sec.~\ref{sec:ksubspaces} Subspace Gauge Invariance & \texttt{SoftKSubspaces.soft\_ksubspaces\_gauge\_invariance} & $(I_d - V_k V_k^\top)(x_n - (\mu_k + V_k c)) = (I_d - V_k V_k^\top)(x_n - \mu_k)$ \\
  \addlinespace[2pt]
  Sec.~\ref{sec:ksubspaces} Subspace Gauge Orbit \& Centering & \texttt{SoftKSubspaces.soft\_ksubspaces\_mu\_gauge\_orbit\_iff} / \texttt{\_mu\_stationary\_iff} & $\nabla_{\mu_k}\mathcal{L} = 0 \iff \exists \alpha \in F^r, \mu_k = \mu_k^r + V_k \alpha$ ($\mu_k = \mu_k^r$ under $V_k^\top(\mu_k - \mu_k^r) = 0$) \\
  \addlinespace[2pt]
  Sec.~\ref{sec:ksubspaces} Stiefel Basis KKT & \texttt{SoftKSubspaces.soft\_ksubspaces\_stiefel\_stationarity\_iff} & $-2\beta N_k \Sigma_k^r V_k + 2\beta N_k V_k \tilde{\Lambda}_k = 0 \iff \Sigma_k^r V_k = V_k \tilde{\Lambda}_k$ \\
  \addlinespace[2pt]
  Sec.~\ref{sec:dualities} \texttt{codim 1} Hyperplane Duality & \texttt{SoftKSubspaces.subspace\_hyperplane\_codim1\_duality} & $I_d = V_k V_k^\top + w_k w_k^\top \implies \|(I_d - V_k V_k^\top)(x_n - \mu_k)\|_2^2 = (w_k^\top x_n - w_k^\top \mu_k)^2$ \\
  \bottomrule
\end{tabularx}
\par}

\subsection{Hyperplanes: Soft K-Planes \& K-Factors (\texttt{SoftKPlanesAndKFactors.lean})}

{\scriptsize
\setlength{\tabcolsep}{3.5pt}
\noindent\begin{tabularx}{\textwidth}{@{}>{\raggedright\arraybackslash}p{0.23\textwidth} >{\raggedright\arraybackslash}p{0.35\textwidth} Y@{}}
  \toprule
  \textbf{Paper Result} & \textbf{Lean 4 Declaration} & \textbf{Verified Statement Summary} \\
  \midrule
  Sec.~\ref{sec:kplanes} Soft K-Planes Joint $(W, b)$ & \texttt{SoftKPlanesAndKFactors.soft\_kplanes\_stationary\_iff\_centered\_eigenvector} & $\nabla_{b_k}\mathcal{L} = 0 \land \nabla_{w_k}\mathcal{L} = 0 \iff b_k = -w_k^\top \mu_k^r \land \Sigma_k^r w_k = \gamma_k w_k$ \\
  \addlinespace[2pt]
  Sec.~\ref{sec:kplanes} Bottom Eigenvector Min & \texttt{SoftKPlanesAndKFactors.soft\_kplanes\_bottom\_eigenvector\_global\_min} & Minimum-eigenvalue unit vector globally minimizes $+\beta N_k(w_k^\top \Sigma_k^r w_k)$ \\
  \addlinespace[2pt]
  App.~\ref{app:kplanes} $L_1$ Bias \& IRLS Bound & \texttt{SoftKPlanesAndKFactors.soft\_kplanes\_l1\_bias\_global\_min} / \texttt{irls\_weiszfeld\_majorizer\_bound} & Global $L_1$ bias median and $|z|_\epsilon \le \frac{z^2 + \epsilon^2}{2|z_0|_\epsilon} + \frac{1}{2}|z_0|_\epsilon$ \\
  \addlinespace[2pt]
  Sec.~\ref{sec:kfactors} Single-Scalar $\gamma_k$ Iff & \texttt{SoftKPlanesAndKFactors.kfactors\_single\_gamma\_iff} & Stationarity $\iff \Sigma_k^r w_k = \gamma_k M_k w_k \land w_k^\top \Sigma_k^r w_k = \frac{2\lambda}{N_k}$ ($\gamma_k = \frac{2\lambda}{N_k(w_k^\top M_k w_k)}$) \\
  \addlinespace[2pt]
  App.~\ref{app:kfactors} Direction + Scale Solution & \texttt{SoftKPlanesAndKFactors.kfactors\_l2\_exact\_scale\_from\_gen\_eig} / \texttt{kfactors\_l1\_scale\_stationary\_iff} & $w_k = \sqrt{\frac{2\lambda}{N_k \gamma_k}} u_k$ solves stationarity with $w_k^\top \Sigma_k^r w_k = \frac{2\lambda}{N_k}$ (and $s_k R_1 = 2\lambda$ for $L_1$) \\
  \addlinespace[2pt]
  App.~\ref{app:shift_gap} Fourth-Order Shift Gap & \texttt{SoftKPlanesAndKFactors.infomax\_noncentral\_fourth\_order\_gap} & $2(\sigma^2 + \delta^2)^2 - (2\sigma^4 + 4\sigma^2\delta^2) = 2\delta^4$ \\
  \addlinespace[2pt]
  \textbf{Theorem~\ref{thm:kurtosis}} (Kurtosis Invariance) & \texttt{SoftKPlanesAndKFactors.kfactors\_kurtosis\_scale\_invariance} & $w_k \cdot \nabla \kappa_k = 0 \implies w_k^\top \Sigma_k^r w_k = \frac{2\lambda}{N_k}$ holds without approximation for arbitrary non-Gaussian $\kappa_k$ \\
  \bottomrule
\end{tabularx}
\par}

\end{document}